\PassOptionsToPackage{table}{xcolor}
\documentclass[11pt]{academic_template}
\usepackage[toc,page,header]{appendix}

\usepackage{marvosym}

\usepackage{bbding}

\usepackage{amssymb}
\usepackage{amsmath}
\usepackage{booktabs}
\usepackage{multirow}
\usepackage{graphicx}
\usepackage{xcolor}
\usepackage{colortbl}
\usepackage{makecell}
\usepackage{algorithm}
\usepackage{algpseudocode}
\usepackage[utf8]{inputenc}
\usepackage[T1]{fontenc}
\usepackage{booktabs}
\usepackage{array}
\usepackage{colortbl}
\usepackage{xcolor}
\usepackage{caption}
\usepackage{geometry}
\usepackage{tabularx,booktabs,colortbl}
\usepackage{graphicx}

\usepackage{listings}
\usepackage{hyperref}
\usepackage{url}
\usepackage{booktabs}
\usepackage{wrapfig}
\titleformat*{\paragraph}{\normalfont\bfseries}

\usepackage{colortbl}
\usepackage{caption}
\usepackage{subcaption}
\usepackage{amsthm}

 \usepackage{amsmath,amssymb,amsthm,mathtools,bm}
 \usepackage{bbm}

 \theoremstyle{definition}

\setlogoheight{8mm}
\setlogospacing{0mm}
\setsjtublue

\settitlerulethickness{3pt}

\abstractboxon
\setabstractframecolor{gray}
\setabstractbgcolor{gray!10}
\setlogotolineshift{0mm}

\renewcommand{\abstractinfont}{\fontsize{9}{10.8}\selectfont\linespread{1.0}\selectfont}

\settoprulethickness{2.5pt}
\setbottomrulethickness{1.5pt}

\usepackage{amsmath,amsfonts,bm}

\def\eqref#1{equation~\ref{#1}}

\def\1{\bm{1}}

\DeclareMathAlphabet{\mathsfit}{\encodingdefault}{\sfdefault}{m}{sl}
\SetMathAlphabet{\mathsfit}{bold}{\encodingdefault}{\sfdefault}{bx}{n}

\usepackage{dblfloatfix}
\usepackage{tabularx}

\usepackage{multicol}
\usepackage{multirow}
\usepackage[table]{xcolor}
\usepackage{array}

\newcolumntype{C}[1]{>{\centering\arraybackslash}p{#1}}
\newcolumntype{M}[1]{>{\centering\arraybackslash}m{#1}}

\usepackage{natbib}
\setcitestyle{numbers}
\setcitestyle{square}

\usepackage{graphicx}

\usepackage{threeparttable}

\title{Kairos3.2: Steerability-Centric Scaling of World-Action Pretraining for Reliable Embodied Agents}

\author[]{Kairos Team}

\abstract{\begin{spacing}{0.88}
General-purpose agents have demonstrated remarkable capabilities
in reasoning, planning, and tool use, yet translating these
capabilities into reliable physical task completion remains
a fundamental challenge. World-action models (WAMs) offer a
promising approach to bridging this gap, but acquiring physical
capabilities does not necessarily make them reliably accessible
to an agent. We identify steerability as a core
requirement for WAMs in agentic systems: the ability to correctly
execute the behavior specified by the current instruction across
different temporal granularities and in response to instruction
updates. However, developing steerable WAMs through large-scale
pretraining faces two key challenges: coarse episode-level
supervision provides limited coverage of multi-granularity
instructions on the understanding side, while the lack of
explicit action annotations and heterogeneity across embodiments
hinder physical capability transfer on the execution side.

To address these challenges, we present Kairos~3.2,
a steerability-centric foundation world-action model that
scales egocentric pretraining to 200K hours.
On the understanding side, hierarchical instruction trees
align physical behaviors with instructions spanning atomic
motions, subtasks, and long-horizon goals. On the execution
side, we extract complementary 32-dimensional latent actions
and 256-dimensional Omni Unified Action Space (OmniUAS)
actions, and introduce Latent2Real to transfer large-scale
motion priors into cross-embodiment physical control.
Its nested MoT-in-MoT architecture integrates selective
parameter sharing, single-pass future video prediction, and
latent--physical action co-denoising. We further develop an
action-conditioned world model to predict the physical
consequences of successful and failed executions, enabling
world-model-guided action selection within the agent--executor
closed loop.

Scaling pretraining from 50K to 200K hours raises real-robot
few-shot success from 46.4\% to 75.0\% (vs.\ 50.0\% real-only)
and sequential-subtask success from 46.7\% to 63.3\% (progress
51.7\% to 71.1\%), alongside strong out-of-distribution,
zero-shot, and single-demonstration transfer. Across four
benchmarks, Kairos~3.2 acts as a shared-checkpoint generalist
whose performance outperforms all prior generalists, rivals
benchmark-specific specialists, and even surpasses every
specialist on RoboCasa50. Leveraging its strong steerability,
collaborating with an agent at just 1.09 calls per episode on
average enables Kairos~3.2 to achieve state-of-the-art results
on LIBERO-Plus (96.5\%), RoboTwin~2.0 (90.6\%), and RoboCasa50
(84.2\%), and world-model action selection further lifts
RoboTwin~2.0 to 91.3\%. Together, these results show that steerability-centric
scaling turns large-scale experience into reliable,
agent-composable physical capabilities.
\end{spacing}}

\date{November 30, 2026}
\checkdata[Code]{\url{https://github.com/kairos-agi}}
\checkdata[Hugging Face]{\url{https://huggingface.co/collections/kairos-agi/kairos32}}
\checkdata[ModelScope]{\url{https://modelscope.cn/collections/kairos-team/kairos32}}

\begin{document}

\maketitle

\newpage

\begin{spacing}{0.9}
\tableofcontents
\end{spacing}

\newpage

\section{Introduction}
\label{sec:k32-introduction}

Recent advances in general-purpose agents have demonstrated
remarkable capabilities in multimodal reasoning, task planning,
and tool use, extending their applicability from the digital
world to the physical world. Frontier agents such as
GPT-6-Astra~\cite{gpt6astra2026embodied} and Claude
Fable~5.2~\cite{anthropic2026fable52} have demonstrated the
ability to control robots through tool invocation and
environmental feedback. Recent agentic robotics systems further
adopt a hierarchical architecture~\cite{zhang2026harnessvla,chen2026showharness,wang2026harnesspai,li2026spotter,gao2026hexashell,liu2026agenticroborl},
where a high-level planner (System~2) determines what to do
and a low-level executor (System~1) translates its instructions
into physical actions. However, strong reasoning and
planning capabilities do not necessarily translate into
reliable physical task completion. Knowing what to do is
fundamentally different from executing it in the physical
world, where precise motor control, complex physical
interactions, and adaptation to changing environmental states
are essential. World-action models (WAMs), which jointly model
physical actions and future world states, offer a promising
approach to bridging this gap by providing agents with learned
physical execution capabilities. This raises a fundamental
question: \textbf{how can we build world-action models that
enable general-purpose agents to reliably interact with the
physical world?}

Building world-action models for agentic deployment requires
more than acquiring diverse physical skills. Consider a robot
clearing a dining table. A high-level agent may issue a
long-horizon goal (``clear the table''), a subtask
(``put the dirty dishes in the sink''), or an atomic
instruction (``pick up the plate''). Upon noticing an
unfinished drink, the agent may further instruct the robot
to leave the glass untouched. A model that has learned
to clear tables from extensive physical experience may
nevertheless remove the glass, following a familiar
behavior rather than the current instruction.
\textbf{Possessing a physical capability does not necessarily
mean that it can be reliably invoked.} We refer to this
requirement as \textbf{steerability}: given the same observation,
the ability to select and correctly execute the behavior
specified by the current instruction, across different temporal
granularities and in response to instruction updates.
Human demonstrations can further provide complementary
visual context when language alone is insufficient to
specify the intended behavior. In this sense,
steerability is the contract between the planner
and the executor.

Large-scale embodied pretraining has emerged as a promising
approach to building general-purpose world-action models.
In particular, egocentric human video provides a scalable
source of diverse physical interaction experience across
objects, tasks, and environments. Recent foundation models
have demonstrated substantial benefits from scaling human
and robot data~\cite{zheng2026egoscale,ma2026humanscale,beingbeyond2026beingh05,nvidia2026cosmos3,dyna2026dyna2,kairos2026kairos31}.
However, scaling physical experience alone does not necessarily
ensure that the acquired capabilities can be reliably invoked
by an agent. Two challenges remain. First, on the understanding
side, episode-level descriptions provide limited supervision
for behaviors at finer temporal granularities, creating a
mismatch between pretraining supervision and the dynamic
instruction requirements of agentic deployment. As the diversity
of physical experience increases, instruction-conditioned
behavior selection becomes particularly important for
distinguishing among multiple plausible behaviors. Second,
on the execution side, large-scale egocentric video typically
lacks explicit robot action annotations, while heterogeneous
action representations across embodiments complicate the
transfer of learned motion priors into physical control.
Rather than relying solely on robot post-training to address
these challenges, we argue that \textbf{steerability should
be a core objective of large-scale embodied pretraining}.
This motivates a steerability-centric scaling paradigm that
explicitly targets both instruction understanding and
generalizable physical execution.

\begin{figure}[t!]
    \centering
    \includegraphics[width=\linewidth]{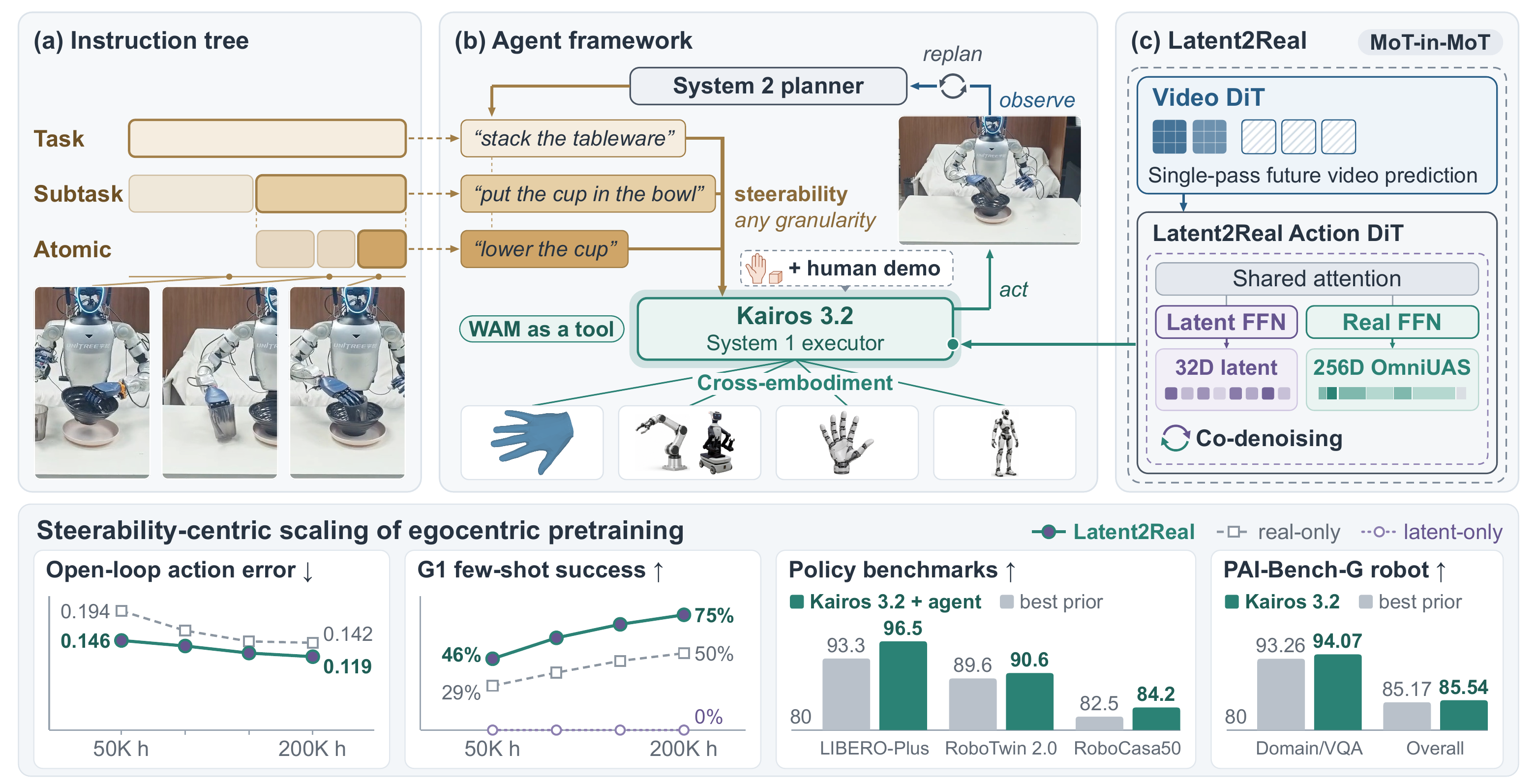}
    \caption{\textbf{Kairos~3.2: an agent-native world-action
    model.}
    (a) Hierarchical instruction trees pair the same behavior
    with task-, subtask-, and atomic-level instructions,
    providing structured supervision for instruction
    understanding.
    (b) The pretrained world-action model serves as the
    System~1 executor for a System~2 planner, supporting
    multi-granularity instructions and optional human
    demonstration context; one checkpoint serves multiple
    embodiments.
    (c) Latent2Real jointly learns 32D latent and 256D OmniUAS
    actions through an MoT-in-MoT architecture, combining
    single-pass future video prediction with latent--physical
    action co-denoising.
    Bottom: steerability-centric scaling results on open-loop
    action error and G1 few-shot success, followed by
    Kairos~3.2 + agent on LIBERO-Plus, RoboTwin~2.0 (average
    of C2C and C2R), and RoboCasa50
    (Table~\ref{tab:k32-benchmark-main}) and Kairos~3.2 on the PAI-Bench-G robot subset
    (Table~\ref{tab:k32-paibench-robot}), each against the best
    prior result in the corresponding table; bars start at 80.}
    \label{fig:k32-teaser}
\end{figure}

To this end, we introduce \textbf{Kairos~3.2}
(Figure~\ref{fig:k32-teaser}), a steerability-centric
world-action model that extends the unified
understanding--generation--prediction architecture of
Kairos~3.1~\cite{kairos2026kairos31} and scales egocentric
pretraining to \textbf{200K hours}. On the understanding
side, we construct hierarchical instruction trees
(Figure~\ref{fig:ego-and-robot-tree-example}) that organize
physical interaction episodes into nested behavioral
intervals paired with instructions spanning atomic motions,
intermediate subtasks, and long-horizon goals.
By aligning instructions with their corresponding temporal
behavioral intervals and incorporating diverse linguistic
expressions, instruction trees provide structured supervision
for specifying both the intended behavior and its temporal
scope. This supervision is designed to bridge the gap
between large-scale pretraining and the multi-granularity
instruction requirements of agentic deployment.

On the execution side, egocentric video provides direct
supervision for future visual generation, while two
complementary action representations are extracted for
action prediction: 32-dimensional latent actions,
which enable scalable learning of motion priors from unlabeled
video, and a 256-dimensional Omni Unified Action
Space (OmniUAS; Section~\ref{sec:k32-wholebody}),
which aligns physical motion across heterogeneous embodiments
under a unified physical-clock encoding. To jointly learn
from these representations and transfer latent motion priors
into executable physical control, we propose
Latent2Real (Section~\ref{sec:k32-dual-action}).
Specifically, we upgrade the Action DiT of Kairos~3.1
into a Latent2Real Action DiT, forming a nested
MoT-in-MoT architecture with the Video DiT.
The latent and physical action streams share attention
and modulation layers while retaining dedicated FFNs
and projection heads, facilitating knowledge transfer
while accommodating their heterogeneous representations.
Furthermore, single-pass future video prediction
and latent--physical action co-denoising provide
complementary future visual and motion information for
action generation without requiring iterative video
generation. Together, instruction trees and Latent2Real
address two complementary requirements of steerability:
understanding the intended behavior and acquiring the
physical capability to execute it.

Even a capable and steerable execution model may encounter
unexpected outcomes during physical interaction. Beyond
instruction-conditioned action generation, we therefore
develop an action-conditioned world model from
the pretrained world-action backbone through supervised
and reinforcement fine-tuning, targeting the physical
consequences of both successful and failed executions.
Given candidate actions proposed by the base policy,
the world model predicts their future visual outcomes,
which are assessed by a frozen task-completion
evaluator~\cite{liang2026robometer} to guide action
selection before physical execution. Within the
agent--executor closed loop, the high-level agent updates
its instructions based on real environmental feedback,
while the world model supports local action selection.
This mechanism enables world-model-guided action
selection without updating the base policy weights,
aiming to improve execution reliability and recovery
from execution deviations.

We systematically evaluate Kairos~3.2 along four
complementary dimensions.
First, we characterize the scaling behavior of
physical execution and generalization as egocentric
pretraining increases from 50K to 200K hours.
Across ten real-robot few-shot tasks, Latent2Real
improves mean success from \textbf{46.4\% to 75.0\%},
compared with \textbf{28.8\% to 50.0\%} for real-only
pretraining. Under prescribed sequential subtask
instructions, mean full-task success increases from
\textbf{46.7\% to 63.3\%}, with normalized task progress
improving from \textbf{51.7\% to 71.1\%}.
Further evaluations characterize out-of-distribution
generalization, zero-shot task transfer, in-context
learning with human demonstrations, and embodied video
generation.
Second, we evaluate agent-level task completion across four
established manipulation benchmarks. As a shared-checkpoint
generalist, Kairos~3.2 demonstrates strong cross-embodiment
generalization---outperforming all prior generalists, rivaling
benchmark-specific specialists, and surpassing every
specialist on RoboCasa50 (\textbf{83.1\%}). Driven by our
sparse-intervention Judgment-in-the-Loop (JiL)
agent~\cite{li2026jil} (1.09 calls per episode on average;
23.6\% of episodes), its strong steerability enables the
Kairos~3.2 generalist to establish new overall
state-of-the-art results on LIBERO-Plus (\textbf{96.5\%}),
RoboTwin~2.0 (\textbf{90.6\%}), and RoboCasa50
(\textbf{84.2\%}), while supporting seamless mid-rollout
instruction switching.
Third, we evaluate our action-conditioned world model, which
ranks first across all six failure-prediction metrics on
WorldFailBench and, via inference-time action selection,
further raises RoboTwin~2.0 agent success to \textbf{91.3\%}
(\textbf{89.9\%} in randomized scenes) without updating policy
weights.
Finally, controlled ablations confirm that instruction-tree
supervision improves closed-loop agent success (+1.3 points),
while single-pass future video prediction (+7.25 points),
latent--real co-denoising (+4.00 points), and our Dual-FFN
Action DiT (+2.59--3.17 points over fully separate or shared
variants) each contribute steady execution gains at low edge
latency (161.97\,ms per call on NVIDIA Jetson AGX Thor).

Our main contributions are summarized as follows:

\begin{itemize}

    \item \textbf{Steerability-Centric Scaling.}
    We introduce a steerability-centric world-action
    pretraining paradigm and scale egocentric pretraining
    to 200K hours, explicitly targeting the acquisition
    of physical capabilities that general-purpose agents
    can reliably invoke and compose.

    \item \textbf{Steerability-Oriented Supervision.}
    We construct hierarchical instruction trees covering
    multiple levels of temporal granularity, together with
    complementary 32-dimensional latent actions and
    256-dimensional OmniUAS actions, providing structured
    supervision for instruction understanding and
    cross-embodiment physical execution.

    \item \textbf{Latent2Real.}
    We propose Latent2Real to transfer large-scale latent
    motion priors into executable physical control through
    a nested MoT-in-MoT architecture with selective parameter
    sharing, single-pass future video prediction, and
    latent--physical action co-denoising.

    \item \textbf{Action-Conditioned World Modeling for
    Self-Evolving Execution.}
    We develop an action-conditioned world model to predict
    the physical consequences of both successful and failed
    executions. By evaluating predicted outcomes and selecting
    among candidate actions, Kairos~3.2 enables inference-time
    self-evolution of execution behavior within the
    agent--executor closed loop, without updating the base
    policy weights.

    \item \textbf{Strong Empirical Results.}
    Scaling Latent2Real to 200K hours raises real-robot few-shot
    success to \textbf{75.0\%} (vs.\ \textbf{50.0\%} for
    real-only pretraining) while unlocking strong
    out-of-distribution, zero-shot, and single-demonstration
    transfer alongside state-of-the-art embodied video
    generation on PAI-Bench-G (\textbf{94.07} Domain/VQA,
    \textbf{85.54} Overall). Across LIBERO~\cite{liu2023libero},
    LIBERO-Plus~\cite{fei25libero-plus},
    RoboTwin~2.0~\cite{chen2025robotwin}, and
    RoboCasa50~\cite{nasiriany2024robocasa}, Kairos~3.2
    outperforms all prior generalists and rivals or surpasses
    benchmark-specific specialists with one shared checkpoint,
    and---paired with a sparse-intervention agent---sets new
    overall state-of-the-art results on LIBERO-Plus
    (\textbf{96.5\%}), RoboTwin~2.0 (\textbf{90.6\%}, reaching
    \textbf{91.3\%} with world-model action selection), and
    RoboCasa50 (\textbf{84.2\%}).

\end{itemize}

\section{Steerability-Centric Scaling}
\label{sec:k32-steerability-scaling}

This chapter describes how Kairos~3.2 makes scaling steerability-centric. Rather than treating egocentric video as a passive visual corpus, we turn each episode into supervision for steerability. Section~\ref{sec:k32-preliminaries} starts from the control-sufficient state of Kairos~3.1, defines steerability over the instruction spectrum, explains why it must be addressed during scaling rather than left to post-training, and derives its two requirements: understanding and execution. The following sections extract supervision for each requirement. For understanding, the instruction tree (Section~\ref{sec:k32-instruction-tree}) supervises the same behavior across the full spectrum. For execution, two complementary action representations, latent actions and physical actions in the Omni Unified Action Space (OmniUAS) (Section~\ref{sec:k32-execution-supervision}), let egocentric video supervise action prediction across embodiments. Section~\ref{sec:k32-scaling-data} describes the egocentric data, scaled from 50K to 200K hours, from which this supervision is extracted. The model that absorbs it, Latent2Real, is presented in Section~\ref{sec:k32-latent2real}.

\subsection{Steerability for Foundation World-Action Models}
\label{sec:k32-preliminaries}

Kairos~3.1~\cite{kairos2026kairos31} builds a world-action model around a control-sufficient state. Let $H_t$ denote the observation--action history up to time $t$, $g$ the task instruction, and $Z_t=f(H_t)$ a compact state produced by a compression function $f$. For a horizon $H$ and a physical cost $J_H$, Kairos~3.1 measures what the compression loses by the representation-induced regret
\begin{equation}
\mathrm{Reg}_H(f;g)=\inf_{\pi_Z}\mathbb{E}\big[J_H(\pi_Z(Z_t,g)\mid H_t,g)\big]-\inf_{\pi_H}\mathbb{E}\big[J_H(\pi_H(H_t,g)\mid H_t,g)\big],
\label{eq:k32-regret}
\end{equation}
the excess cost of planning from $Z_t$ rather than from the full history. The aim is a state that keeps only what matters for control and discards the rest, and Kairos~3.1 notes that such compression is inherently task-aware: picking up a cup calls for its pose and grasp affordance, whereas avoiding a spill additionally calls for its tilt and fill level. Within an episode, the model follows one task instruction from start to finish, so $Z_t$ need only be sufficient for that one task.

However, this does not hold in a physical-agent framework. The System~2 planner specifies what to do through instructions at whatever granularity the situation demands and may replace them at any moment. Within one episode, the instruction may move from ``clear the table'' to ``pick up the cup first'' to ``a bit to the left,'' and a variable discarded as irrelevant under one instruction may be exactly what the next one requires. The state must therefore follow the instruction currently issued rather than the task the episode began with. Accordingly, we generalize $g$ from a single task instruction to any instruction on the \textbf{instruction spectrum}
\begin{equation}
\mathcal{G}=\mathcal{G}_{\mathrm{atomic}}\cup\mathcal{G}_{\mathrm{subtask}}\cup\mathcal{G}_{\mathrm{task}}\cup\mathcal{G}_{\mathrm{long}},
\label{eq:k32-spectrum}
\end{equation}
ordered by the temporal extent of the behavior each instruction specifies. An atomic instruction such as ``grasp the cup by its handle'' fixes a single short motion; a subtask such as ``put the cup in the sink'' composes several motions; a task such as ``clear the table'' composes subtasks; and a long-horizon goal spans an entire activity. These four levels are a coarse partition rather than sharp categories: where an atomic action ends and a subtask begins depends on the activity, and the same behavior may be described at neighboring levels. Because the instruction now fixes the temporal extent of the intended behavior, the horizon in Equation~(\ref{eq:k32-regret}) is no longer a constant but is set by the instruction, $H=H(g)$: short for an atomic instruction and long for a long-horizon goal. Orthogonal to granularity, the same behavior admits many expressions, which differ in action detail, in level of abstraction, and in how specifically objects are named. A deployed model faces both axes at once; the instruction tree in Section~\ref{sec:k32-instruction-tree} supervises the first through nested behavioral intervals and their associated instructions, and the second through instruction variants. Finally, instructions need not be linguistic: the same intent can also be conveyed in other modalities, for example as a single human demonstration given in context, which shows the intended behavior rather than describing it. Our ICL evaluation retains the task instruction and measures the contribution of this additional visual context (Section~\ref{sec:k32-policy-with-demonstrations}).

We call the ability to meet this demand \textbf{steerability}: given the same observation, the model's behavior can be reliably specified and correctly executed through any instruction on the spectrum, linguistic or not. In terms of Equation~(\ref{eq:k32-regret}), the regret $\mathrm{Reg}_{H(g)}(f;g)$ must stay small for every $g\in\mathcal{G}$ the planner may issue, not only for the task instruction the episode began with. In evaluation, steerability is reflected in task success at each level of the spectrum and under instruction changes within the same scene (Section~\ref{sec:k32-experiments}).

\paragraph{Why steerability must be scaled in.}
Pretraining data, however, remain in the episode-level setting. Each episode is typically paired with a single coarse task description that stays the same regardless of task progress. Such a description names the overall activity but says little about which step comes next, where it ends, or which object it involves; once the scene is observed, it is largely predictable and carries little information about the future beyond what the observation already reveals. A model can reduce its training loss while largely ignoring the instruction, executing the behavior most common in its data for that scene. The result is a steerability gap: the regret in Equation~(\ref{eq:k32-regret}) is small for the coarse description the data provide and large for the rest of the spectrum. Three consequences follow. First, the gap widens with scale. Broader pretraining makes more futures plausible from the same observation, and only the instruction can select among them; if training does not make the instruction informative, this uncontrolled diversity grows with the data. Second, post-training can hardly close the gap. Robot data at that stage is limited and cannot cover the spectrum, whereas pretraining data is large enough to do so. Third, scale alone does not buy steerability. More episodes of the same kind add more coarse descriptions, each as predictable from the scene as before, so the instruction gains no new information about the future, and the regret on the rest of the spectrum does not shrink with data volume alone. Closing the gap therefore requires changing the training instructions during scaling: each behavior must be paired with instructions across the spectrum that specify which part of it to perform and how, so that the instruction becomes necessary for predicting what happens next and where the behavior ends.

\paragraph{Two requirements and the supervision they call for.}
Keeping the regret small across the spectrum places two requirements on the model, which map onto the unified understanding--generation--prediction architecture of Kairos~3.1. \textbf{Understanding} acts on the understanding interface, which forms the state from the history and the current instruction. It requires that the model identify the intended behavior for every instruction, whether the instruction names a motion, a subtask, a task, or a long-horizon goal, or shows a demonstration. \textbf{Execution} acts on the generation and prediction interfaces. The generation interface imagines the future that the instruction calls for, and the prediction interface turns this future into actions on the target embodiment. Execution requires that this hold across embodiments, scenes, and tasks, with only a few demonstrations needed for adaptation. Each requirement calls for its own supervision, and the rest of this chapter extracts both from egocentric video. For understanding, the instruction tree (Section~\ref{sec:k32-instruction-tree}) pairs every interval with instructions across the spectrum, aligning the training instructions with those issued at deployment. Human demonstrations supplied alongside task language are addressed by demonstration-conditioned post-training (Section~\ref{sec:k32-icl}). For execution, the video itself supervises the generation interface, while two complementary action representations supervise the prediction interface (Section~\ref{sec:k32-two-actions}): latent actions, which scale to unlabeled video, and OmniUAS, which aligns physical motion across embodiments (Section~\ref{sec:k32-wholebody}). Section~\ref{sec:k32-scaling-data} describes the data over which this supervision is scaled, and Section~\ref{sec:k32-latent2real} presents the model that absorbs it.

\subsection{Instruction Tree for Understanding}
\label{sec:k32-instruction-tree}

Section~\ref{sec:k32-preliminaries} identified two dimensions of instruction steering: the temporal scope of the target behavior and the phrasing used to express that intent.
Within a demonstration, an instruction may specify a local action or a longer sequence that contains it. We use a tree to represent these nested scopes of control (Section~\ref{sec:k32-tree-structure}).
We construct and adaptively prune the tree to preserve coherent actions across durations (Section~\ref{sec:k32-tree-pruning}) and then combinatorially expand each node along three orthogonal, constrained linguistic dimensions (Section~\ref{sec:k32-node-mutation}).

\subsubsection{Steerable Instructions as a Tree}
\label{sec:k32-tree-structure}

A user or a high-level planner may ask the executor to complete a long-horizon
task, carry out a subtask, or perform a single atomic action. When a recorded
episode is paired only with a task-level instruction, the video shows how the
individual steps are performed, but those steps lack instructions of their
own. Without this fine-grained supervision, the model may struggle to identify
the intended action when a user specifies which part to manipulate first or
what to do with it. To support instruction following across this range, we
organize each episode as an instruction tree, with each node corresponding to
a contiguous video segment. Longer segments near the root can show how a
sequence of actions accomplishes a broader goal, while shorter segments
nested within them can be paired with instructions for individual actions.
The same episode can thus provide examples of the requested behavior at
multiple temporal scales.
A natural alternative is to make the episode-level description more
detailed, listing every step. Such a description still spans the whole
episode: it does not tell the model which step the current frames show or
where each step ends, and it contains no instruction issued or replaced
mid-episode. The instruction tree keeps this level of detail, which
corresponds to a root node under detailed phrasing, but attaches each part
to its own segment.

\begin{figure}[p]
  \centering
  \captionsetup{skip=3pt}
  \captionsetup[subfigure]{skip=1pt,font=small}
  \begin{subfigure}{\linewidth}
    \centering
    \includegraphics[width=\linewidth]{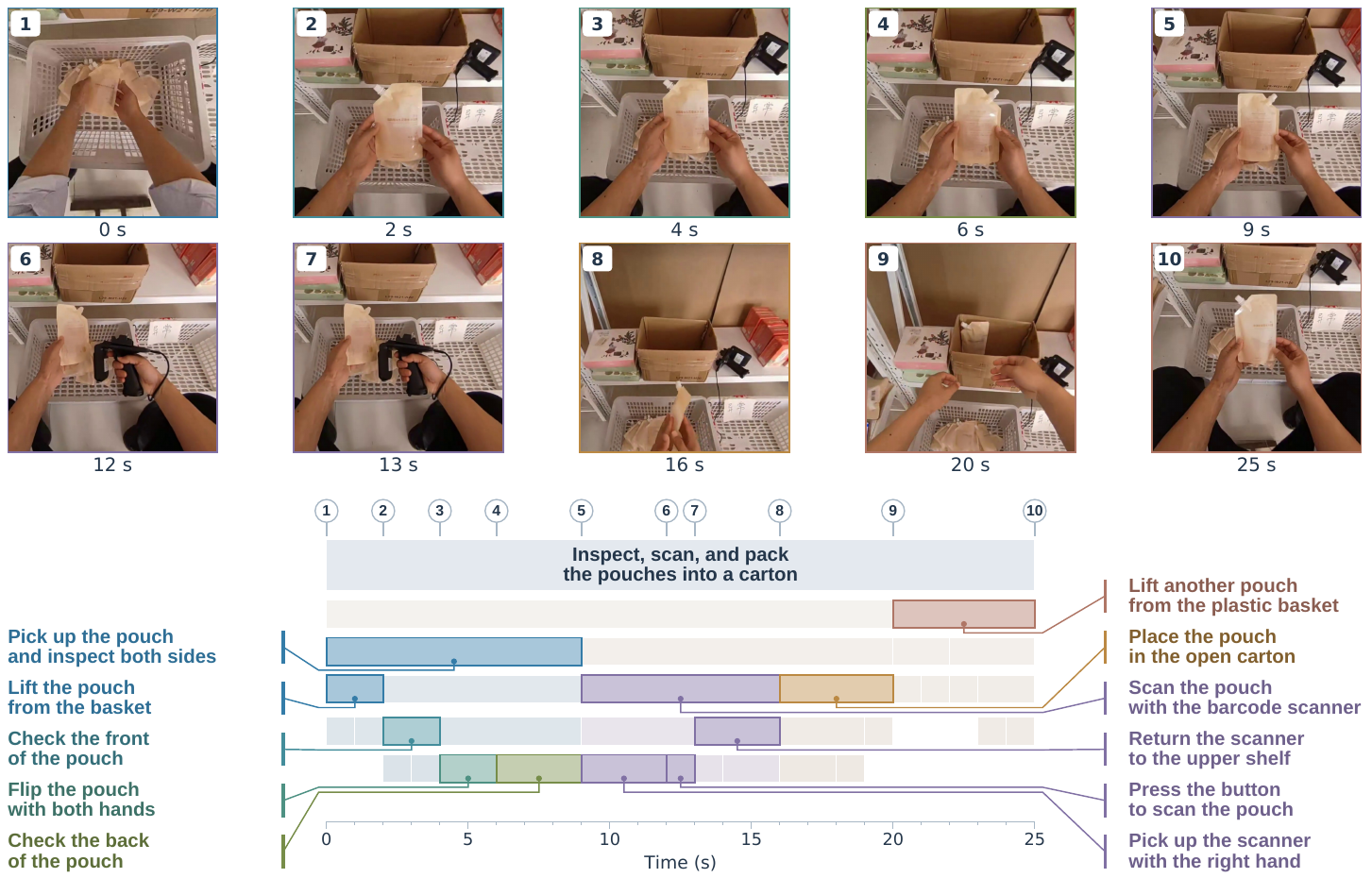}
    \caption{Ego}
    \label{fig:ego-tree-example}
  \end{subfigure}
  \par\vspace{0.2em}
  \begin{subfigure}{\linewidth}
    \centering
    \includegraphics[width=\linewidth]{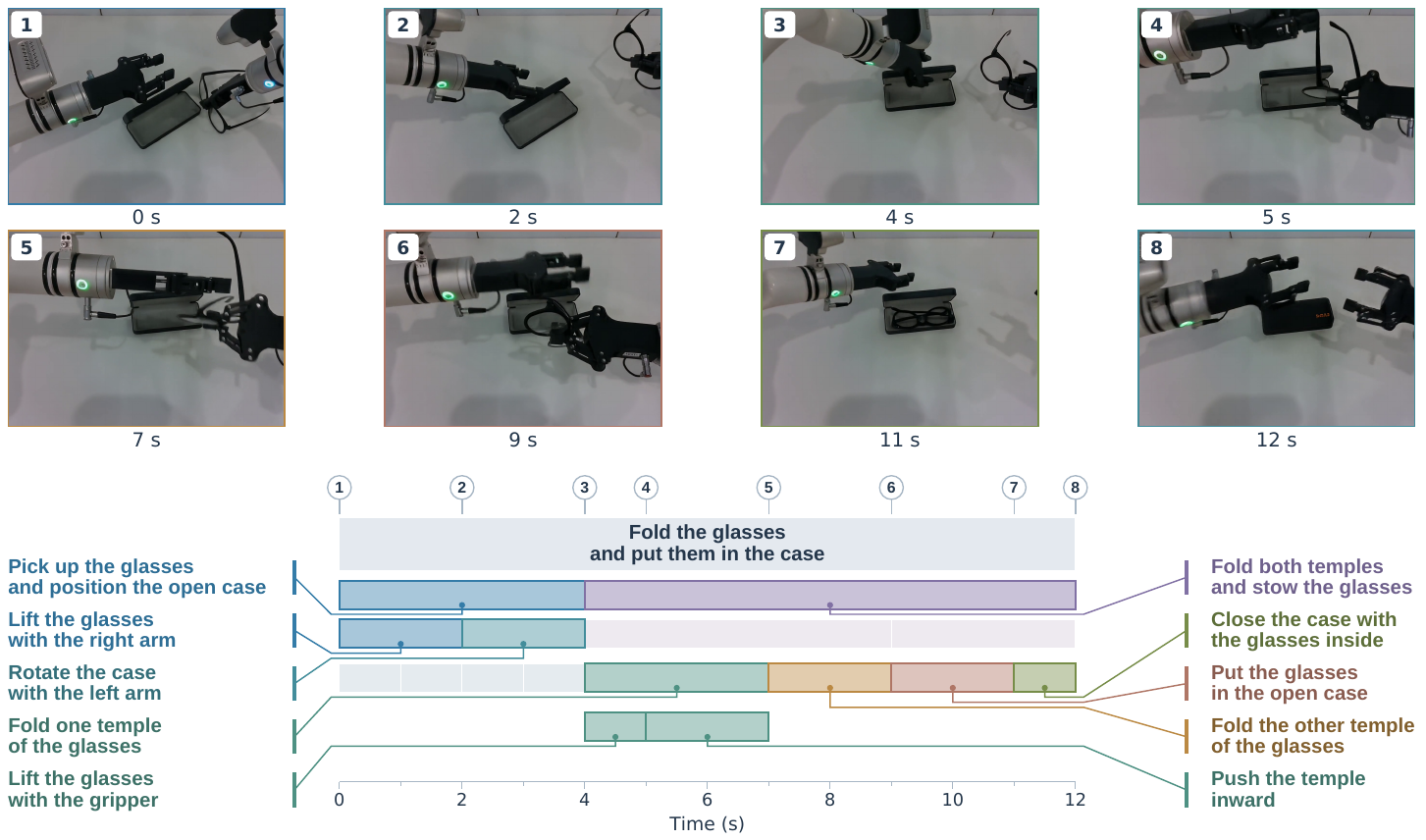}
    \caption{Robot}
    \label{fig:robot-tree-example}
  \end{subfigure}
  \caption{Hierarchical Instruction Trees for Ego and Robot Videos.
  Bar widths indicate temporal duration, and numbered markers locate the
  displayed frames. Colored leaders link illustrative instructions to their
  corresponding intervals.}
  \label{fig:ego-and-robot-tree-example}
\end{figure}

Within a single demonstration, a short segment shows how to perform a local
action, while a longer segment shows how that same action fits into the
sequence that accomplishes a broader goal. In Figure~\ref{fig:ego-and-robot-tree-example}(b),
the segments labeled ``Fold one temple of the glasses'' (4--7\,s) and
``Fold both temples and stow the glasses'' (4--12\,s) begin at the same
frame. The first ends once the robot has folded one temple.
The second continues as the robot folds the other temple, places the glasses
in the case, and closes the lid. In the human demonstration
(Figure~\ref{fig:ego-and-robot-tree-example}(a)), the brief press of the scanner
button has its own instruction and also appears within the longer
pouch-scanning sequence.
These instruction--segment pairs make the scope of control explicit in the
training data by showing which part of the demonstrated sequence each
instruction specifies.

\subsubsection{Tree Construction and Pruning}
\label{sec:k32-tree-pruning}

Selecting temporal intervals for instruction annotation faces a granularity trade-off: actions at the same semantic level can have markedly different durations. Retaining an unpruned visual clustering hierarchy over-segments a longer, visually steady atomic action into redundant sub-intervals, whereas filtering nodes by a fixed duration discards brief yet visually distinct local actions. Annotation intervals must therefore adapt to each video's visual pace, preserving semantically complete behaviors while still isolating brief local primitives.

To achieve this, we first construct an initial temporal hierarchy as Action100M~\cite{chen2026action100m}: we sparsely sample each demonstration video, extract temporally ordered visual features with V-JEPA~2 over overlapping temporal windows, and apply Ward agglomerative clustering with a temporal adjacency constraint by repeatedly merging the adjacent pair that yields the smallest increase in within-cluster feature dispersion. Across the resulting nested intervals, we then calibrate a video-adaptive Ward pruning threshold using short internal nodes in each tree. Let $\Delta$ denote the nominal
duration in seconds of a base leaf under the feature-sampling configuration.
We convert a two-second reference span to
$K=\max(2,\lceil 2/\Delta\rceil)$ base leaves.
Let $\mathcal{S}_K$ contain the internal nodes with at most $K$ base-leaf
descendants, and let $d(v)$ denote the Ward linkage distance of node $v$.
For a nonempty $\mathcal{S}_K$, we define the video-specific reference
$T_{\mathrm{short}}$ and the final threshold $T$ as
\begin{equation}
T_{\mathrm{short}}=\max_{v\in\mathcal{S}_K}d(v),
\qquad T=\max(T_{\mathrm{short}},T_{\min}).
\label{eq:k32-pruning-threshold}
\end{equation}
Short nodes selected using the two-second reference scale mostly join
intervals within a single action, so their maximum Ward linkage distance
estimates the scale of within-action visual variation in the video.
Merges at or below the final threshold are treated as variation within a
behavior rather than a boundary between behaviors. To limit over-segmentation
in videos whose short nodes vary little, we set a fixed lower bound
$T_{\min}$ based on the distribution of $T_{\mathrm{short}}$ across a subset
of videos sampled from the full dataset and manual inspection of action
granularity. If $\mathcal{S}_K$ is empty, we use $T=T_{\min}$.
The two-second span only selects reference nodes; it neither fixes the lengths
of retained intervals nor imposes a minimum duration.

We traverse the tree from the root downward, retaining any original leaf we reach.
For an internal node, if its linkage distance does not exceed the threshold,
we retain it as a leaf of the pruned tree and stop
expanding its descendants. If the distance exceeds the threshold, we retain
the current node and continue examining its children. Thus, when a
longer-duration atomic action has been subdivided into visually similar
intervals, pruning can retain the node covering the complete action and
stop further expansion.

\begin{figure}[!htb]
  \centering
  \includegraphics[width=\linewidth]{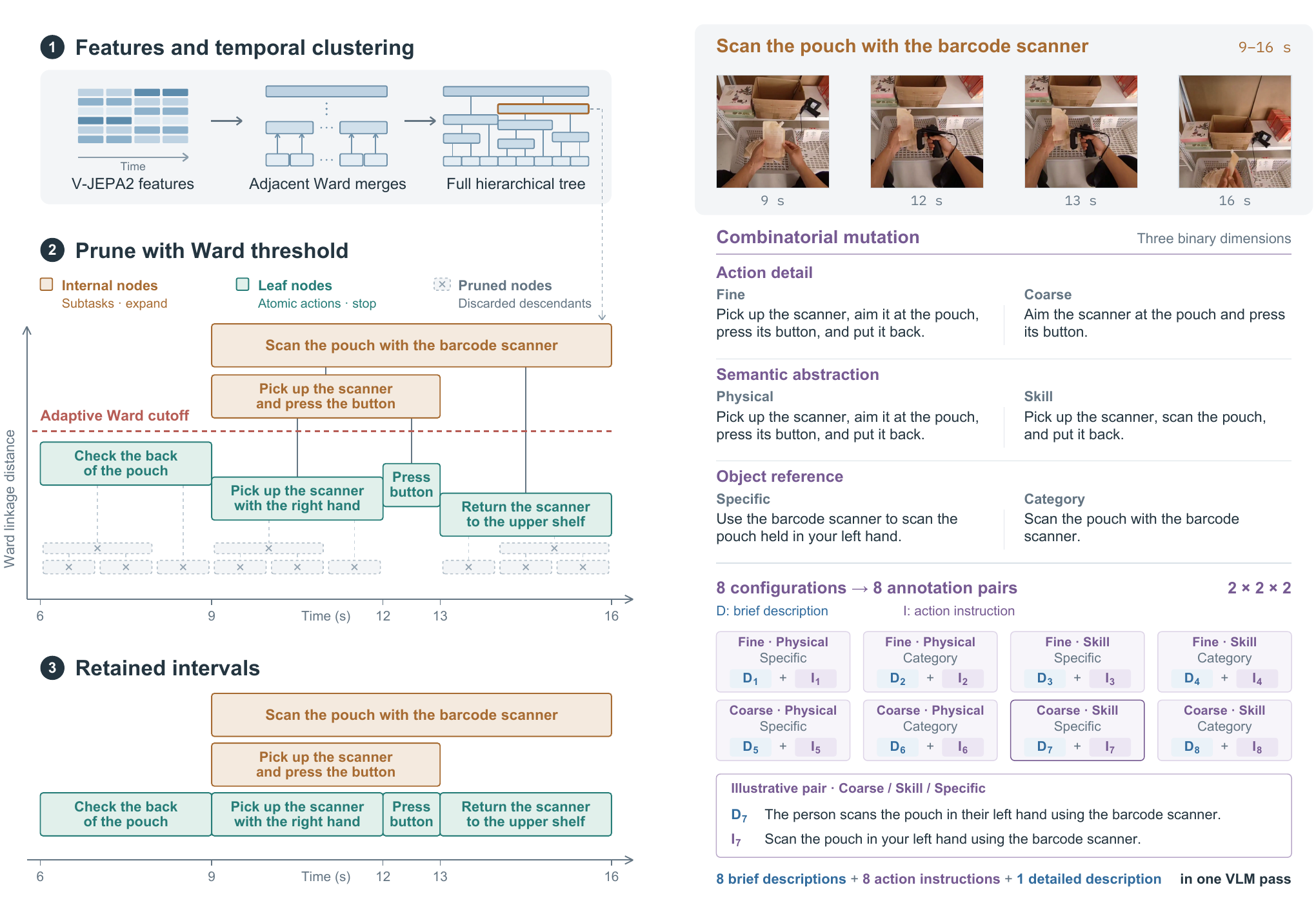}
  \par
  \captionsetup[subfigure]{skip=2pt,font=small}
  \begin{subfigure}[t]{0.4852\linewidth}
    \caption{Adaptive tree pruning}
    \label{fig:adaptive-tree-pruning}
  \end{subfigure}\hfill
  \begin{subfigure}[t]{0.5025\linewidth}
    \caption{Node mutation}
    \label{fig:node-mutation}
  \end{subfigure}
  \caption{Adaptive tree pruning and node mutation.
  (a) Pruning retains local actions and their parent intervals at different
  temporal scales. (b) Combinations of linguistic choices yield
  description--instruction pairs for the same behavior.
  Ward heights, pruned descendants, and language examples are illustrative.}
  \label{fig:instruction-tree-pruning-mutation}
\end{figure}

Figure~\ref{fig:instruction-tree-pruning-mutation}(a) illustrates this process
using the pouch demonstration. The ``Check the back of the pouch'' interval
at 6--9\,s is retained
as a complete atomic action, and its subdivisions are pruned. The
pouch-scanning interval at 9--16\,s is expanded further, allowing the brief
press of the scanner button at 12--13\,s to remain as an original leaf.
The longer scanning node is
also retained to provide a demonstration for instructions specifying the
entire operation. The resulting node set therefore includes atomic actions
of different durations as well as longer sequences containing multiple
actions. The four levels of Equation~(\ref{eq:k32-spectrum}) therefore do
not correspond one-to-one to tree depths. The depth of each branch adapts to
the structure of the demonstration: a long but visually uniform action
remains a single leaf, whereas a short sequence of distinct actions is
expanded further. Nodes at the same depth may thus specify behaviors of
different granularity, and the instructions of each node are written for the
behavior its interval actually contains. Subsequent captioning and instruction generation use these
intervals to supervise behaviors with different scopes.

\FloatBarrier

\subsubsection{Node Captioning and Mutation}
\label{sec:k32-node-mutation}

Once a behavioral interval has been selected, the same behavior can be
expressed at different levels of detail and abstraction, with different ways
of referring to objects. A user may enumerate the operational steps or
request the behavior using a concise activity name. To cover these
differences, we apply \textbf{node mutation} to each retained node,
systematically expanding its language annotations along predefined
dimensions to produce multiple requests for the same behavior. Applying
this process to nodes at different temporal scales extracts diverse
instruction expressions from each demonstration, providing supervision
for understanding user intent across the instruction spectrum.

Let $N$ denote the number of mutation configurations. For each node, we
provide its video segment to an offline annotation VLM and jointly generate
one detailed description and $N$ annotation pairs in a single inference pass.
Each pair $(D_i,I_i)$, $i=1,\ldots,N$, contains a brief description and a
corresponding action instruction under the same mutation configuration.
The detailed
description records the scene, the objects involved, and the temporal
progression of actions, spatial relations, and object-state changes.
Brief descriptions summarize the observed behavior in different ways,
while action instructions express it as requests a user could issue.
The prompt specifies both the annotation content and the mutation
dimensions, allowing captioning and instruction augmentation to be
performed together for each node. During video--latent training, the default
sampler gives brief descriptions and action instructions equal weight. Other
sources use the text-field mixtures specified in
Section~\ref{sec:k32-stagewise-training}. In either case, the selected
node supplies language for a window within its annotated interval. Thus, the model learns to predict
the observed video and available action targets from both descriptive and
imperative forms of language.

Node mutation forms configurations by combining choices along three
linguistic dimensions: action detail, semantic abstraction, and object
reference. With $M$ choices per dimension, their combinations yield
$N=M^3$ configurations. In our implementation, $M=2$ and hence $N=8$.
Figure~\ref{fig:instruction-tree-pruning-mutation}(b)
illustrates each dimension using the pouch-scanning node at 9--16\,s.
\textbf{Action detail} controls how explicitly the execution steps are stated.
Holding physical wording and object reference fixed, \emph{Fine} specifies
``Pick up the scanner, aim it at the pouch, press its button, and put it back,''
whereas \emph{Coarse} states ``Aim the scanner at the pouch and press its button.''
\textbf{Semantic abstraction} controls how those steps are expressed.
For the fine-grained sequence above, \emph{Physical} describes the interaction
as aiming the scanner and pressing its button, while \emph{Skill} names the
operation: ``Pick up the scanner, scan the pouch, and put it back.''
Both retain the pick-up and put-back steps; only the wording of the scanning
operation changes. Thus, fine and coarse instructions can each use physical
or skill-level wording.
\textbf{Object reference} controls the specificity of the target description,
for example identifying ``the pouch held in your left hand'' (\emph{Specific})
or referring to it by the category name ``the pouch'' (\emph{Category}).
Combining these dimensions yields requests that differ in detail,
abstraction, and object reference, providing different forms of requests
that the same demonstrated operation can satisfy.

The choices along all three dimensions are constrained by target
identifiability and consistency with the observed behavior. Each variant
must preserve the action, target object, and spatial relations
needed to interpret the request. For example, when ``held in your left
hand'' is necessary to distinguish the target pouch, a simplified
instruction must retain enough information to identify that target.
Likewise, requests that summarize the operational steps must remain
supported by the demonstrated behavior. This constrained, combinatorial
augmentation allows one behavior to provide training examples for
multiple forms of expression, helping the model identify the requested
operation across different levels of detail and abstraction.

\subsection{Dual Action Supervision for Execution}
\label{sec:k32-execution-supervision}
\label{sec:k32-two-actions}

The instruction tree specifies, for every interval of an episode, which behavior an instruction asks for, but it does not by itself teach the model how to carry that behavior out. This is the second requirement of Section~\ref{sec:k32-preliminaries}: execution, which must hold across embodiments, scenes, and tasks, with only a few demonstrations for adaptation. Over the same intervals that the tree annotates, egocentric video supervises the generation interface directly, since it records how the future unfolds; the prediction interface, however, needs action targets. Real-robot trajectories supply exact joint and end-effector commands, yet hardware collection limits their scene and object diversity. Egocentric human videos span a far broader range of everyday interactions, but they carry no native control commands, so action targets must be derived from the video itself.

There are two ways to derive them, and each serves only part of the execution requirement. Reconstructing human hand and body motion yields explicit physical actions that can be aligned with robot controls and executed on a target embodiment, but only for clips whose reconstructions are reliable. Inferring latent actions from visual transitions yields motion targets for every clip, capturing interaction priors across the full diversity of scenes and tasks, but in a learned code space that no robot can execute directly. Relying on physical actions alone forgoes much of the motion experience in the video; relying on latent actions alone leaves the mapping to executable actions to be learned from a few target-robot demonstrations during post-training.

We therefore extract both representations in parallel from every training video and use them as dual action supervision. Latent actions supply visuomotor priors at the full scale of the data, and real actions in OmniUAS ground these priors in physical control shared by humans and robots. Because both are derived from the same motion segments, they form paired targets wherever real actions are available, which allows Latent2Real (Section~\ref{sec:k32-latent2real}) to carry the priors learned from latent supervision over to explicit actions. The rest of this section describes how latent actions are extracted and how real actions are represented in OmniUAS.

\paragraph{Latent actions.}
We adopt CD-LAM~\cite{wei2026cdlam} as the latent action model and keep its pretrained encoder frozen. CD-LAM learns a 32-dimensional code per frame transition through a reconstruction bottleneck, so that the code summarizes motion-induced visual change. We apply the encoder to spatially preprocessed adjacent frames $(\widetilde I_{t-1}, \widetilde I_t)$ at each video's native frame rate and take the posterior mean as the deterministic target:
\begin{equation}
z_t=\mathbb E_{q_\theta(z\mid\widetilde I_{t-1},\widetilde I_t)}[z]
=\mu_\theta(\widetilde I_{t-1},\widetilde I_t)\in\mathbb R^{32}.
\label{eq:kairos-latent}
\end{equation}
We normalize the codes with source-specific 1st and 99th percentile statistics.

\paragraph{Real actions.}
Real actions express motion as explicit physical quantities: end-effector and wrist poses, joint configurations, and hand geometry. Robot trajectories supply them directly, and HandMesh reconstructs them from egocentric video (Section~\ref{sec:k32-handmesh-annotation}). To let all of these sources supervise a single predictor, we express real actions in OmniUAS, described next.

\subsubsection{Omni Unified Action Space (OmniUAS)}
\label{sec:k32-wholebody}

\begin{figure}[htbp]
\centering
\includegraphics[width=\linewidth]{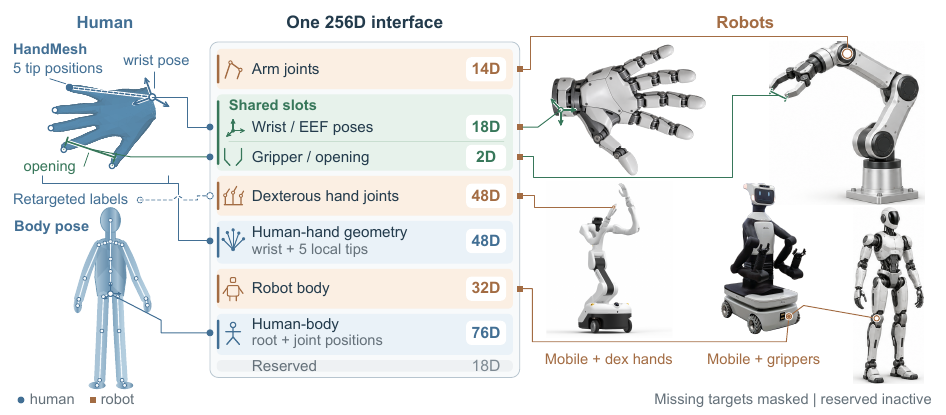}
\caption{OmniUAS uses a common 256-dimensional action space to represent arm, hand, and whole-body motion across humans and robots.}
\label{fig:k32-omni-uas}
\end{figure}

Existing cross-embodiment policies face a trade-off between interface generality and direct output-head sharing: HPT~\cite{k32_hpt} attaches embodiment-specific stems and heads to a shared trunk---preventing human motion and heterogeneous robots from directly supervising a single action head---whereas RT-X~\cite{k32_rtx} compresses control into a 7D single-arm end-effector vector that cannot express bimanual coordination, multi-fingered dexterous hands, or humanoid whole-body motion. Inspired by the physical-slot design of RDT-1B~\cite{k32_rdt}, OmniUAS unifies human and robot states and actions within a fixed 256-dimensional physical-semantic layout (Figure~\ref{fig:k32-omni-uas}, Table~\ref{tab:k32-uas-layout}) predicted by a single real-domain output head in the Action DiT. Physically homologous quantities across embodiments share identical slots, heterogeneous kinematic parameterizations occupy dedicated blocks, and per-channel validity masks activate only the slots populated in a given sample---allowing tabletop arms, bimanual dexterous hands, wheeled manipulators, full-body humanoids, and 3D human reconstructions to jointly train one shared physical predictor.

\begin{table}[htbp]
\centering
\caption{OmniUAS 256D state and action slot layout. $S_0$ denotes the initial state of the action chunk. Dimension counts denote allocated capacity; validity masks select active slots per sample, and dataset adapters specify native joint ordering, units, and auxiliary or torso slot semantics.}
\label{tab:k32-uas-layout}
\small
\setlength{\tabcolsep}{3.5pt}
\renewcommand{\arraystretch}{1.12}
\begin{tabularx}{\linewidth}{@{}l c r l >{\raggedright\arraybackslash}X@{}}
\toprule
Component & Slots & Dim & Action Mode & Physical Representation \\
\midrule
Arm joints & 1--14 & 14 & Abs.\ joint & Up to 7 joint angles/targets per arm (left, right). \\
End-effector poses & 15--32 & 18 & Rel.\ to $S_0$ & Left/right wrist or EEF 3D position + 6D rotation~\cite{k32_rotation6d}. \\
Grippers & 33--34 & 2 & $[0,1]$ / pct. & Parallel-jaw openness $[0,1]$ or human thumb--index aperture proxy. \\
Dexterous hand joints & 35--82 & 48 & Abs.\ joint & Up to 24 finger joint channels per hand (left, right). \\
Human-hand geometry & 83--130 & 48 & Rel.\ to $S_0$ & Wrist: 3D position + 6D rotation per hand. \\
 & & & Abs.\ local & Fingertips: five wrist-local 3D positions per hand. \\
Waist & 131--135 & 5 & Rel.\ to $S_0$ & Yaw, pitch, roll, and two auxiliary torso DoFs. \\
Head & 136--137 & 2 & Rel.\ to $S_0$ & Pan (yaw) and tilt (pitch) angles. \\
Chassis & 138--144 & 7 & Rel.\ to $S_0$ & Mobile-base 3D position + orientation quaternion in navigation frame. \\
Torso & 145--150 & 6 & Dataset-def. & Embodiment-declared auxiliary torso control channels. \\
Leg joints & 151--162 & 12 & Abs.\ joint & Up to 6 joint angle channels per humanoid leg. \\
Human-body root & 163--169 & 7 & Rel.\ to $S_0$ & Pelvis 3D position + orientation quaternion. \\
Human-body joints & 170--238 & 69 & Abs.\ local & 3D positions of 23 non-root joints in pelvis-local coordinates. \\
Reserved & 239--256 & 18 & Masked & Inactive channels reserved for future sensors and embodiments. \\
\midrule
Total & 1--256 & 256 & --- & \\
\bottomrule
\end{tabularx}
\end{table}

In particular, rather than sharing robot leg-joint slots (151--162), which parameterize joint angles, human whole-body motion occupies dedicated blocks (163--238) represented jointly by a root pose and local joint positions. Human-body root slots (163--169) record the pelvis position and orientation, while human-body joint slots (170--238) record the positions of the 23 non-root joints in a pelvis-local frame at each timestep. This frame is centered at the pelvis and oriented with it. Existing whole-body motion annotations from public sources are mapped to the corresponding human-body slots.

In addition to the EEF wrist-pose slots (15--32), HandMesh retains two mutually exclusive hand representations, \texttt{geom} and \texttt{dex}: \texttt{geom} writes each hand's wrist pose and five wrist-local fingertip positions to the human-hand geometry slots (83--130), and writes the Euclidean distance between the thumb and index fingertips to the Gripper slots (33--34) as an openness proxy, describing geometry corresponding to the human hand shape in the images without directly specifying the target hand joints; \texttt{dex} replaces the human-hand geometry and openness proxy with a retargeted 6-dimensional Linker Hand O6 joint configuration per hand, written to the dexterous-hand joint slots (35--82), directly representing the target hand joint state. To support learning both human-hand geometry and target hand joint configurations, training randomly uses either \texttt{geom} or \texttt{dex}, while always retaining shared wrist-pose supervision. HandMesh's geometric reconstruction and the generation of O6 configurations are described in Section~\ref{sec:k32-handmesh-annotation}.

\paragraph{State and action values.}
State observations retain their absolute (non-differenced) values across all channels in their respective coordinate frames, whereas action targets are parameterized either as direct target-time values or as relative increments with respect to the chunk-start initial state $S_0$ (Table~\ref{tab:k32-uas-layout}). Specifically, joint-space action targets (arm, leg, and dexterous-hand joints) and local geometric targets (wrist-local fingertips and pelvis-local human-body joints) retain their target-time values directly without temporal differencing from $S_0$. By contrast, waist and head joint targets, as well as the poses of the end effectors, wrists, mobile chassis, and human-body root, are expressed relative to $S_0$. End-effector and wrist poses are converted to camera coordinates when usable camera extrinsics are available. From a target pose at step $t$ and its reference pose in $S_0$ expressed in the same coordinate frame, the relative pose target is computed as
\begin{equation}
\Delta p_t=p_t^A-p_0^S,\qquad
\Delta R_t=R_t^A(R_0^S)^{\mathsf T},
\label{eq:k32-relative-pose}
\end{equation}
where $p$ and $R$ denote 3D position and rotation matrix, superscripts $A$ and $S$ denote the action target and initial state, respectively, and $\Delta R_t$ is encoded as a 6D rotation or unit quaternion according to each block's representation in Table~\ref{tab:k32-uas-layout}. If either the step-$t$ target pose or the chunk-start reference pose in $S_0$ is unavailable, supervision for that relative-pose component is masked out as invalid rather than falling back to an absolute pose value.

In the Gripper slots, robot gripper openness is encoded in $[0,1]$, with 0 denoting closed and 1 denoting open. Human-hand openness is linearly normalized using the 1st and 99th percentiles and clipped to $[-1,1]$, with larger values indicating greater hand openness.

The other continuous channels in OmniUAS follow the percentile normalization and clipping rule described above.

\subsection{Scaling Egocentric Data}
\label{sec:k32-scaling-data}

\label{sec:k32-appendix-data}

We scale steerability-centric supervision across a combined raw corpus of 241,435 hours spanning everyday egocentric human activities and multi-embodiment robot trajectories. This section introduces our automated curation and multimodal annotation pipeline (Section~\ref{sec:k32-data-pipeline}), analyzes the semantic and temporal distributions of the resulting data (Section~\ref{sec:k32-data-statistics}), and describes the engineering infrastructure for distributed cluster processing, two-level lazy-deserialization indexing, and multi-FPS spatiotemporal bucketing (Section~\ref{sec:k32-data-infra}).

\subsubsection{Data Pipeline}
\label{sec:k32-data-pipeline}

\begin{figure}[!h]
  \centering
  \includegraphics[width=\linewidth]{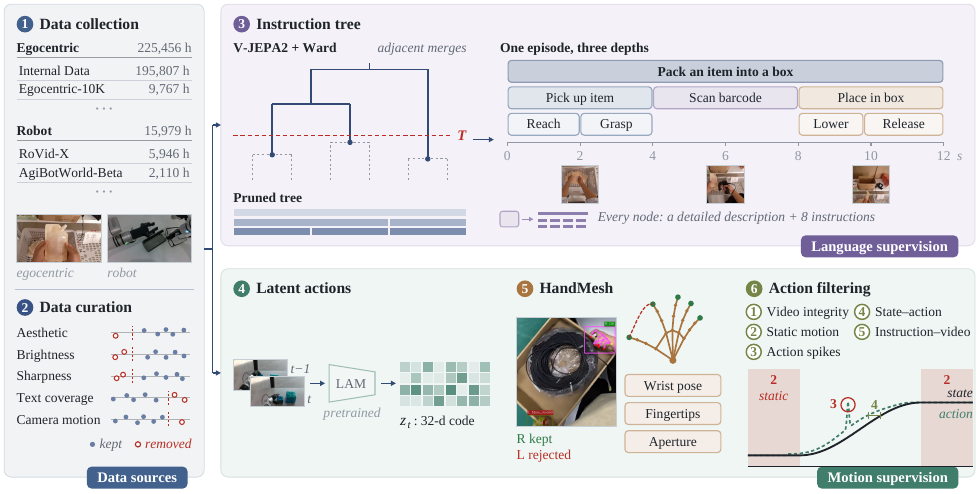}
  \caption{Overview of the Kairos~3.2 data pipeline: data collection, video quality screening, instruction-tree construction and annotation, latent-action extraction, HandMesh reconstruction, and robot action filtering. The instruction-tree panel illustrates a demonstration at three temporal depths. After instruction-tree construction, latent-action extraction and HandMesh reconstruction run in parallel; action filtering checks robot episodes. Screening scores, tree heights, latent values, and the joint trace are schematic.}
  \label{fig:kairos-temporal-pipeline}
\end{figure}

As shown in Figure~\ref{fig:kairos-temporal-pipeline}, we first collect 225,456\,h of egocentric video from internal and public sources and 15,979\,h of robot recordings with available state and action annotations. We then screen all videos using aesthetic, brightness, sharpness, text-coverage, and camera-motion operators, retaining clips for language and motion supervision.

\begin{samepage}
For language supervision, we build instruction trees from the retained clips. We cluster V-JEPA~2 features with adjacency-constrained Ward linkage and collapse subtrees whose linkage distance is at most the pruning threshold. A VLM then annotates each retained node with one detailed description and eight description--instruction pairs (Section~\ref{sec:k32-instruction-tree}). All egocentric annotations are checked against their corresponding video segments.

\end{samepage}

\phantomsection
\label{sec:k32-handmesh-annotation}
After instruction-tree construction, latent extraction and HandMesh run in parallel. We apply the pretrained latent action model (LAM) in Section~\ref{sec:k32-two-actions} to frame pairs to obtain latent-action targets. Each transition retains its source timestamp, which physical-time RoPE maps alongside video positions to a shared temporal reference (Section~\ref{sec:k32-native-world-action}). The index $t$ advances along the source annotation grid; when labels are computed every other source frame, only those transition endpoints supervise the latent-action sequence (Section~\ref{sec:k32-attention-routing}). For egocentric videos, HandMesh uses WiLoR~\cite{k32_wilor} for hand detection, HaMeR~\cite{k32_hamer} with MANO~\cite{k32_mano} for hand reconstruction, VGGT~\cite{k32_vggt} for camera intrinsics, and Pi3~\cite{k32_pi3} for camera pose and depth. We filter reconstruction windows using hand and camera validity, projection consistency, track duration, and motion-outlier checks, also checking relative hand positions and identity consistency when both hands are available. The retained wrist poses, wrist-local fingertip positions, and thumb--index aperture use the OmniUAS conventions in Section~\ref{sec:k32-wholebody}.

Offline, we apply forward kinematics to the reconstructed MANO pose and shape parameters and add fingertip positions to obtain 21 keypoints per hand. We then feed these keypoints into GeoRT to generate a 6-dimensional O6 joint configuration per hand for use in dex's dexterous-hand joint slots.

For robot episodes, action filtering verifies video integrity, trims stationary prefixes and suffixes, and excludes episodes with insufficient motion. It also detects action spikes, compares state and action trajectories after lag alignment, and checks instructions against their videos. Finally, for retained robot and reconstructed human samples, separate state and action masks mark validity per channel and timestep. Missing values, padding, and unused slots are masked, while valid zeros remain usable. A sample with only one reliable hand still supervises that hand's motion. Valid states provide conditioning, and only valid action targets contribute to the training loss (Section~\ref{sec:k32-stagewise-training}).

\subsubsection{Data Statistics}
\label{sec:k32-data-statistics}

\begin{figure}[!htbp]
  \centering
  \includegraphics[width=\linewidth]{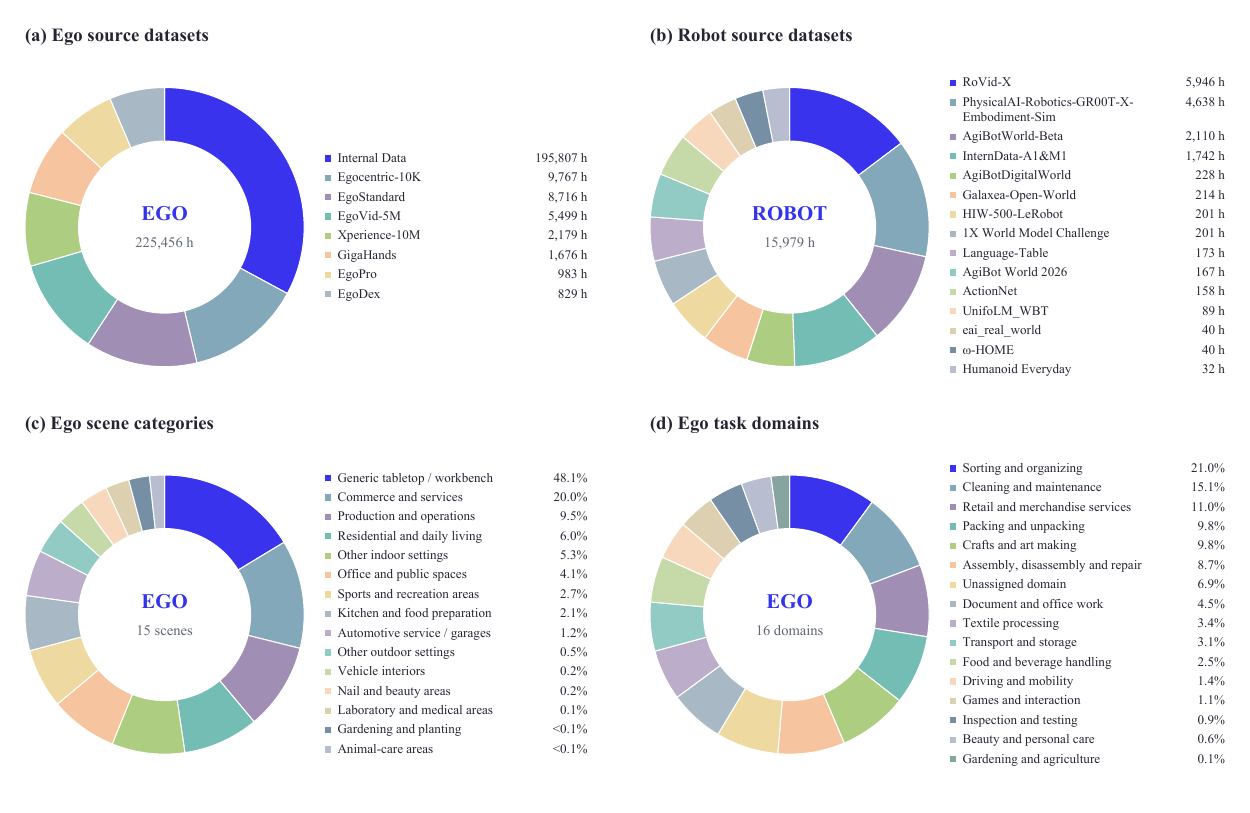}
  \caption{Data scale and distribution: Ego and robot source datasets (a,b), and Ego scene categories and task domains (c,d). Sector angles use independently normalized 0.3-power weights; legends report original hours or label percentages.}
  \label{fig:kairos-robot-ego-data-distribution}
  \label{fig:kairos-data-distribution}
\end{figure}

\paragraph{Data distribution.}
Our collection comprises 241,435 hours: 225,456 hours of egocentric video from in-house recordings and seven public datasets~\cite{buildaiegocentric10k2025,lightwheel2026egosuite,Wang:2024:EgoVid,xperience_10m,fu2025gigahands,hoque2026egodex}, and 15,979 hours of robot recordings from in-house recordings and 15 public datasets~\cite{deng2026rethinking,nvidia2025gr00txembodimentsim,AgiBotWorldContributors2025AgiBotWC,contributors2025agibotdigitalworld,galaxea2025,hiw500_2026,1X_Technologies_1X_World_Model_2024,lynch2022interactivelanguage,agibotworld2026,fourier2025actionnet,unitree2026unifolmwbt,cognition2action2026eairealworld,li2026omega0,zhao2025humanoideveryday} (Figure~\ref{fig:kairos-robot-ego-data-distribution}a,b). Internal data account for 86.8\% of egocentric hours, while the four largest robot sources contribute 90.3\% of robot hours. Egocentric annotations cover 15 scene categories and 16 task domains (Figure~\ref{fig:kairos-data-distribution}c,d), led by tabletop/workbench scenes (48.1\%) and sorting and organizing (21.0\%), respectively.

\begin{figure}[!htbp]
  \centering
  \includegraphics[width=\linewidth,trim=23.5bp 0bp 0bp 0bp,clip]{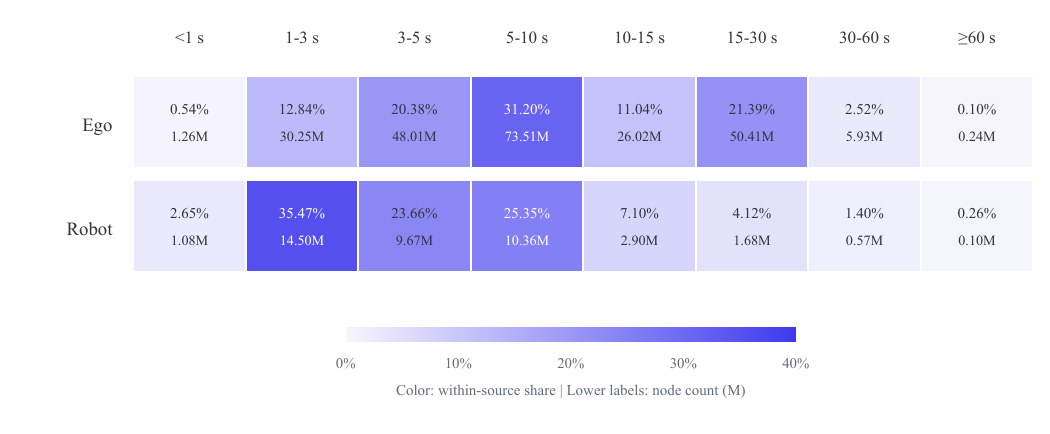}
  \caption{Duration distributions of egocentric and robot instruction-tree nodes. Upper cell labels and colors report percentages within each source type; lower labels give node counts in millions (M), rounded to two decimals. Bins are left-closed and right-open, except the first excludes zero.}
  \label{fig:k32-node-duration}
\end{figure}

\FloatBarrier
\paragraph{Instruction distribution.}
We construct instruction trees for 48,682,584 demonstrations, yielding 286,134,782 nodes and 2,289,078,256 action instructions that cover 3,070 distinct action verbs and 6,547 manipulated-object categories. Figure~\ref{fig:k32-node-duration} reports node durations on a statistical subset of the instruction trees. Nodes lasting at least 15 seconds account for 24.01\% of egocentric nodes and 5.77\% of robot nodes, showing a higher share of longer behavioral intervals in egocentric data. Duration describes temporal extent; semantic granularity depends on the behavior contained in each interval.

\FloatBarrier

\begin{samepage}
\subsubsection{Data Infrastructure}
\label{sec:k32-data-infra}

Scaling video--action training data involves growth in both volume and source diversity. Larger datasets increase the workload for offline annotation and training input preparation, while greater training parallelism raises the required data delivery rate. More diverse sources require sampling and batching to accommodate differences in frame rate, aspect ratio, and available duration. This section describes the corresponding designs for offline processing, training data access and recovery, and spatial and temporal sampling.

\end{samepage}

\noindent\textbf{Parallel Processing.} We parallelize instruction tree construction across videos, using Daft/Ray to manage CPU/GPU allocations and task concurrency for efficient cluster utilization. Node captioning and instruction generation are constrained by bandwidth and service request limits. We regulate request concurrency and rate to improve effective throughput while reducing the risk of silent failures. Intermediate outputs and input manifests link the processing stages. Saved results can be reused on resumption, reducing redundant computation after interruptions or failures.

\noindent\textbf{Training Data Access and Recovery.} We adopt a two-level data access design to limit startup time and memory use. A compact index supports sampling-pool initialization, while full annotation records are loaded and parsed only when their samples are selected. We use dataset-specific consumption masks to efficiently exclude previously consumed samples when resuming training with newly added data. For source videos stored in fragmented MP4 containers, we reorganize the container layout offline to reduce remote seeks needed to retrieve scattered fragment metadata. At training time, a sample typically uses a single video window. We use video metadata to locate the corresponding segment and prepare the frames needed for that window.

\noindent\textbf{Spatial--Temporal Sampling.} To accommodate data with different aspect ratios, resolutions, and frame rates, our training data pipeline combines spatial--temporal bucketing with configurable sampling. Spatial buckets support multiple aspect ratios and resolutions, while temporal sampling accommodates varying frame rates and window durations. Samples with compatible spatial dimensions and sequence lengths are then grouped into training batches. For longer video windows, we use sparser frame sampling to extend temporal coverage while limiting growth in the number of input frames and the associated computational cost.

\section{Latent2Real}
\label{sec:k32-latent2real}
\label{sec:k32-pretraining-overview}

\begin{figure}[t]
\centering
\includegraphics[width=\linewidth]{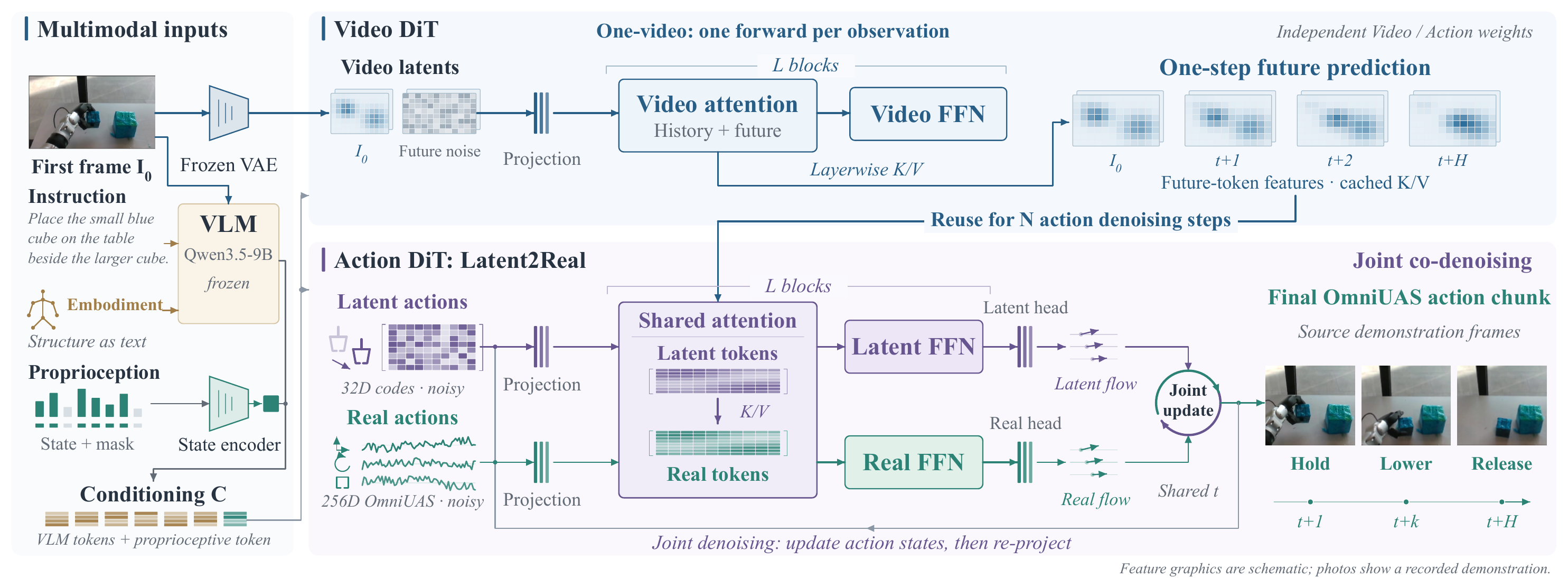}
\caption{\textbf{Kairos~3.2 architecture.} The VLM and state encoder produce the conditioning. The Video DiT encodes the observed history and noisy future slots in one pass. The Action DiT reuses their cached keys and values at every denoising step. The Latent2Real Action DiT jointly co-denoises 32D latent and 256D OmniUAS real actions with shared attention and domain-specific FFNs and heads, outputting the final OmniUAS action chunk.}
\label{fig:k32-architecture}
\end{figure}

Translating the multi-granularity language and dual action supervision of Section~\ref{sec:k32-steerability-scaling} into a low-latency, cross-embodiment physical executor poses two core architectural challenges. First, compact 32-dimensional visual transition codes and sparsely masked 256-dimensional OmniUAS physical coordinates inhabit starkly heterogeneous manifolds: naive full parameter sharing induces destructive gradient interference, whereas isolating the action backbone severs the transfer of visuomotor priors learned from unlabeled human videos to physical control. Second, closed-loop execution in physical agents demands low-latency response and cannot afford multi-step iterative video diffusion sampling at every control chunk, yet resolving action ambiguity in multimodal scenes still requires predictive future visual context. We address both challenges through \textbf{Latent2Real} (Figure~\ref{fig:k32-architecture}): building on an upgraded Kairos~3.1 world-action backbone (Section~\ref{sec:k32-native-world-action}), we introduce a nested MoT-in-MoT Dual-FFN Action DiT (Section~\ref{sec:k32-dual-action}), couple single-pass future video prediction under a foresight-causal mask with joint latent--physical action co-denoising (Section~\ref{sec:k32-attention-routing}), and train the model under a progressive pretraining curriculum (Section~\ref{sec:k32-stagewise-training}).

\subsection{Preliminaries: Native World-Action Architecture}
\label{sec:k32-native-world-action}

Kairos~3.2 builds on the native world-action architecture of Kairos~3.1~\cite{kairos2026kairos31}, unifying understanding, generation, and prediction. A vision-language model (VLM) encodes the instruction and visual observations into contextual features. A video variational autoencoder (VAE) encodes visual history into video latents. Conditioned on this history and the VLM context, the Video DiT models future observations in the video latent space, while the Action DiT predicts motion sequences. The two diffusion-transformer branches~\cite{peebles2023scalable} interact through masked attention, allowing action prediction to use visual context. Video latents represent observations, while the latent-action codes defined in Section~\ref{sec:k32-two-actions} represent motion-related changes between frames.

\paragraph{Denoising backbones.}
The Video DiT has 4.05B parameters across 32 blocks, with a hidden width of 2,560 and a feed-forward width of 10,240. Its attention pattern repeats every four blocks. Two sliding-window attention layers are followed by a dilated sliding-window layer with dilation 4, then by a Gated DeltaNet layer that computes its state updates in chunks and gates the output. The Action DiT has 1.24B parameters across 32 blocks and uses masked softmax attention throughout. Its hidden width is 1,024, and each action stream has its own feed-forward network of width 4,096 (Section~\ref{sec:k32-dual-action}). Both DiTs project attention features to 2,560 dimensions across 20 heads. The two denoisers together contain 5.29B parameters. Including the frozen VLM (9.41B, including its language-model head) and VAE (0.71B across encoder and decoder), the full model contains 15.41B distinct parameters. Figure~\ref{fig:k32-co-denoising} marks the modules updated in each pretraining mode on the inference diagram.

\paragraph{Video representation.}
We replace the Wan2.1 VAE with the Wan2.2 VAE used in TI2V-5B, doubling the spatial stride from 8 to 16 along each axis while retaining the temporal stride of 4. We keep the VAE frozen throughout pretraining and initialize the Video DiT from the video branch of the Kairos~3.1 checkpoint. For the same video window, input resolution, and DiT patch size, this reduces the video token count to one quarter of its previous value when both spatial grids tile the input without padding. The Video DiT therefore processes fewer tokens during training, and the Action DiT attends to fewer visual positions when predicting actions at inference.

\paragraph{Multimodal instruction conditioning.}
We scale the VLM from Qwen3.5-2B to Qwen3.5-9B~\cite{qwen3.5}. We encode each prompt with thinking disabled, discard the chat-template prefix, and pass the 4,096-dimensional token states from the final language-model layer to both prediction branches. The VLM remains frozen in all three pretraining modes. When robot state is available, a state encoder consisting of a two-layer MLP (Linear--SiLU--Linear) encodes it as a state token appended to the conditioning context.

\paragraph{Embodiment conditioning.}
An embodiment prompt prepends a textual description of the robot type, arm configuration, and camera view or multi-view layout to the task instruction. The VLM encodes this description together with the task, making the embodiment and observation setup explicit in the prediction context. This conditioning is intended to reduce ambiguity when similar instructions occur across different embodiments.

Only robot samples with multi-view observations use this prefix; human samples use ordinary task prompts without an embodiment prefix.

The current method uses the following template for multi-view robot prompts:
\begin{quote}
\raggedright
The video shows \texttt{\{robot\_subject\}} operating with \texttt{\{arm\_configuration\}}.\\
The robot is observed in a composite view where \texttt{\{spatial\_layout\_description\}}.\\
\texttt{\{original\_instruction\}}
\end{quote}
Camera-view descriptions within the spatial layout may include, for example, ``the head camera'', ``the left wrist camera'', ``the right wrist camera'', or ``the high-mounted camera'', among others.

\paragraph{Physical-time positional encoding.}
We use physical-time rotary positional encoding (RoPE) to give video and action positions a shared temporal reference. The two streams may sample a common window at different rates, and the VAE further compresses the video sequence in time, so their raw sequence indices need not refer to corresponding moments. We therefore derive video-latent and action positions from elapsed physical time measured from the observation at the chunk start. Both streams map these times onto the same RoPE scale and use the video's temporal frequency basis, giving positions at the same physical time the same temporal phase. The same encoding lets video clips sampled at different frame rates share one time scale: when clips of different durations are resampled to the same number of frames (Section~\ref{sec:k32-stagewise-training}), positions still reflect elapsed seconds rather than frame indices, so motion speed is not confounded with sampling density.

\subsection{Latent2Real Action DiT}
\label{sec:k32-dual-action}

Steerability-centric scaling requires turning interaction priors from over 200K hours of unlabeled video into accurate physical control across scarce robot embodiments. To this end, Kairos~3.2 extends the dual-branch architecture of Kairos~3.1~\cite{kairos2026kairos31} so that the action backbone jointly models two complementary representations: the \textbf{latent domain} adopts the 32-dimensional inter-frame visual transition codes extracted in Section~\ref{sec:k32-two-actions}, enabling videos without physical action labels to supply scalable motion supervision; the \textbf{real domain} adopts the 256-dimensional OmniUAS defined in Section~\ref{sec:k32-wholebody} to specify explicit cross-embodiment control targets. Crucially, this partition is governed strictly by \emph{representation format rather than data source}---both 3D-reconstructed human motion and native robot trajectories mapped into OmniUAS slots supervise the real domain, whereas frame-to-frame transition codes extracted from either human or robot videos supervise the latent domain.

\paragraph{Shared alignment and decoupled transformation.}
The 32-dimensional latent codes form compact, globally coupled motion summaries driven by visual reconstruction, whereas the 256-dimensional OmniUAS partitions control by anatomical and mechanical structure into semantic slots carrying explicit physical units, local reference frames, joint couplings, and contact-dynamics constraints. Forcing both domains to share all network weights requires a single set of projections and feed-forward transformations to accommodate two output spaces with starkly different local geometries and numerical distributions, inducing cross-domain gradient interference and representational compromise. Conversely, splitting the predictor into two fully separate networks with no shared parameters isolates optimization conflicts at the cost of severing the transfer of cross-modal temporal alignment shaped by massive unlabeled video---namely locating interaction targets from multi-granularity instructions, recognizing phase transitions, and regulating motion pacing---to physical control. The action backbone should therefore share cross-modal context reading and conditioning modulation across domains while decoupling feature projections and channel-wise nonlinear transformations by domain.

\begin{figure}[t]
\centering
\includegraphics[width=\linewidth]{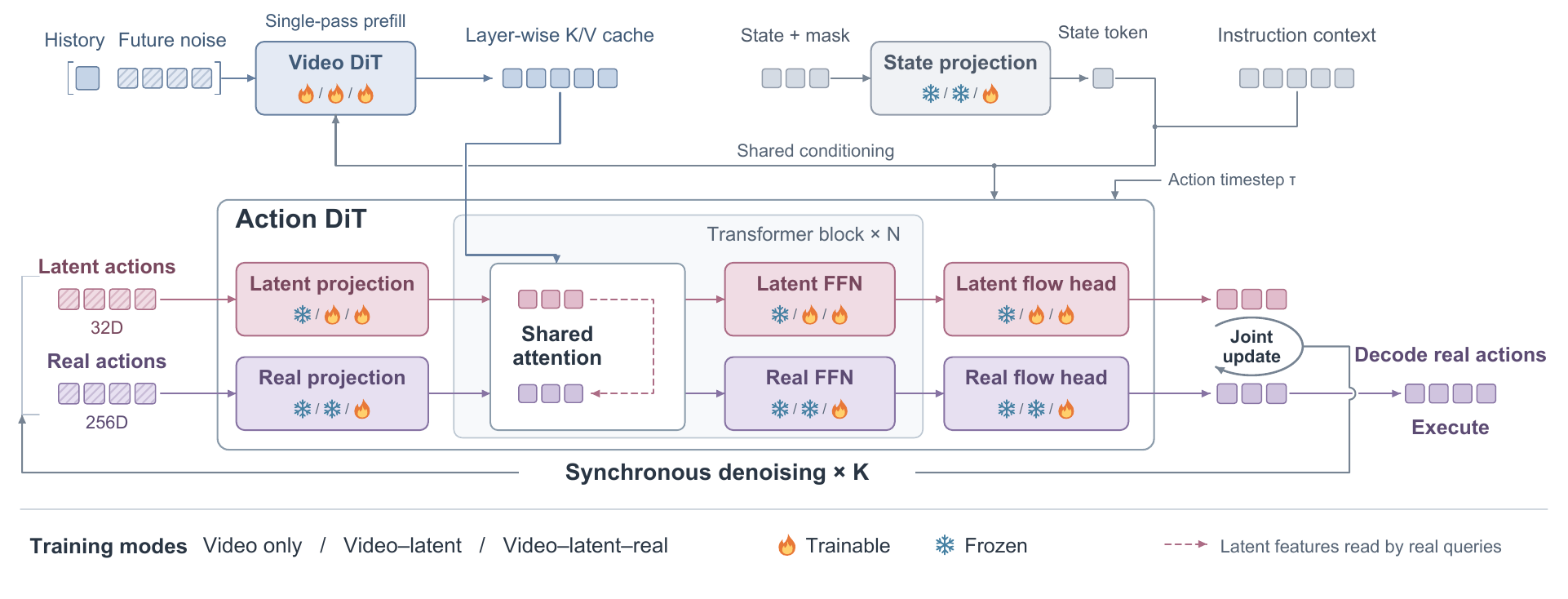}
\caption{\textbf{Latent2Real inference and pretraining modes.} One video pass supplies cached keys and values for $K$ joint latent and real action updates. Only real actions are decoded. Flames and snowflakes mark trainable and frozen modules, respectively, in video-only, video--latent and video--latent--real order.}
\label{fig:k32-co-denoising}
\end{figure}

\paragraph{Nested MoT-in-MoT with Dual-FFN.}
Figure~\ref{fig:k32-co-denoising} shows the nested \textbf{MoT-in-MoT} architecture. At the outer level, the Video DiT and the Latent2Real Action DiT have separate weights and interact through masked attention in a shared 2,560-dimensional space~\cite{liang2024mot}. At the inner level, latent and real tokens share attention (20 heads per layer) and conditioning modulation in all 32 Action DiT blocks. Each stream has its own input projection into a 1,024-dimensional hidden space, a separate width-4,096 FFN in each block, and its own flow head. The dashed arrow shows how real queries read latent features.

\paragraph{Deterministic dispatch and modular reuse.}
Because the representation domain of each input action sequence is known, the model deterministically dispatches tokens by domain label to their corresponding input projection, per-block FFN, and output head without soft-gating routing overhead: single-domain samples activate only their designated pathway, whereas samples carrying paired latent and real targets project both noised sequences separately, concatenate them along the sequence axis to traverse the shared modulation and attention layers in a single Action DiT forward pass, and slice the output sequence into the respective Dual-FFNs and velocity heads (Figure~\ref{fig:k32-co-denoising}). This symmetric hidden and FFN topology both enables smooth warm-starting of the dual-domain branches via isomorphic FFN cloning during pretraining (Section~\ref{sec:k32-stagewise-training}) and permits clean modular extraction downstream---for instance, isolating the shared attention/modulation layers together with the single real-action branch as a clean physical action encoder in our action-conditioned world model (Section~\ref{sec:k32-action-conditioned-world-model}). Having established the parameter division across modules, we next specify the direction of cross-stream attention visibility so that world generation serves closed-loop inference at low latency.

\subsection{Foresight-Causal Attention for Efficient Inference}
\label{sec:k32-attention-routing}
\label{sec:k32-inference}

\begin{figure}[H]
\centering
\includegraphics[width=\linewidth]{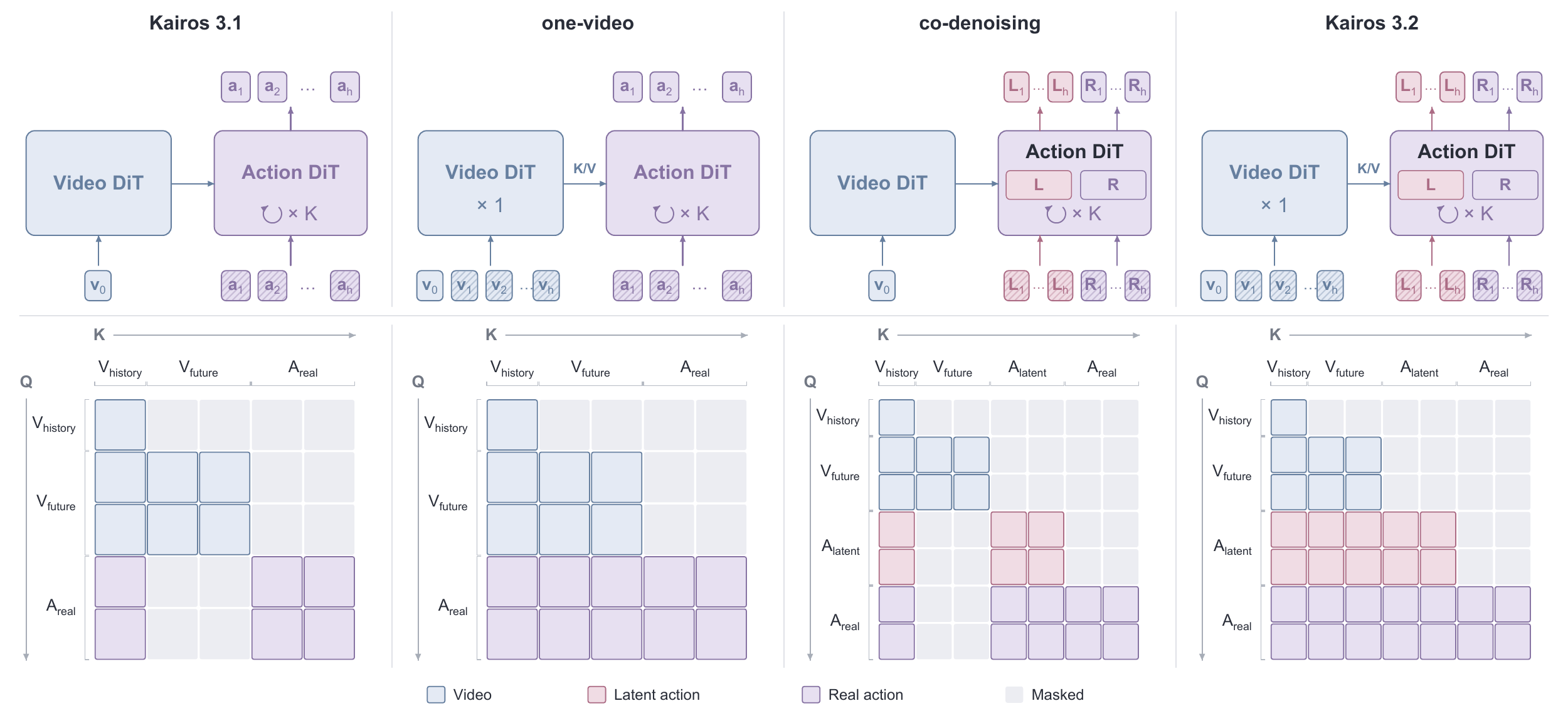}
\caption{\textbf{Action generation (top) and training attention (bottom).} Hatching marks noisy inputs and $K$ counts action denoising steps. Rows are queries and columns are keys. Visible pairs use the query stream's color. Gray marks masked pairs.}
\label{fig:k32-pipeline-attention}
\end{figure}

The four columns of Figure~\ref{fig:k32-pipeline-attention} show how access to future-video features and joint latent--real action denoising contribute to action generation. In the top row, Kairos~3.1~\cite{kairos2026kairos31} encodes the observed frame once and denoises real actions using the cached history features. \emph{one-video} adds noisy future slots to that same video pass and keeps the real-action head as the sole action output. \emph{co-denoising} keeps the history-only video pass and updates latent and real actions together at each denoising step. Kairos~3.2 combines the two mechanisms. Its \textbf{dual foresight} couples a coarse prediction of scene evolution in the cached video features with fine-grained motion in the latent actions.

\paragraph{Training attention masks.}
The bottom row of Figure~\ref{fig:k32-pipeline-attention} gives the training mask for each pipeline. All four retain future-video positions for video supervision. History queries read history, and future-video queries can read history and future video under the backbone's native spatiotemporal mask. Video queries never read actions. In the first two columns, the action sequence contains only $A_{\mathrm{real}}$. Its queries read their own sequence and $V_{\mathrm{history}}$ in both columns, and gain access to $V_{\mathrm{future}}$ in \emph{one-video}. In the last two columns, each action stream can read its own sequence, and real queries can also read $A_{\mathrm{latent}}$. Latent queries cannot read $A_{\mathrm{real}}$. Both streams read only history on the video side in \emph{co-denoising}. Both can also read future video in Kairos~3.2.

These read permissions explain how the rightmost pipeline runs. Video features depend only on fixed video inputs and conditioning, so the video K/V cache stays valid across action updates. Latent queries have the same visible streams in video--latent and paired training batches (Section~\ref{sec:k32-stagewise-training}). Real queries can therefore use the current latent features at every step while the two actions are denoised in parallel. On samples without a valid latent pair, we block real queries from reading latent keys and omit the paired latent loss.

\paragraph{Single-pass inference and its cost.}
Drawing on ForeWAM~\cite{forewam2026}, Simple-WAM~\cite{zhou2026simplewam}, and Faster-WAM~\cite{zhao2026fasterwam}, which evaluate the video backbone once at the pure-noise endpoint to retain out-of-distribution foresight gains, each control cycle feeds clean historical video latents and Gaussian-noise-initialized future slots into a single Video DiT prefill pass and caches the K/V states of all 32 layers (Figure~\ref{fig:k32-pipeline-attention}, top right). Because the pure-noise slots carry no external future signal, the cached features, inferred from visual history and multi-granularity instructions, provide a low-frequency visual sketch of target locations, obstacle layout, and interaction trends. The 32D latent and 256D real sequences then start from independent Gaussian noise. At each of the $K$ steps ($K=5$ by default), both flow heads read the same video cache and the sampler updates the two sequences together. After the final step, the embodiment adapter decodes the valid real-action channels into control commands.

Let $N_V = N_H + N_F$ denote the historical and future video tokens in a window, and $N_L$ and $N_R$ the latent and real action lengths. With video K/V computed once, the denoising computation in a control cycle costs $C_V(N_V) + K C_A(N_V, N_L, N_R)$, where $C_V$ is the cost of video prefill and $C_A$ that of one action update. Caching avoids repeated execution of the video backbone across the $K$ updates. Each action update still reads the cached video tokens, contributing $(N_L + N_R)N_V$ query--key interactions per layer. A longer video window can therefore increase both the one-time prefill cost and the cost of each action update.

For layers whose video branch uses softmax attention, let $A_V$ denote the number of query--key pairs permitted by the native intra-video mask. With both action streams active and all tokens valid, the Kairos~3.2 mask (Figure~\ref{fig:k32-pipeline-attention}, bottom right) permits
\begin{equation}
A_{\mathrm{mask}} = A_V + (N_L + N_R)N_V + N_L^2 + N_R^2 + N_R N_L
\label{eq:k32-attention-cost}
\end{equation}
query--key interactions per layer, compared with $(N_V + N_L + N_R)^2$ under full attention. The five terms count video-internal interactions, reads of video by both action streams, within-latent and within-real reads, and reads of latent keys by real queries. This expression counts allowed token pairs. Block-sparse implementations can skip completely masked computation tiles, with actual savings determined by tile size, sequence lengths, and kernel support. Projection and feed-forward layers contribute additional costs. In the eight hybrid Gated DeltaNet layers, video-internal processing uses chunkwise recurrence, while the action streams retain the same softmax read pattern across all 32 layers. During cached inference, video-internal processing runs once at prefill, and the four action-related terms recur at every denoising step.

The $4\times$ spatial token compression of the Wan2.2 VAE (Section~\ref{sec:k32-native-world-action}) further reduces the video positions processed during prefill and read by each action update. Making this inference mechanism reliable requires resolving both the supervision blind spot at the pure-noise video endpoint and the severe scale disparity across data sources during training.

\subsection{Training}
\label{sec:k32-stagewise-training}

Each pretraining batch uses one of the three modes marked inside the modules in Figure~\ref{fig:k32-co-denoising}. Reading the symbols from left to right, \textbf{video-only} updates the Video DiT alone. \textbf{Video--latent} also updates the latent projection, FFNs and flow head, along with the shared action attention and conditioning layers. \textbf{Video--latent--real} adds the real projection, FFNs and flow head, and updates the latent branch on valid pairs. The state projection is frozen in the first two modes. In the third, it receives gradients from samples with valid robot states or reconstructed human initial states (Section~\ref{sec:k32-wholebody}). The VLM and video VAE remain frozen throughout.

\paragraph{Two-axis progressive curriculum and warm-start.}
Because unlabeled videos, egocentric reconstructed human motion, and real-robot trajectories span orders-of-magnitude differences in scale, mixing them in fixed proportions risks causing the scarce physical-control branch to overfit prematurely or be overwhelmed by massive visual gradients before shared cross-modal attention matures. We therefore design a smoothly evolving, holistic two-axis progressive curriculum---\textbf{the first axis} dynamically schedules the batch sampling distribution across the three supervision modes, and \textbf{the second axis} dynamically schedules the composition of egocentric reconstructed human motion versus robot trajectories within joint batches---paired with isomorphic weight transfer for seamless transitions. Early in training before the physical control space is introduced, we warm-start the action backbone and latent branch by interpolating the pretrained multi-frame-rate Video DiT trunk weights along the hidden dimension to width $1{,}024$, concentrating on video-only and video--latent batches over the massive unlabeled corpus to establish alignment across vision, multi-granularity instructions, and inter-frame motion. Upon introducing the 256-dimensional OmniUAS real-action domain, we perform an \textbf{isomorphic FFN cloning warm-start} across all action blocks, duplicating the converged latent-stream feed-forward networks to initialize both Dual-FFN branches (retaining the latent stream's input/output heads while randomly initializing the real-stream projection heads and state encoder). As joint training advances, the first axis progressively shifts sampling weight from standalone visual--latent prior accumulation toward tri-modal joint batches and phases out standalone video--latent batches in later training---retaining video-only batches throughout to prevent generative degradation while continuing to supervise the latent branch via paired latent targets inside joint batches. Along the second axis, joint batches evolve smoothly from an early regime dominated by high-diversity egocentric human motion to absorb broad cross-scene manipulation priors toward gradually annealing onto real-robot trajectories, concentrating late-stage representational capacity on high-precision hardware dynamics and multi-view embodied control.

\paragraph{Multi-mode sampling and pure-noise alignment.}
Video-only mode randomly crops 3--15\,s spans from the instruction tree, so the Video DiT observes behaviors of different scopes, from a single atomic action to an entire subtask or task, and learns what different degrees of completion look like for each. To keep long spans affordable, each clip is uniformly resampled into 81 RGB frames and grouped into compatible resolution buckets; longer spans are therefore sampled more sparsely (about 27\,fps at 3\,s and 5.3\,fps at 15\,s), and physical-time RoPE (Section~\ref{sec:k32-native-world-action}) encodes the true inter-frame interval so that motion rates are preserved across sampling densities. Both action-bearing modes construct short-horizon motion windows over unlabeled videos and embodied trajectories (including reconstructed human clips that randomly toggle between \texttt{geom} and \texttt{dex} hand modes in Section~\ref{sec:k32-wholebody}, alongside multi-embodiment robot recordings), pairing 32-dimensional latent actions over the same interval whenever available in joint mode (unpaired samples compute only video and real-action losses). To align training with single-pass pure-noise prefill inference (Section~\ref{sec:k32-attention-routing}), every action-bearing batch during dual-domain pretraining---spanning both tri-modal joint batches and concurrent standalone video--latent batches---independently forces each sample's future video latents to pure Gaussian noise ($\tau_v = 1$) with probability $0.5$ and otherwise follows the regular continuous noise schedule, while historical observation frames always remain clean.

\paragraph{Cross-frequency windowing and instruction pairing.}
To avoid temporal resampling that blurs contact-rich control details, both action-bearing modes preserve each source's native video frame rate $f_V$ and control frequency $f_R$, mixing nominal 2\,s and 3\,s windows over a shared physical duration $\Delta t = (F - 1)/f_V$: the source video takes $F$ frames ($1$ initial observation plus $F - 1$ future frames divisible by $4$ to match the VAE temporal stride), latent actions allocate $N_L = F - 1$ transition steps (computing loss only at annotated endpoints on strided sources), and real actions take integer steps $N_R = f_R \Delta t$ (e.g., $N_R = 64$ or $96$ at synchronous $30\text{ Hz}$, and $(N_L, N_R) = (36, 18)$ or $(60, 30)$ for $20\text{ Hz}$ video paired with $10\text{ Hz}$ control over $1.8\text{ s}$ and $3.0\text{ s}$ windows), unified via physical-time RoPE. Language conditioning samples differentially from the instruction tree's triad in Section~\ref{sec:k32-node-mutation}---\textbf{detailed descriptions}, \textbf{brief descriptions}, and \textbf{action instructions}, supplemented by a small fraction of cross-node concatenated descriptions: descriptive text dominates video-only mode ($\ge 95\%$), whereas imperative \textbf{action instructions} anchor action-bearing modes ($50\%\text{--}70\%$, with brief and detailed descriptions comprising the remainder) and draw uniformly across mutation rewrites. Standalone video--latent batches sample a tree node first and crop a window inside it, whereas joint batches sample among eligible nodes covering the current window (including the root node for robot episodes exceeding $15\text{ s}$) with weights proportional to $(|n - m| + 10^{-3})^{-1}$ for node and window frame lengths $n$ and $m$ on the source video grid.

\paragraph{Shifted scheduling and endpoint-corrected flow matching.}
For each modality $d \in \{v, l, r\}$, conditional flow matching~\cite{lipman2022flow} trains the output head $v_\theta^d$ at the linear interpolant $x_{\tau_d}^d = (1 - \tau_d)x^d + \tau_d \epsilon^d$ to predict the velocity field $\epsilon^d - x^d$ (clean historical video is excluded from the loss). Each batch independently draws base video and action indices on the uniform 1,000-point grid $u_i = i/1000$ ($i = 1, \ldots, 1000$) and maps each index to a noise level $\tau_i = s u_i / [1 + (s - 1)u_i]$: because adjacent positions in high-dimensional video latents are strongly correlated, the video branch adapts its shift to temporal frame count $T$ and per-frame $2\times 2$-patched spatial token count $L = \lfloor H W / 4 \rfloor$ via $s_v = \sqrt{T}\exp(\mu(L))$ with $\mu(L) = 0.5 + 0.4(L - 256)/(8192 - 256)$, pushing sampling density toward high-noise structural generation; both action streams fix $s_a = 5$, with paired latent and real actions sharing the action noise level under independent Gaussian noise draws. Letting $\mathcal{M} \subseteq \{v, l, r\}$ denote the active modalities in the batch, the unified objective is
\begin{equation}
\mathcal{L} = \sum_{d \in \mathcal{M}} \mathbb{E}\!\left[\widetilde{w}_d(\tau_d)\,\frac{\big\| M_d \odot \big(v_\theta^d(x_{\tau_d}^d, \tau_d, c) - (\epsilon^d - x^d)\big) \big\|_2^2}{\|M_d\|_1}\right].
\label{eq:k32-co-objective}
\end{equation}
Regularly scheduled samples use the bell-shaped kernel $g(\tau) = \exp[-2(\tau - 0.5)^2]$ shifted by its grid minimum and normalized to unit mean on each modality's grid to form $w_d(\tau_d)$. At the pure-noise endpoint $u_{1000} = 1$ ($\tau_v = 1$), however, $g(\tau)$ reaches its grid minimum and yields $w_v(1) = 0$; applying standard weighting directly would therefore trap the $0.5$-probability pure-noise foresight samples in a zero-gradient blind spot. Accordingly, we explicitly restore unit weight $\widetilde{w}_v(1) = 1$ on forced pure-noise future-video samples (setting $\widetilde{w}_d = w_d$ for all remaining video samples and both action streams), ensuring effective gradient supervision for the Video DiT at its single-pass prefill operating point. The binary validity mask $M_d$ includes only future latent positions for video, masks out inactive OmniUAS channels, unannotated strided steps, and padding in the two action streams, and normalizes over valid samples across the distributed global batch; this objective carries directly into target-embodiment finetuning (Section~\ref{sec:k32-post-training}) and action-conditioned world-model post-training (Section~\ref{sec:k32-action-conditioned-world-model}).

\section{Post-training}
\label{sec:k32-post-training}

After pretraining with steerability-centric scaling (Sections~\ref{sec:k32-steerability-scaling}--\ref{sec:k32-latent2real}), the model can be post-trained for different purposes.
The most common purpose is downstream finetuning for the embodiment that is actually deployed, typically with a few demonstrations of a small set of tasks.
Because pretraining already trains a single model across embodiments in OmniUAS (Section~\ref{sec:k32-wholebody}), this adaptation is natural: it requires no new action head or interface, and we simply continue the same training on the target embodiment's demonstrations, supervising the OmniUAS slots that the embodiment occupies.
The experiments in Section~\ref{sec:k32-experiments} use this procedure to adapt the model to each target embodiment.

Beyond this standard adaptation, this chapter discusses three post-training techniques that strengthen particular capabilities of the pretrained model, each a separate post-training strategy yielding its own model: in-context learning trains a policy conditioned jointly on task language and a human demonstration (Section~\ref{sec:k32-icl}); embodied video generation post-trains the Video DiT for physically consistent, task-completing video generation (Section~\ref{sec:k32-embodied-video-generation}); and self-evolving trains an action-conditioned model that imagines the outcomes of candidate actions for policy evaluation (Section~\ref{sec:k32-self-evolving}).

\subsection{In-context Learning with Human Demonstrations}
\label{sec:k32-in-context}
\label{sec:k32-icl}

\label{sec:k32-demonstrations-as-instructions}
\begin{figure}[htbp]
  \centering
  \includegraphics[width=\linewidth]{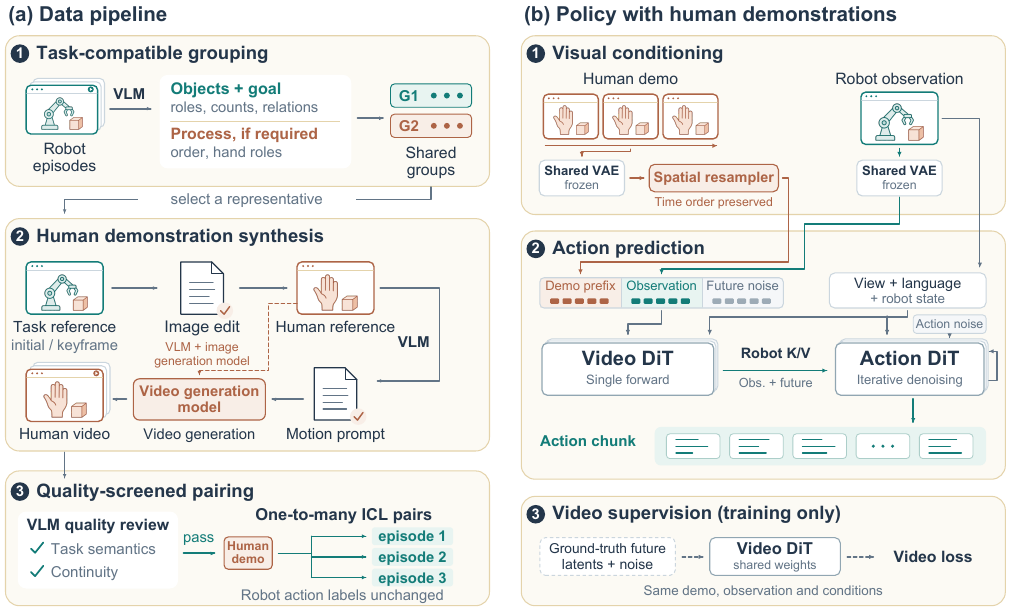}
  \caption{\textbf{In-context learning with human demonstration videos.}
  (a) Data pipeline: robot episodes are grouped by task compatibility, and a representative episode supplies the reference for synthesizing a human demonstration video.
  Each accepted video is paired with compatible robot episodes, whose recorded actions remain the supervision targets.
  (b) Policy conditioned on human demonstrations: a shared frozen video VAE encodes the human demonstration video and the robot observation.
  A spatial resampler compresses the human-demonstration latents into a visual prefix for the Video DiT, preserving their temporal order.}
  \label{fig:k32-icl-pairing}
\end{figure}

We now consider human demonstration videos as an additional form of steerable instruction.
These videos provide visual task context, whereas recorded robot trajectories supply the action supervision.
For in-context learning (ICL), we synthesize training videos from representative robot episodes.
A human demonstration complements task language by showing the intended outcome and task requirements, such as which objects to use and which steps must occur in order.
A single synthesized demonstration can provide visual context for multiple compatible robot trajectories (Figure~\ref{fig:k32-icl-pairing}).

\paragraph{Pairing human demonstrations with robot trajectories.}
Figure~\ref{fig:k32-icl-pairing}(a) shows how we pair synthesized human demonstration videos with recorded robot trajectories in three stages.
First, task-level grouping determines which robot episodes can share a human demonstration.
A vision-language model (VLM) groups episodes with compatible task-relevant objects, target relations, and execution constraints such as event order.
The grouping tolerates incidental differences in appearance or motion and does not require frame-wise temporal alignment.
Second, human-demonstration synthesis converts a representative episode from each group into a video showing human hands performing the task.
An image-editing model replaces robot manipulators in a reference frame with human hands while preserving task-relevant objects and scene state.
A video-generation model then animates the edited frame following a motion prompt from the VLM.
Third, quality checking retains only synthesized human demonstrations that are faithful to the task.
The generated videos are screened against task-specific semantic and continuity criteria, including event order, hand structure, and object persistence.
Videos that fail these checks are regenerated or excluded from pairing.
Each accepted human demonstration is shared across compatible robot episodes in its group as complementary visual context.
Each robot episode retains its recorded observations, states, and actions for supervision.

\paragraph{Architecture.}
The ICL policy retains the Kairos~3.2 architecture of Section~\ref{sec:k32-latent2real}.
Its only addition is a spatial resampler that turns the human demonstration video into a visual prefix (Figure~\ref{fig:k32-icl-pairing}(b)).
A shared frozen video VAE encodes the human demonstration and the robot observation.
The resampler compresses the demonstration latents spatially at each time position while keeping the temporal axis intact.
The Video DiT processes this prefix with the robot observation in a single forward pass.
The Action DiT reads the resulting video features at robot positions during action denoising.

\paragraph{Training with conditioning dropout.}
Each robot episode is paired with an assigned human demonstration video; its recorded robot actions provide the action targets.
Training retains the video and real-action objectives of Section~\ref{sec:k32-stagewise-training}.
Human-demonstration conditioning and task-language conditioning are randomly dropped during training; the protocol-specific dropout rules are given in Section~\ref{sec:k32-policy-with-demonstrations}.
This trains the policy to operate with or without a human demonstration.
A dropped task prompt is replaced by an empty string, while the VLM retains its generic input template.
Robot observations and state remain available regardless of which conditioning inputs are dropped.
At inference, an optional human demonstration video supplements the original task instruction, alongside the current robot observations and state.
The video may be a recording of human task execution or a model-generated depiction of it.

\subsection{Embodied Video Generation}
\label{sec:k32-embodied-video-generation}

\begin{figure}[!t]
  \centering
  \includegraphics[width=\linewidth]{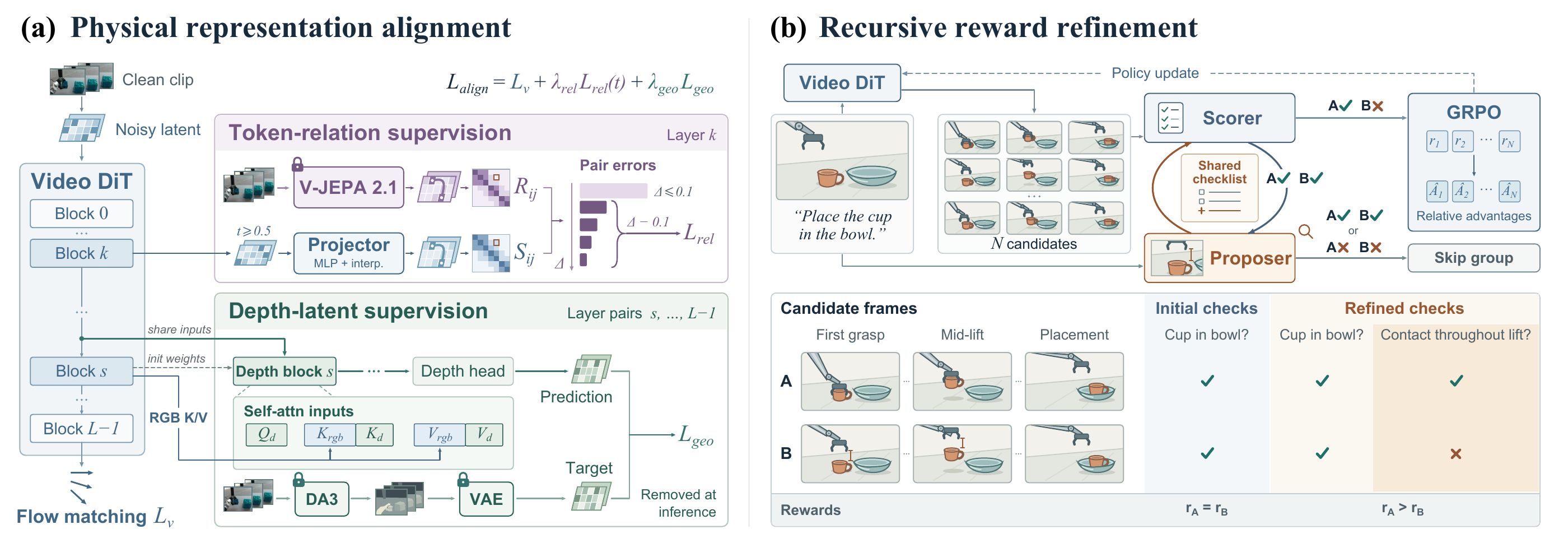}
  \caption{\textbf{Two-stage video post-training.} (a) Token relations and depth latents guide alignment. (b)~The scorer uses a recursively refined checklist to assign rewards for GRPO.}
  \label{fig:k32-video-posttraining}
\end{figure}

We post-train the Video DiT (Section~\ref{sec:k32-latent2real}) in two stages to further improve its ability to generate embodied videos (Figure~\ref{fig:k32-video-posttraining}).
We first apply physical representation alignment to better capture scene geometry and how interactions unfold over time, then train the aligned model with GRPO using recursively refined rewards for task completion and physical plausibility.

\paragraph{Physical representation alignment.}
\label{sec:k32-physical-alignment}

Video flow matching supervises the predicted velocity and only indirectly constrains how the backbone represents object motion and relative depth during an interaction.
We also supervise the backbone's intermediate features by matching relations among spatiotemporal tokens and predicting depth.
For token-relation supervision, a frozen V-JEPA~2.1 teacher~\cite{murlabadia2026vjepa2_1} encodes the clean clip. We take the Video DiT features at block $k=19$ (zero-indexed) for the corresponding noisy latent, project their channels with an MLP, and align them to the teacher's spatiotemporal grid by trilinear interpolation.
We match pairwise token similarities~\cite{zhang2026physisforcing}. Let $S_{ij}$ and $R_{ij}$ be the cosine similarities for tokens $i,j$ in the projected Video DiT features and teacher features, respectively. Write $\Delta_{ij}=|S_{ij}-R_{ij}|$ for their absolute difference. With $N_{\mathrm{tok}}$ aligned tokens and normalized video timestep $t\in[0,1]$, the token-relation loss is
\[
\mathcal{L}_{\mathrm{rel}}(t)
= \mathbb{I}[t\geq t_{\min}]\,\frac{1}{N_{\mathrm{tok}}^2}
  \sum_{i,j=1}^{N_{\mathrm{tok}}}\max\!\left(0,\,\Delta_{ij}-m\right).
\]
We set the tolerance margin for similarity differences to $m=0.1$ and the high-noise threshold to $t_{\min}=0.5$. Restricting relational supervision to early denoising is intended to encourage consistent action timing and temporal coherence.

For depth-latent supervision, we initialize auxiliary depth blocks~\cite{guo2026unified} from the last four Video DiT blocks ($s=L-4$ through $L-1$). The two branches share the input to block $s$. The depth branch reads RGB features through unidirectional attention.
To obtain the target for the depth head, we apply frozen Depth Anything~3 (DA3)~\cite{lin2025depthanything3} to the clean clip, normalize its depth maps per video, and encode them with the frozen video VAE.
The RGB stream can run independently, so we remove the depth branch at inference. The training objective combines video flow matching (Section~\ref{sec:k32-stagewise-training}), token-relation supervision, and depth-latent regression with weights $1$, $\lambda_{\mathrm{rel}}$, and $\lambda_{\mathrm{geo}}$, respectively.
\begin{equation}
\mathcal{L}_{\mathrm{align}}
= \mathcal{L}_v
 + \lambda_{\mathrm{rel}}\mathcal{L}_{\mathrm{rel}}(t)
 + \lambda_{\mathrm{geo}}\mathcal{L}_{\mathrm{geo}}.
\label{eq:k32-physical-alignment}
\end{equation}

\paragraph{Recursive reward refinement.}
\label{sec:k32-recursive-reward-refinement}

For each initial frame and instruction, the aligned Video DiT generates a group of $N$ candidate videos. As in ABot-PhysWorld~\cite{chen2026abot}, a proposer derives an initial checklist from the frame and instruction, and an independent scorer applies it to every candidate.
We use a locally deployed Qwen3-VL-8B-Instruct as the proposer and \mbox{GPT-6-Astra} with reasoning effort set to \texttt{xhigh} as the scorer. The scorer assesses task completion and physical plausibility, weighting the checks and penalizing confirmed severe violations.

When the scores are close, the scorer signals this to the proposer. Guided by the initial frame and instruction, the proposer compares the videos for a visible, task-relevant physical difference overlooked by the current checklist. If it finds one, it appends a check for that difference, and the scorer reassesses all $N$ candidates with the revised checklist. This repeats while the scores remain close. If the proposer finds no reliable overlooked difference, we skip the group, which contributes no gradient to the policy update. When scores are sufficiently separated, GRPO converts the group rewards $r_1,\ldots,r_N$ into relative advantages $\hat A_1,\ldots,\hat A_N$ to update the Video DiT.

The granularity needed to distinguish candidates depends on the generator's current performance.
In the cup-placement example in Figure~\ref{fig:k32-video-posttraining}(b), the initial check gives both candidates the same score because both videos end with the cup in the bowl. Comparing the lifts, the proposer notices a gap between the gripper and the cup in B while the cup is still rising. It adds the question \emph{Does the gripper maintain contact with the cup throughout the lift?} to the shared checklist. Both candidates still pass the goal check, but only A passes the added check, so $r_A>r_B$.

\subsection{Self-Evolving Execution with Policy Evaluation}
\label{sec:k32-self-evolving}

We use an action-conditioned world model to improve policy decisions through feedback on predicted execution outcomes. We first train the world model through supervised and reinforcement fine-tuning to predict the consequences of given actions, with an emphasis on faithfully reproducing both successful executions and failures (Section~\ref{sec:k32-action-conditioned-world-model}). We then use its predictions to evaluate candidate actions proposed by the base policy and guide action selection before execution, while keeping the policy weights fixed (Section~\ref{sec:k32-policy-self-evolution}). Figure~\ref{fig:k32-policy_self_evolution} illustrates this procedure, from proposing candidate actions to executing the selected action and receiving new observations.

\subsubsection{Action-Conditioned World Model}
\label{sec:k32-action-conditioned-world-model}

Evaluating a candidate action sequence requires predicting how the robot and the objects it manipulates will move during execution. An action-conditioned world model can make ineffective commands appear successful or predict the correct outcome while misrepresenting when and how the interaction fails~\cite{zhang2026worldfailbench}. Our goal is to preserve successful outcomes and reproduce failures as they unfold. We use supervised fine-tuning (SFT) to train the model to predict future camera observations given the commands. Reinforcement fine-tuning (RFT) then rewards predictions that closely match the observed effects of those commands.

\paragraph{Supervised fine-tuning.}
In the pretrained policy, the Action DiT attends to video features to predict robot commands (Section~\ref{sec:k32-attention-routing}). In the action-conditioned world model, the commands are given and their visual consequences are the prediction target, so we reverse the direction of attention between the two branches. We use the real-action branch of the pretrained Latent2Real Action DiT (Section~\ref{sec:k32-dual-action}) to initialize an encoder for the arm and gripper commands expressed in OmniUAS (Section~\ref{sec:k32-wholebody}). The Video DiT attends to the keys and values from this encoder as it denoises future video latents, using the pretrained representations of the instruction, initial observation, and robot state as context (Section~\ref{sec:k32-native-world-action}). Applying the video flow-matching loss (Section~\ref{sec:k32-stagewise-training}) to those future latents trains the Video DiT and its action encoder jointly.

\paragraph{Reinforcement fine-tuning.}
To improve how faithfully the action-conditioned world model simulates an execution, we use explicit rewards that compare predicted videos with the observed effects of the same commands. These rewards complement the SFT flow-matching loss, which supervises this behavior indirectly through latent velocity prediction. For each window, the frozen SFT Action DiT encodes the commands once. The Video DiT reuses these features to sample several candidate futures under identical conditions, varying only the noise. Using the initial observation as shared context, we compare each decoded clip with the recording over the future frames to assess arm and gripper motion, progress and success scores, and visual fidelity.

\emph{(i) Action alignment reward.}
To assess whether the predicted motion follows the supplied commands, we compare it with the motion recorded during their execution. EVA~\cite{wang2026eva} uses a frozen inverse dynamics model to infer actions from video and evaluates their executability through motion smoothness and kinematic limits. We apply the same inverse dynamics model to both the sampled and recorded head-camera clips so that we can compare the two inferred trajectories in the same action space. The reward is the negative mean absolute error (MAE) between these trajectories, averaged over all future frames and the 14 arm and gripper coordinates.

\emph{(ii) Task progress and success rewards.}
To assess what the motion achieves, we apply the progress and success heads of Robometer~\cite{liang2026robometer} to the sampled and recorded head-camera clips under the original instruction. At each future frame, the progress head estimates how far the task has advanced, and the success head estimates the probability that the task goal is satisfied at that frame. For each head, we compute a separate reward as the negative MAE between its scores on the sampled and recorded clips at corresponding future frames.

\emph{(iii) Visual fidelity rewards.}
Clips with similar progress and success scores can still differ in the appearance of the manipulated objects or their surroundings. We therefore use the recorded camera images as the reference for visual fidelity. A text-conditioned video preference model such as VideoReward~\cite{liu2025videoreward} has no access to the robot commands, and its learned preferences may favor a visual style that departs from the recording. As in PersistWorld~\cite{bardhan2026persistworld}, we measure perceptual similarity with negative LPIPS, local structure with SSIM, and pixel-level agreement with PSNR. We compute each metric on pairs of complete three-view frames from the same time step in the prediction and recording, then average its values over the future frames.

To combine the six rewards across their different scales, we follow GDPO~\cite{liu2026gdpo} and standardize each reward separately across candidate futures for the same execution window. With the rewards on a common scale, we sum them with equal weights to obtain a single score per candidate. We then standardize these combined scores across the full rollout batch to obtain the advantages used to update the Video DiT. We use DiffusionNFT~\cite{zheng2025diffusionnft} to sample futures under the same commands and fine-tune the Video DiT on each sample's latents using its advantage.

\subsubsection{Policy Self-Evolution with World-Model Feedback}
\label{sec:k32-policy-self-evolution}

\begin{figure}[htbp]
  \centering
  \includegraphics[width=\linewidth]{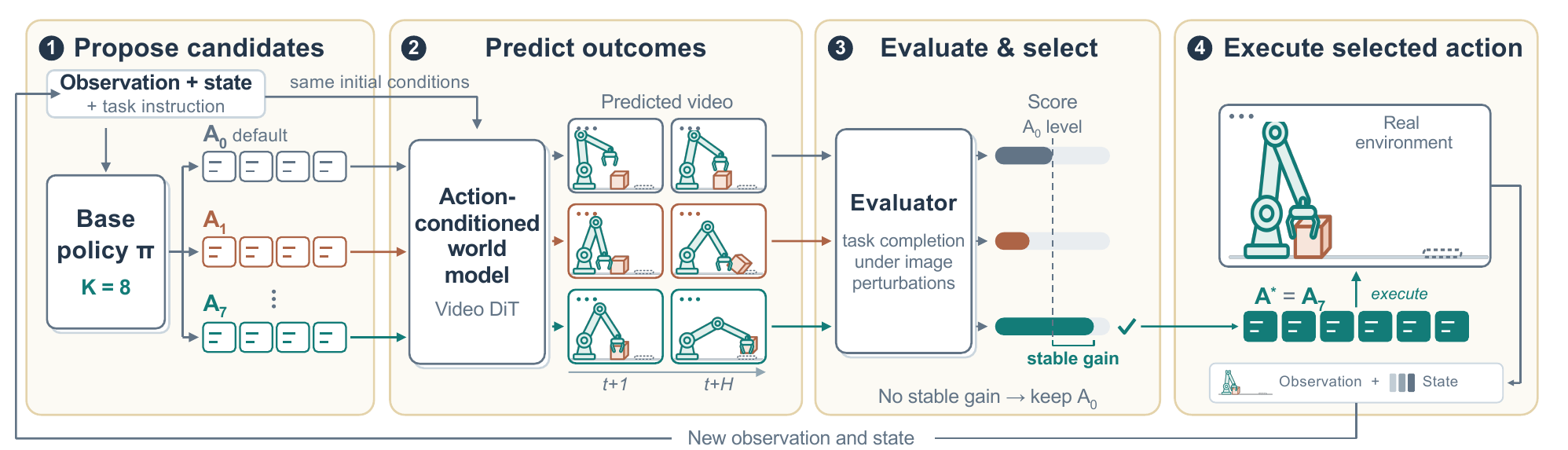}
  \caption{\textbf{Policy self-evolution with world-model feedback.} (1) The base policy proposes $K=8$ action chunks, including the default $A_0$. (2) The action-conditioned world model predicts their visual outcomes under the same initial conditions. (3) A frozen evaluator selects a candidate with a stable score gain over $A_0$, or retains $A_0$ when none qualifies. (4) The selected action prefix is executed, and new observations and states feed back to the unchanged base policy.}
  \label{fig:k32-policy_self_evolution}
\end{figure}

We use the world model trained in Section~\ref{sec:k32-action-conditioned-world-model} to compare the consequences of actions proposed by the base policy before execution. This enables policy self-evolution through inference-time action selection while keeping the policy weights fixed. Figure~\ref{fig:k32-policy_self_evolution} summarizes the procedure: the policy proposes candidates, the world model predicts their visual outcomes, and an evaluator scores task completion to guide selection. An alternative replaces the default action only when its predicted advantage is stable. After executing a prefix of the selected action, the base policy resumes closed-loop control using fresh observations.

\paragraph{Candidate generation and prediction.}
As shown in stages 1--2 of Figure~\ref{fig:k32-policy_self_evolution}, the base policy $\pi$ takes the current observation, robot state, and task instruction and proposes $K$ candidate action chunks, including its default chunk $A_0$ ($K=8$ in our experiments). The action-conditioned world model predicts a future video for each candidate under the same initial conditions, allowing their execution outcomes to be compared before acting.

\paragraph{Evaluation and selection.}
In stage 3, a frozen Robometer evaluator~\cite{liang2026robometer} scores the predicted videos for task completion under the given instruction. We select the highest-scoring candidate whose score advantage over $A_0$ remains stable under small image perturbations, and denote the selected chunk by $A^\star$. If no candidate qualifies, $A^\star=A_0$.

\paragraph{Execution.}
In stage 4, we execute a prefix of $A^\star$ in the environment, then return control to the base policy. The feedback arrow in Figure~\ref{fig:k32-policy_self_evolution} indicates that new observations and robot states condition subsequent closed-loop execution. Policy weights remain fixed throughout. Section~\ref{sec:k32-exp-self-evolving} provides the implementation details and experimental protocol.

\section{Evaluation Results}
\label{sec:k32-experiments}

\subsection{Performance with Scaling Data}
\label{sec:k32-exp-scaling}

We now study how egocentric pretraining scales as data expands from 50K to 200K hours.
Our analysis addresses two questions: how open-loop action error and closed-loop instruction execution success evolve with data scale, and how the pretraining paradigm shapes that trend.
To answer both, we compare three pretraining paradigms at each scale and track their trajectories across scales.
The evaluation progresses from in-distribution performance---including instruction following at atomic, subtask, and task granularities (Section~\ref{sec:k32-exp-id})---to generalization under input and environment shifts (Section~\ref{sec:k32-exp-ood}), emergent zero-shot capabilities at 200K hours (Section~\ref{sec:k32-exp-zeroshot}), in-context learning from a single human demonstration (Section~\ref{sec:k32-policy-with-demonstrations}), and embodied video generation (Section~\ref{sec:k32-exp-video-generation}).

\paragraph{Compared methods.}
We compare three pretraining paradigms at 50K, 100K, 150K, and 200K hours of egocentric data:
\begin{itemize}
  \item \textbf{Latent-only.} Pretraining uses video and latent-action supervision; during policy post-training, the latent-action targets are directly replaced by the real actions of the target robot.
  \item \textbf{Real-only.} Pretraining uses video and real-action supervision across embodiments. Initialized from a pretrained latent-only checkpoint, it inherits the latent-action prior learned from egocentric data and serves as a strong real-only baseline.
  \item \textbf{Latent2Real.} Pretraining follows the Latent2Real paradigm of Section~\ref{sec:k32-latent2real}, jointly combining video, latent-action, and real-action supervision.
\end{itemize}

\paragraph{Evaluation setting.}
We adopt two complementary evaluation protocols.
Open-loop evaluation measures the mean absolute error (MAE) between predicted and reference actions on held-out validation splits from open-source robot datasets; while its low cost enables dense comparison across paradigms and data scales, it cannot capture how errors compound during closed-loop rollout.
Closed-loop evaluation therefore post-trains each checkpoint on demonstrations from a Unitree G1 humanoid equipped with Linker Hand O6 dexterous hands (referred to as G1 below) and measures task success rate on the real robot.

\subsubsection{In-Distribution Performance}
\label{sec:k32-exp-id}

\begin{figure}[tbp]
  \centering
  \includegraphics[width=\linewidth]{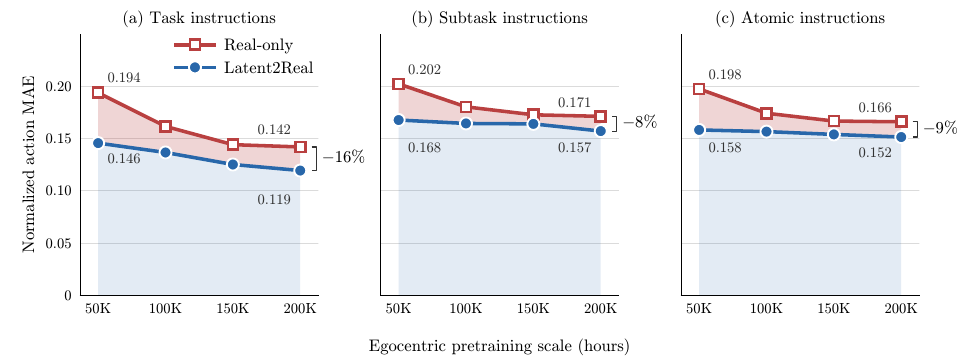}
  \caption{Open-loop normalized action MAE on held-out robot data versus egocentric pretraining scale, by instruction granularity: (a) (long-horizon) task instructions at root nodes, (b) subtask instructions at internal nodes, and (c) atomic instructions at leaf nodes of each episode's instruction tree. Each panel compares real-only and Latent2Real pretraining at 50K, 100K, 150K, and 200K hours, with MAE computed over valid action targets; panels share the y-axis. Shading is drawn from zero: the blue area is the Latent2Real error, and the red band is the excess error of real-only pretraining over it. Brackets give the relative error reduction of Latent2Real with respect to real-only at 200K hours. Lower is better.}
  \label{fig:k32-openloop-granularity}
\end{figure}

\paragraph{Open-loop evaluation.}
For each embodiment in the open-source robot datasets, we hold out 50--200 validation episodes disjoint from training and measure normalized mean absolute error (MAE) between predicted and reference actions over active OmniUAS slots, excluding inactive channels and padded steps under an identical protocol across scales. Episodes are stratified by their instruction trees (Section~\ref{sec:k32-instruction-tree})---evaluating root nodes under long-horizon task instructions, internal nodes under subtask instructions, and leaf nodes under atomic instructions over each node's temporal interval, using tree depth as a structural proxy for granularity (Section~\ref{sec:k32-tree-pruning}). Figure~\ref{fig:k32-openloop-granularity} compares real-only and Latent2Real across 50K, 100K, 150K, and 200K egocentric hours; latent-only pretraining predicts 32D latent transitions rather than OmniUAS controls prior to post-training and is therefore omitted.

Across every pretraining scale and instruction granularity, Latent2Real achieves consistently lower MAE than real-only, and both methods improve monotonically with scale (Figure~\ref{fig:k32-openloop-granularity}). Scaling from 50K to 200K hours reduces Latent2Real MAE from 0.1457 to 0.1194 (18.1\%) on task instructions, from 0.1678 to 0.1572 (6.3\%) on subtask instructions, and from 0.1583 to 0.1515 (4.3\%) on atomic instructions; over the same range, real-only MAE drops from 0.1939 to 0.1420 (26.8\%), from 0.2024 to 0.1713 (15.4\%), and from 0.1976 to 0.1661 (15.9\%), respectively. Although real-only starts from a substantially higher error floor and thus posts larger relative drops, it never closes the gap: at 200K hours, real-only merely matches 50K-hour Latent2Real on task instructions (0.1420 vs.\ 0.1457) and remains above 50K-hour Latent2Real on subtask (0.1713 vs.\ 0.1678) and atomic (0.1661 vs.\ 0.1583) instructions. Moreover, between 150K and 200K hours, real-only nearly plateaus---improving by just 1.5\%, 0.9\%, and 0.4\% across the three granularities---whereas Latent2Real continues to gain 4.6\%, 4.2\%, and 1.6\%, indicating that retaining dense latent-transition supervision alongside explicit OmniUAS targets (Sections~\ref{sec:k32-dual-action}--\ref{sec:k32-attention-routing}) sustains scaling where explicit-action supervision alone begins to saturate. At 200K hours, this margin is largest on task instructions, where Latent2Real lowers MAE relative to real-only by 15.9\% (13.2--24.9\% across the four scales), compared with 8.2\% on subtask instructions (5.0--17.1\%) and 8.8\% on atomic instructions (7.7--19.9\%).

\paragraph{Real-robot performance.}
We next evaluate few-shot closed-loop transfer on G1 across ten seen tasks---eight half-body and two whole-body (Figure~\ref{fig:k32-real-task-suite}; task definitions in Appendix~\ref{sec:k32-appendix-real-tasks}).
Each task uses 100 robot demonstrations for adaptation and 50 evaluation trials, with every checkpoint evaluated after 15k post-training iterations under identical test cases, execution budgets, and completion criteria, and task success rates averaged equally across the suite.

\begin{figure}[!t]
  \centering
  \includegraphics[width=\linewidth]{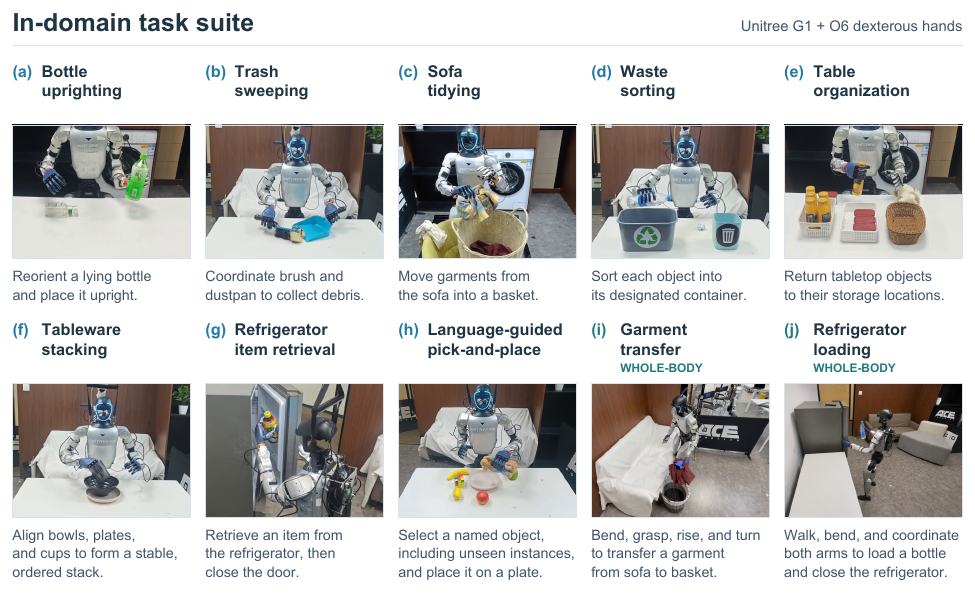}
  \caption{\textbf{In-domain task suite on G1.} Panels (a)--(h) evaluate half-body manipulation; panels (i)--(j) additionally require whole-body coordination. Panels (a)--(i) show robot execution frames, and panel (j) shows a digitally edited reference image.}
  \label{fig:k32-real-task-suite}
\end{figure}

\begin{figure}[tbp]
  \centering
  \includegraphics[width=0.5\linewidth]{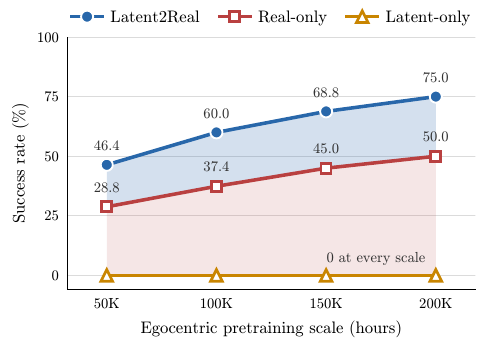}
  \caption{G1 few-shot real-robot success rate after 15k post-training iterations on the target-task demonstrations, versus egocentric pretraining scale. Success is averaged over the ten seen tasks, for latent-only, real-only, and Latent2Real pretraining at 50K, 100K, 150K, and 200K hours; higher is better. Shading is drawn from zero: the red area is the real-only success rate, and the blue band is the additional success of Latent2Real over it.}
  \label{fig:k32-g1-scaling}
\end{figure}

As shown in Figure~\ref{fig:k32-g1-scaling}, closed-loop real-robot performance mirrors the open-loop rankings and scaling trends.
Few-shot success with Latent2Real increases at every pretraining scale, rising from 46.4\% at 50K hours to 60.0\%, 68.8\%, and 75.0\% at 100K, 150K, and 200K hours---a total gain of 28.6 percentage points, including a further 6.2 points from 150K to 200K hours.
Real-only also benefits from scale, improving from 28.8\% to 37.4\%, 45.0\%, and 50.0\% (a total gain of 21.2 points), yet remains below Latent2Real at every scale: the margin widens from 17.6 points at 50K hours to 25.0 points at 200K hours, with 100K-hour Latent2Real (60.0\%) already surpassing 200K-hour real-only (50.0\%).
By contrast, latent-only pretraining attains 0\% across all four scales, showing that without real-action supervision during pretraining, this adaptation budget does not yield a working policy.

\begin{figure}[!t]
  \centering
  \includegraphics[width=\linewidth]{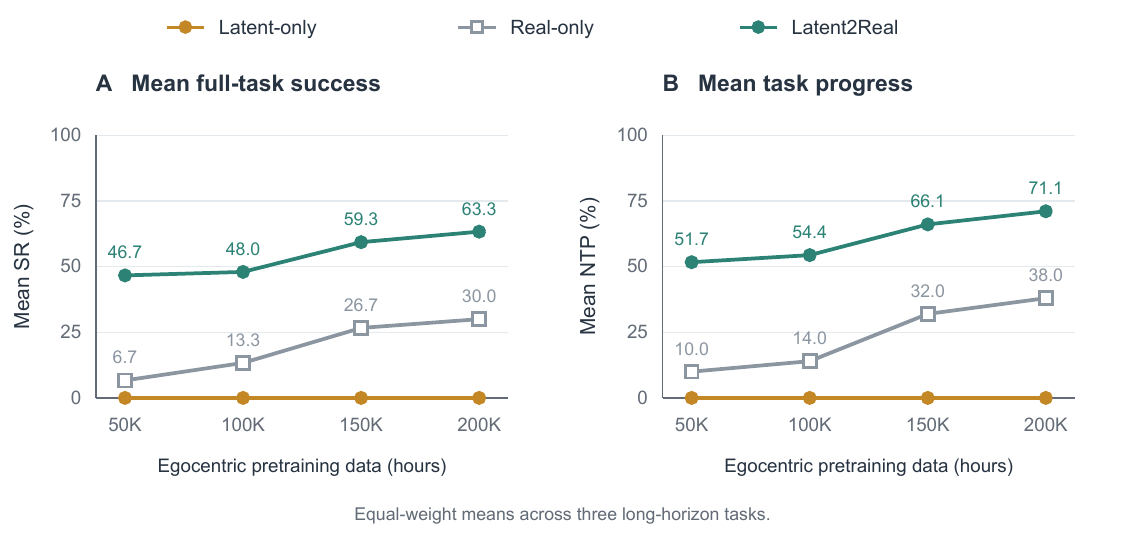}
  \caption{\textbf{Scaling agent deployment on long-horizon tasks.} (A) Three-task mean full-task success rate. (B) Three-task mean normalized task progress, the fraction of milestones reached.}
  \label{fig:k32-steer-scaling}
\end{figure}

\paragraph{Agent deployment with steerable instructions.}
\label{sec:k32-steerable-deployment}
To assess whether the policy can serve as the executor of an agent, we test it the way an agent would use it on three long-horizon, multi-stage tasks: table organization, waste sorting, and tableware stacking.
Each task goal is decomposed into subtask instructions, and we set milestones along each task to score the progress of every step as well as overall success.
As in the few-shot evaluation above, we compare latent-only, real-only, and Latent2Real checkpoints across four pretraining scales from 50K to 200K hours, each post-trained on G1 for 15k steps and evaluated with fixed weights over 50 trials per task.
We report the full-task success rate (SR) and the normalized task progress (NTP), each averaged with equal weight across the three tasks (Figure~\ref{fig:k32-steer-scaling}).
In agent deployment, Latent2Real continues to scale in both full-task completion and milestone progress as egocentric pretraining expands from 50K to 200K hours (Figure~\ref{fig:k32-steer-scaling}): mean full-task SR rises from 46.7\% to 63.3\% (Figure~\ref{fig:k32-steer-scaling}A), while mean NTP increases from 51.7\% to 71.1\% (Figure~\ref{fig:k32-steer-scaling}B), with the gap between NTP and SR reflecting milestones reached in trials that fall short of the final goal.
Real-only also improves with pretraining scale---rising from 6.7\% to 30.0\% in SR and from 10.0\% to 38.0\% in NTP at 200K hours---yet remains well below Latent2Real on both metrics at every scale.
By contrast, latent-only stays at 0\% on both metrics across all four scales.

\subsubsection{Out-of-Distribution Generalization}
\label{sec:k32-exp-ood}

Beyond in-distribution performance, we examine whether egocentric pretraining scale also improves robustness under distribution shifts.
We evaluate generalization along two complementary axes: controlled open-loop visual perturbations on held-out robot datasets and closed-loop real-robot rollouts under unseen objects and lighting variations.

\paragraph{Open-loop robustness against input perturbations.}
We first test how open-loop robot action prediction responds to visual perturbations as egocentric pretraining scales from 50K to 200K hours.
Input images are perturbed under three separate conditions---lighting changes, background changes, and image degradation---where image degradation adds zero-mean Gaussian noise ($\sigma = 50$ per RGB channel on the 8-bit scale) and clips pixel values to $[0,255]$.
Each condition uses a fixed perturbation seed while keeping task instructions, robot states, and action targets unchanged.
Comparing real-only and Latent2Real, we report normalized action MAE aggregated across datasets with weights proportional to the number of evaluated windows.

\begin{figure}[!t]
\centering
\includegraphics[width=\linewidth]{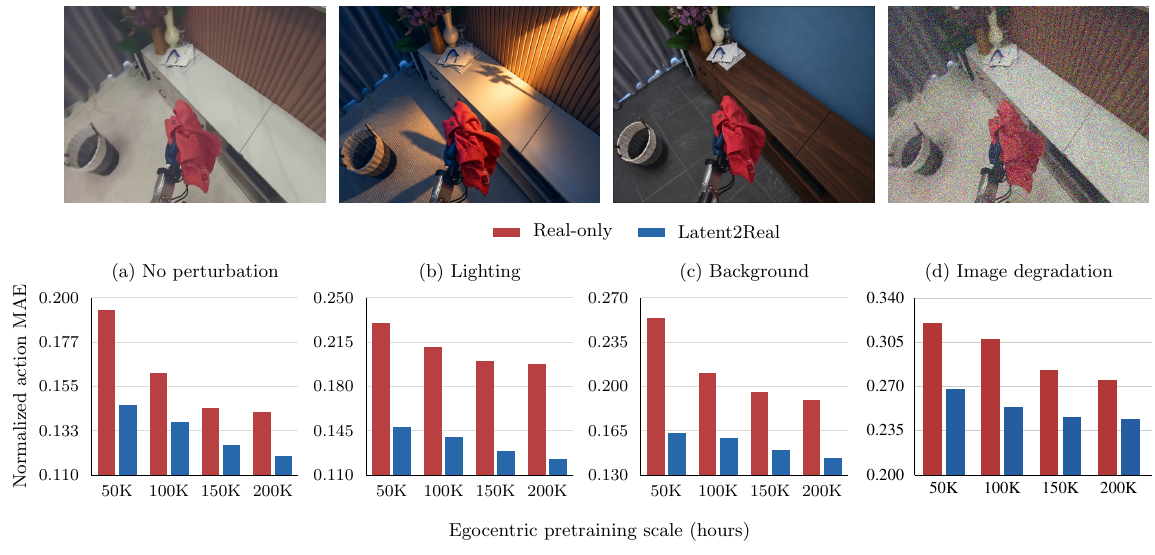}
\caption{Open-loop normalized action MAE versus egocentric pretraining hours. The top row shows an unperturbed reference image and illustrative examples of the three visual perturbations. Each group compares real-only and Latent2Real. Lower is better.}
\label{fig:k32-perturb-scaling}
\end{figure}

As shown in Figure~\ref{fig:k32-perturb-scaling}, both paradigms benefit from scaling across all perturbation conditions, while Latent2Real maintains a lower MAE than real-only at every pretraining scale and under every perturbation.
From 50K to 200K hours, Latent2Real lowers clean MAE from 0.1457 to 0.1194 (18.1\%), lighting MAE from 0.1478 to 0.1224 (17.2\%), background MAE from 0.1632 to 0.1433 (12.2\%), and image-degradation MAE from 0.2680 to 0.2440 (9.0\%).
Over the same range, real-only reduces lighting MAE from 0.2301 to 0.1978 (14.0\%), background MAE from 0.2539 to 0.1894 (25.4\%), and image-degradation MAE from 0.3202 to 0.2755 (14.0\%), yet stays substantially above Latent2Real throughout.

\begin{figure}[!t]
  \centering
  \includegraphics[width=\linewidth]{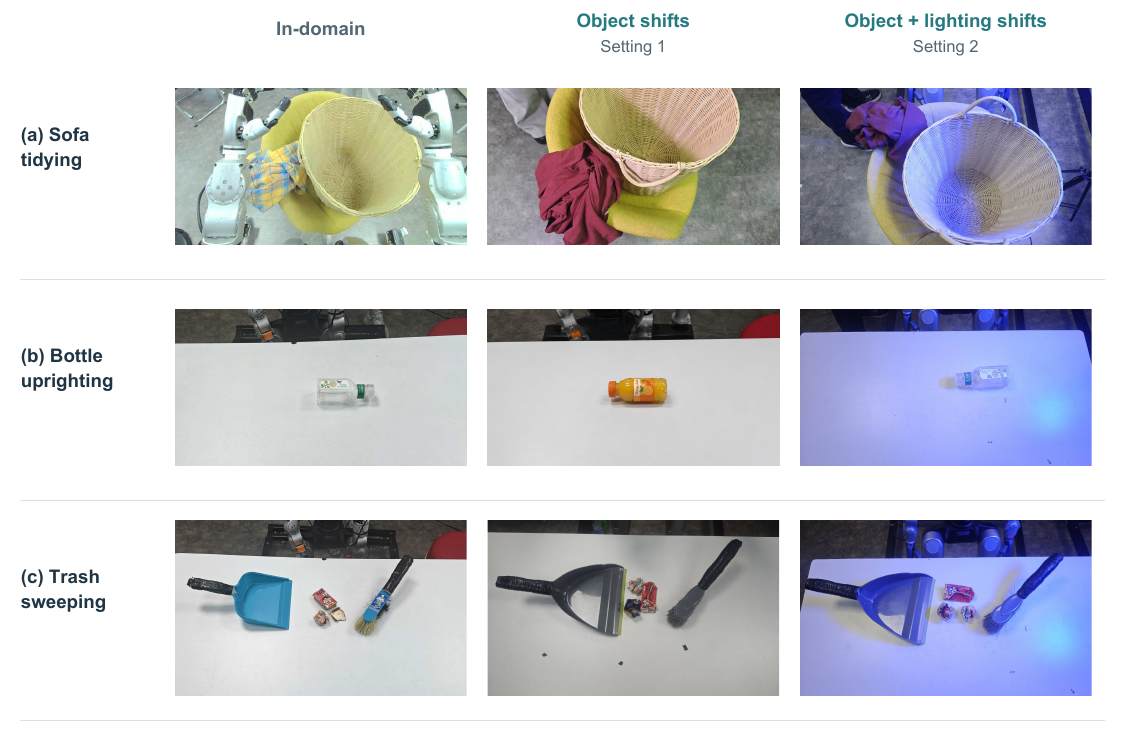}
  \caption{Real-world object and lighting shifts for (a) sofa tidying with unseen garments, (b) bottle uprighting with unseen bottles, and (c) trash sweeping with an unseen dustpan. Columns show in-domain reference scenes, unseen object variants (Setting 1), and the unseen object variants combined with lighting shifts (Setting 2).}
  \label{fig:k32-real-ood-setups}
\end{figure}

\paragraph{Real-world object and lighting shifts.}
To assess OOD generalization on the real robot, we select three in-domain tasks from Section~\ref{sec:k32-exp-id}---sofa tidying, bottle uprighting, and trash sweeping---and evaluate them with unseen garments, bottles, and dustpans, respectively (Figure~\ref{fig:k32-real-ood-setups}).
We consider two OOD settings over 50 trials per task and setting, holding objects, layout, and instructions fixed between them: \textbf{Setting~1} introduces unseen variants of the manipulated objects, and \textbf{Setting~2} combines those unseen object variants with lighting variations.

\begin{table}[htbp]
\centering
\caption{Real-world OOD success on G1 for Latent2Real, averaged across sofa tidying, bottle uprighting, and trash sweeping (3-task average). Each task is evaluated over 50 trials per setting.}
\label{tab:k32-g1-ood-template}
\small
\setlength{\tabcolsep}{8pt}
\renewcommand{\arraystretch}{1.25}
\begin{tabularx}{\linewidth}{@{}>{\centering\arraybackslash}X *{2}{>{\centering\arraybackslash}X}@{}}
\toprule
Ego-data scale & Unseen objects (\%) & Unseen objects + lighting (\%) \\
\midrule
50K h & 32.00 & 26.67 \\
100K h & 43.33 & 34.67 \\
150K h & 50.00 & 43.33 \\
200K h & 62.00 & 60.00 \\
\bottomrule
\end{tabularx}
\end{table}

Table~\ref{tab:k32-g1-ood-template} reports the three-task mean success rate of Latent2Real across pretraining scales from 50K to 200K hours under both OOD settings.
With unseen objects alone, success rises monotonically from 32.00\% at 50K hours to 43.33\%, 50.00\%, and 62.00\% at 100K, 150K, and 200K hours.
Adding lighting variations lowers success at every scale yet follows the same scaling trajectory, increasing from 26.67\% to 34.67\%, 43.33\%, and 60.00\%.
Notably, the drop caused by the lighting shift is 5.33--8.67 percentage points up to 150K hours, but narrows to only 2.00 points at 200K hours.

\FloatBarrier
\subsubsection{Zero-shot Task Generalization}
\label{sec:k32-exp-zeroshot}

\begin{figure}[!t]
  \centering
  \includegraphics[width=\linewidth]{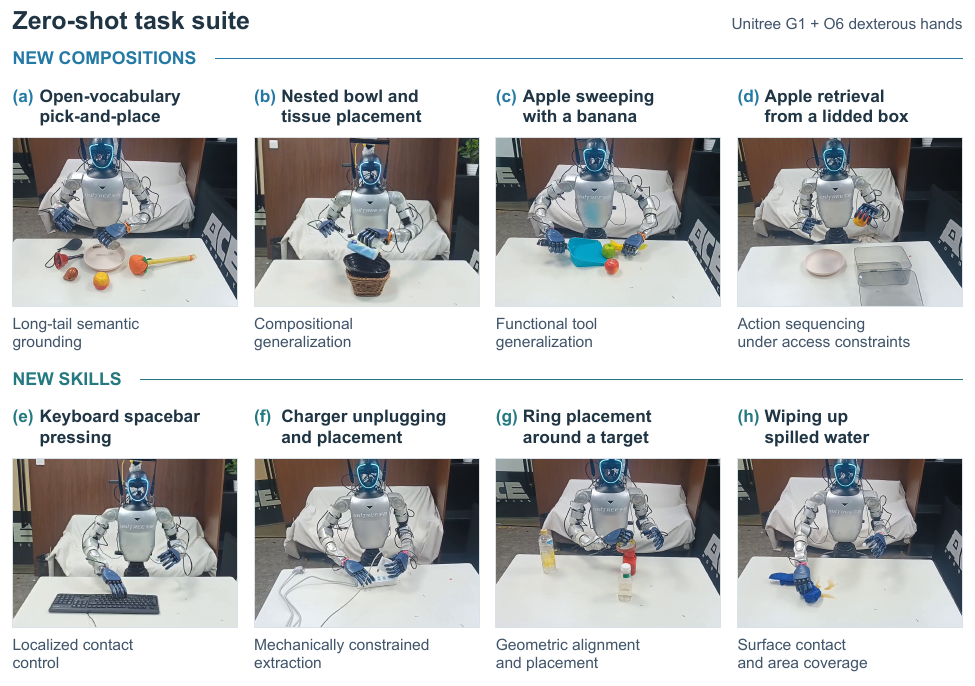}
  \caption{\textbf{Zero-shot transfer to new compositions and new skills.} The top row (a--d) probes long-tail object grounding, novel object combinations, unconventional tool use, and sequential action dependencies. The bottom row (e--h) probes interaction requirements not demonstrated during G1 post-training. Video frames illustrate the robot performing the task interactions.}
  \label{fig:k32-zero-shot-tasks}
\end{figure}

\paragraph{Setting.}
We evaluate zero-shot generalization on eight untrained tasks using the final Latent2Real model from Section~\ref{sec:k32-exp-id}---pretrained on 200K hours of egocentric data and post-trained on G1 for 15k steps---without any target-task demonstrations or additional fine-tuning.
The suite probes two forms of generalization (Figure~\ref{fig:k32-zero-shot-tasks}): \textbf{new compositions} (a--d), which combine familiar manipulation behaviors with novel object categories, tool roles, or action dependencies; and \textbf{new skills} (e--h), which require interactions not demonstrated during G1 post-training.

\paragraph{Zero-shot transfer to new compositions.}
The first group probes generalization across object semantics, tool functions, and action dependencies (Figure~\ref{fig:k32-zero-shot-tasks}, a--d).
Specifically, \textit{open-vocabulary pick-and-place} (a) targets five deliberately selected \emph{long-tail object categories} that are uncommon in everyday settings and absent from G1 post-training,\footnote{The target categories are tea strainer, maraca, camera air blower, handheld bell, and wooden fish percussion instrument.} jointly testing language-based target selection among distractors and grasp transfer to unfamiliar geometry; \textit{nested bowl and tissue placement} (b) tests recombining familiar actions in a new object--container configuration; \textit{apple sweeping with a banana} (c) assigns an unconventional tool function to an everyday object through language; and \textit{apple retrieval from a lidded box} (d) requires opening the lid before grasping the enclosed apple and transferring it to a plate, testing sequential manipulation under an access constraint.
Across these four tasks, the final model achieves success rates of 62\% on open-vocabulary pick-and-place, 46\% on nested bowl and tissue placement, 10\% on apple sweeping with a banana, and 36\% on apple retrieval from a lidded box (Table~\ref{tab:k32-zero-shot}).

\paragraph{Zero-shot transfer to new skills.}
The second group targets interactions not demonstrated during G1 post-training, extending familiar reaching, grasping, and transport to new contact requirements and object constraints (Figure~\ref{fig:k32-zero-shot-tasks}, e--h).
Here, \textit{keyboard spacebar pressing} (e) requires localized fingertip contact for key activation; \textit{charger unplugging and placement} (f) requires extraction against mechanical retention followed by release in a tray; \textit{ring placement around a target} (g) requires aligning and lowering the ring around a vertical object; and \textit{wiping up spilled water} (h) requires maintaining cloth--surface contact while covering the wetted region to remove the spilled water.
On these new-skill tasks, the model achieves success rates of 40\% on keyboard spacebar pressing, 36\% on charger unplugging and placement, 38\% on ring placement around a target, and 54\% on wiping up spilled water (Table~\ref{tab:k32-zero-shot}).

\begin{table}[htbp]
\centering
\caption{\textbf{Zero-shot task generalization on G1.} Success rates of the final Latent2Real model on eight untrained tasks.}
\label{tab:k32-zero-shot}
\begingroup
\definecolor{zerorule}{HTML}{B8C5D1}
\small
\setlength{\tabcolsep}{6pt}
\renewcommand{\arraystretch}{1.18}
\arrayrulecolor{zerorule}
\begin{tabularx}{0.82\linewidth}{@{}>{\raggedright\arraybackslash}X c@{}}
\toprule[0.9pt]
\textbf{Task} & \textbf{Success rate (\%)} \\
\midrule
\multicolumn{2}{@{}l}{\textbf{Zero-shot to new compositions}} \\
(a) Open-vocabulary pick-and-place & 62 \\
(b) Nested bowl and tissue placement & 46 \\
(c) Apple sweeping with a banana & 10 \\
(d) Apple retrieval from a lidded box & 36 \\
\addlinespace[4pt]
\multicolumn{2}{@{}l}{\textbf{Zero-shot to new skills}} \\
(e) Keyboard spacebar pressing & 40 \\
(f) Charger unplugging and placement & 36 \\
(g) Ring placement around a target & 38 \\
(h) Wiping up spilled water & 54 \\
\bottomrule[0.9pt]
\end{tabularx}
\arrayrulecolor{black}
\endgroup
\end{table}

\FloatBarrier

\subsubsection{In-Context Learning with Human Demonstrations}
\label{sec:k32-policy-with-demonstrations}

Section~\ref{sec:k32-exp-zeroshot} shows that language instructions alone can elicit zero-shot transfer to novel compositions and skills.
On the G1 humanoid, we compare the text-conditioned baseline with the ICL-trained policy, which also receives a human demonstration of the task goal and required interactions. We measure full-task success on \emph{apple sweeping with a banana}, where text-only zero-shot performance in Section~\ref{sec:k32-exp-zeroshot} is limited, and \emph{coffee pouring}, an unseen task in its corresponding G1 training configuration.

\paragraph{Model setup and ICL training.}
\label{sec:k32-icl-real-robot}
Our baseline is the strongest model from Section~\ref{sec:k32-exp-id}---Latent2Real pretrained on 200K hours of egocentric data and post-trained on G1---evaluated under task-text conditioning (\emph{w/o ICL}) against an ICL-trained policy that receives the same task text together with one human demonstration video (\emph{w/ ICL}), with robot observations and state provided in both conditions.
For mixed-source ICL training, we sample G1 real-robot data, the Pre-training ICL (External) subset of \href{https://huggingface.co/datasets/Robbyant-Research/HumanGen}{HumanGen}~\cite{robbyant2026humangen} released with Zero-WAM~\cite{zhou2026zerowam}, and RoboTwin with probabilities of 60\%, 38.587\%, and 1.413\%, respectively.
During training, human-demonstration conditioning is dropped at a rate of 10\%, while for samples retaining a valid demonstration, task-language conditioning is dropped at a rate of 40\%; whenever the demonstration is unavailable or dropped, the original task prompt is retained so that the policy stays responsive across both demonstration-conditioned and text-only inputs.

\begin{figure}[htbp]
  \centering
  \includegraphics[width=\linewidth]{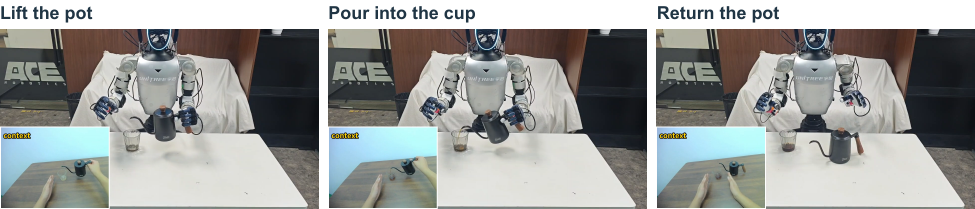}
  \caption{\textbf{Coffee pouring on G1.} The three frames show one ICL rollout. The lower-left insets show the corresponding stages of the human demonstration.}
  \label{fig:k32-icl-coffee-rollout}
\end{figure}

\paragraph{Real-robot evaluation and results.}
Evaluation human demonstration videos are excluded from training and assigned by task semantics, so tasks sharing semantics use a common reference video while distinct semantic groups use task-appropriate references.
Both conditions use identical task prompts, initial configurations, execution budgets, and task-completion criteria, with each task evaluated separately over 50 trials per condition and success defined by complete task execution.
Table~\ref{tab:k32-icl-policy} summarizes the resulting success rates on the two targeted G1 tasks; these results are limited to the two task instances and do not establish broad task-level generalization.
\begin{itemize}
  \item \textbf{Apple sweeping with a banana.} Whereas G1 training demonstrations use a brush for sweeping, this task requires using a banana to sweep the apple into the dustpan (see the zero-shot example in Figure~\ref{fig:k32-zero-shot-tasks}(c)). Full-task success is 10\% for the text-only baseline and 42\% for the ICL-trained policy (Table~\ref{tab:k32-icl-policy}).
  \item \textbf{Coffee pouring.} Success requires picking up the pot, pouring coffee into the cup, and returning the pot to the table in one coherent sequence (Figure~\ref{fig:k32-icl-coffee-rollout}). While the text-conditioned baseline fails to complete the full sequence (0\% success), the ICL-trained policy succeeds in 70\% of trials (Table~\ref{tab:k32-icl-policy}).
\end{itemize}

\begin{table}[htbp]
  \centering
  \caption{\textbf{Full-task success on G1.} The baseline receives the task text (\emph{w/o ICL}). The ICL-trained policy receives the same text and one human demonstration video (\emph{w/ ICL}).}
  \label{tab:k32-icl-policy}
  \small
  \begin{tabularx}{\linewidth}{@{}Xrr@{}}
    \toprule
    Task & w/o ICL (\%) & w/ ICL (\%) \\
    \midrule
    Apple sweeping with a banana & 10 & 42 \\
    Coffee pouring & 0 & 70 \\
    \bottomrule
  \end{tabularx}
\end{table}

\FloatBarrier

\subsubsection{Scaling Effects on Embodied Video Generation}
\label{sec:k32-exp-video-generation}

We use the robot subset of PAI-Bench-G~\cite{zhou2025pai} to evaluate how well videos generated by Kairos~3.2 follow manipulation instructions and depict physically plausible interactions.
Below, we compare the base and final checkpoints against published baselines and track the gains introduced by each post-training stage described in Section~\ref{sec:k32-embodied-video-generation}.

\paragraph{Evaluation setup.}
Each of the 174 evaluation conditions pairs an initial image with a manipulation instruction, from which the model generates a video depicting the requested manipulation.
We report visual quality (Quality, averaging eight visual quality metrics), domain-specific question-answering accuracy (Domain/VQA), and their arithmetic mean (Overall).
For each Kairos~3.2 checkpoint, Qwen3-VL-235B-A22B-Instruct answers the same 913 binary questions across the 174 generated videos, and Domain/VQA averages the per-video accuracies with equal weight.
Both video generation and evaluation fix the random seed to 0.

\paragraph{Comparison with published baselines.}
Among the base checkpoints in Table~\ref{tab:k32-paibench-robot}, Kairos~3.2 achieves the highest Domain/VQA (90.43) and Overall (83.51) scores.
After both post-training stages, it establishes new state-of-the-art results among the compared methods on the PAI-Bench-G robot subset, reaching 94.07 on Domain/VQA and 85.54 Overall---surpassing PF-Cosmos~\cite{zhang2026physisforcing}, the strongest published baseline in the table, by 0.81 and 0.37 points, respectively.

\begin{table}[htbp]
  \centering
  \caption{Results on the 174-condition robot subset of PAI-Bench-G (0--100; higher is better).
  Base model checkpoints and variants with additional post-training are shown in separate blocks.
  Citations identify the sources of the published scores, which retain their original evaluation protocols.}
  \label{tab:k32-paibench-robot}
  \small
  \setlength{\tabcolsep}{5.5pt}
  \begin{tabularx}{\linewidth}{@{}X rrrr@{}}
    \toprule
    Model & Param & Quality $\uparrow$ & Domain/VQA $\uparrow$ & Overall $\uparrow$ \\
    \midrule
    \multicolumn{5}{@{}l}{\textit{Base model checkpoints}} \\
    Wan2.2-I2V-A14B~\cite{zhang2026physisforcing} & 27B & 76.15 & 81.70 & 78.93 \\
    Veo 3.1~\cite{chen2026abot} & --- & \textbf{77.40} & 83.50 & 80.45 \\
    GigaWorld-0~\cite{chen2026abot} & 2B & 75.91 & 85.83 & 80.87 \\
    Wan2.5~\cite{chen2026abot} & --- & 75.48 & 86.44 & 80.96 \\
    ABot-PhysWorld~\cite{chen2026abot} & 14B & 76.78 & 87.85 & 82.32 \\
    Cosmos3-Nano-16B~\cite{kairos2026kairos31} & 16B & 77.20 & 88.04 & 82.62 \\
    Kairos 3.1~\cite{kairos2026kairos31} & 4B & 76.55 & 88.59 & 82.57 \\
    Kairos 3.2 (base) & 4B & 76.59 & 90.43 & 83.51 \\
    \midrule
    \multicolumn{5}{@{}l}{\textit{With additional post-training}} \\
    ABot-PhysWorld + DPO~\cite{chen2026abot} & 14B & 76.76 & 93.06 & 84.91 \\
    PF-Wan~\cite{zhang2026physisforcing} & 27B & 76.26 & 88.20 & \textsuperscript{\textdagger}82.23 \\
    PF-Cosmos~\cite{zhang2026physisforcing} & 16B & 77.08 & 93.26 & 85.17 \\
    Kairos 3.2 + physical align. & 4B & 76.54 & 91.82 & 84.18 \\
    \rowcolor{gray!12}
    Kairos 3.2 + physical align. + recursive refine. & 4B & 77.02 & \textbf{94.07} & \textbf{85.54} \\
    \bottomrule
  \end{tabularx}
  \vspace{3pt}
  \begin{minipage}{\linewidth}
    \footnotesize
    A dash indicates an unreported parameter count. For both Kairos versions, 4B denotes the Video DiT parameter count rounded to the nearest billion.\par
    PF-Wan and PF-Cosmos use the Wan2.2-I2V-A14B and Cosmos3-Nano-16B backbones, respectively.\par
    For Kairos 3.2, ``physical align.'' and ``recursive refine.'' denote physical representation alignment and recursive reward refinement (Section~\ref{sec:k32-embodied-video-generation}).\par
    \textsuperscript{\textdagger}The two scores in PhysisForcing Table~7 average to 82.23. The source lists 81.73.
  \end{minipage}
\end{table}
\FloatBarrier

\paragraph{Results by post-training stage.}
Breaking down the two post-training stages in Table~\ref{tab:k32-paibench-robot} reveals distinct, cumulative gains.
Physical representation alignment raises Domain/VQA by 1.39 points and Overall by 0.67 points without increasing visual quality, consistent with its goal of making object motion and spatial relationships more physically plausible during manipulation.
Subsequent GRPO training with recursive reward refinement (Section~\ref{sec:k32-embodied-video-generation}) adds a further 2.25 points on Domain/VQA and 1.36 points on Overall over the physically aligned checkpoint.

\FloatBarrier

\subsection{Benchmark Results in Embodied Agents}
\label{sec:k32-exp-benchmark}

\subsubsection{Evaluation Setup}

\paragraph{Benchmarks and policies.}
We evaluate across four established simulation benchmarks spanning single-arm, bimanual, and mobile manipulation: LIBERO~\cite{liu2023libero}; LIBERO-Plus~\cite{fei25libero-plus}, which probes robustness under camera, lighting, background, layout, and sensor perturbations; RoboTwin~2.0~\cite{chen2025robotwin}, trained on clean demonstrations only and tested in clean (C2C) and randomized (C2R) scenes; and RoboCasa~\cite{nasiriany2024robocasa}, using its RoboCasa50 protocol (24 atomic kitchen tasks with 50 human demonstrations each). Table~\ref{tab:k32-benchmark-main} compares three categories of systems.
\emph{Specialist models} use a separate checkpoint for each benchmark, comprising published specialist baselines and Kairos~3.1~\cite{kairos2026kairos31}.
\emph{Generalist models} serve all benchmarks they report with a single checkpoint: Being-H0.5~\cite{beingbeyond2026beingh05}, StarVLA-$\alpha$~\cite{ye2026starvlaalpha}, Qwen-VLA-Instruct~\cite{wang2026qwenvla}, and Kairos~3.2, which unifies all embodiments in OmniUAS (Section~\ref{sec:k32-wholebody}).
\emph{Agent systems} pair a high-level reasoning model with an underlying execution policy or use it to control the robot directly.
Whereas published baselines are adapted with each benchmark's demonstrations and native task instructions, Kairos~3.2 is jointly post-trained as a single cross-embodiment generalist with hierarchical instruction-tree supervision (Section~\ref{sec:k32-instruction-tree}).

\paragraph{Settings and metric.}
We evaluate native benchmark tasks in two modes.
In \emph{model} mode (Specialist and Generalist rows), the policy receives only the benchmark's single episode-level task instruction and executes autonomously until the episode ends.
In \emph{agent} mode (Agent rows), a high-level planner---a reasoning model with its harness---runs a planner--executor loop that decomposes tasks, monitors progress, and issues online instructions to the underlying execution policy (or controls the robot directly), scored by the same native benchmark evaluator.
All entries in Table~\ref{tab:k32-benchmark-main} report task success rates (\%) under standard benchmark protocols.

\begin{table}[tbp]
  \centering
  \caption{\textbf{Comparison with published methods on four manipulation benchmarks: success rate (\%).} All rows run in model mode, executing each benchmark's own task instruction, except those labeled Agent (agent mode). In the Kairos~3.2 + agent row, a reasoning-model harness drives the Kairos~3.2 policy. Specialist: benchmark- or skill-specific checkpoints; Generalist: one checkpoint across benchmarks; Agent: a reasoning-model harness around a policy or a reasoning model that controls the robot directly. RoboTwin~2.0: trained on clean demonstrations only, tested in clean (C2C) and randomized (C2R) scenes. Dashes: not reported, or excluded for unmatched or unverified protocol.}
  \label{tab:k32-benchmark-main}
  \footnotesize
  \setlength{\tabcolsep}{4pt}
  \renewcommand{\arraystretch}{0.95}
  \begin{tabularx}{\linewidth}{@{}l c *{6}{>{\centering\arraybackslash}X}@{}}
    \toprule
     &  & LIBERO & LIBERO & \multicolumn{3}{c}{RoboTwin 2.0} & RoboCasa \\
    \cmidrule(lr){5-7}
    Method & Type &  & Plus & C2C & C2R & Avg. & 50 \\
    \midrule
    Diffusion Policy~\cite{chi2023diffusionpolicy} & Specialist & 72.4 & --- & 28.0 & 0.6 & 14.3 & --- \\
    ACT~\cite{zhao2023act} & Specialist & --- & --- & 29.7 & 1.7 & 15.7 & --- \\
    OpenVLA-OFT~\cite{kim2025finetuningvisionlanguageactionmodelsoptimizing} & Specialist & 97.1 & 69.6 & --- & --- & --- & --- \\
    $\pi_{0.5}$~\cite{intelligence2025pi05visionlanguageactionmodelopenworld} & Specialist & 96.9 & 85.7 & 70.7 & 46.0 & 58.3 & 41.4 \\
    X-VLA~\cite{zheng2025xvlasoftpromptedtransformerscalable} & Specialist & 98.1 & 70.5 & 68.0 & 20.9 & 44.5 & --- \\
    Cosmos Policy~\cite{kim2026cosmospolicyfinetuningvideo} & Specialist & 98.5 & 82.2 & --- & --- & --- & 67.1 \\
    LingBot-VA~\cite{lingbot-va2026} & Specialist & 98.5 & 69.5 & 80.7 & 34.6 & 57.7 & --- \\
    ABot-M0~\cite{yang2026abot} & Specialist & 98.6 & 80.5 & 57.4 & 30.4 & 43.9 & --- \\
    Fast-WAM~\cite{yuan2026fastwam} & Specialist & 97.6 & 50.0 & 77.8 & 1.9 & 39.8 & 49.5 \\
    X-WAM~\cite{guo2026unified} & Specialist & --- & --- & 70.0 & 25.8 & 47.9 & 79.2 \\
    X-WAM + GeoBoN~\cite{guo2026unified} & Specialist & --- & --- & --- & --- & --- & 82.5 \\
    Being-H0.7~\cite{beingbeyond2026beingh07} & Specialist & --- & 84.8 & --- & --- & --- & 62.1 \\
    Z-1 (RL)~\cite{cao2026z1} & Specialist & --- & --- & --- & --- & --- & 80.6 \\
    ABot-M0.5~\cite{chen2026abotm05} & Specialist & \textbf{99.4} & 83.4 & --- & --- & --- & --- \\
    PointmapVLA~\cite{davian2026pointmapvla} & Specialist & 99.0 & 92.4 & --- & --- & --- & 78.2 \\
    GigaBrain-0.7~\cite{gigabrain2026gigabrain07} & Specialist & --- & --- & 66.8 & 67.9 & 67.4 & --- \\
    LAWA~\cite{li2026lawa} & Specialist & --- & 74.4 & --- & --- & --- & --- \\
    InternW0-$\Delta$~\cite{miao2026internw0delta} & Specialist & 99.0 & 92.8 & 90.0 & 71.9 & 81.0 & --- \\
    UniWAM~\cite{song2026uniwam} & Specialist & 99.2 & 92.6 & 75.1 & 67.6 & 71.3 & --- \\
    R$^2$-WAM~\cite{liu2026r2wam} & Specialist & --- & 87.3 & --- & --- & --- & --- \\
    PICA-WAM~\cite{zou2026picawam} & Specialist & 99.2 & \textbf{93.3} & 90.7 & 74.7 & 82.7 & --- \\
    CloudRobo-WM-Preview~\cite{cloudrobo2026preview} & Specialist & --- & --- & 88.9 & 75.0 & 82.0 & --- \\
    HumanWAM-Goal~\cite{ma2026openhumanwam} & Specialist & --- & --- & 92.7 & \textbf{86.5} & \textbf{89.6} & --- \\
    CloudRobo-WM1.2~\cite{cloudrobo2026wm12} & Specialist & 99.3 & 91.4 & \textbf{95.3} & 82.7 & 89.0 & --- \\
    Kairos 3.1~\cite{kairos2026kairos31} & Specialist & --- & 90.8 & --- & --- & --- & --- \\
    \cmidrule(l){1-8}
    Being-H0.5~\cite{beingbeyond2026beingh05} & Generalist & 97.6 & --- & --- & --- & --- & 53.3 \\
    StarVLA-$\alpha$ (Generalist)~\cite{ye2026starvlaalpha} & Generalist & 97.8 & 79.7 & --- & --- & --- & --- \\
    Qwen-VLA-Instruct~\cite{wang2026qwenvla} & Generalist & 97.9 & --- & --- & --- & --- & --- \\
    \rowcolor{gray!12}
    Kairos 3.2 & Generalist & 98.3 & 92.9 & 86.1 & 79.5 & 82.8 & \textbf{83.1} \\
    \cmidrule(l){1-8}
    AgenticRoboRL (RPent)~\cite{liu2026agenticroborl} & Agent & --- & 72.2 & --- & --- & --- & --- \\
    RoboDuo ($\pi_{0.5}$)~\cite{wang2026roboduo} & Agent & \textbf{98.4} & --- & --- & --- & --- & --- \\
    GPT-GEAR (GPT-6 Astra)~\cite{zhou2026gptgear} & Agent & --- & 83.5\textsuperscript{\(*\)} & --- & --- & --- & --- \\
    PEAR (Qwen3.8-27B)~\cite{tang2026robotuse} & Agent & 74.4 & 62.2 & --- & --- & --- & --- \\
    GPT-6.1 Sol & Agent & 76.2\textsuperscript{\(\dagger\)} & --- & --- & --- & --- & --- \\
    GPT-6 Astra & Agent & 80.6\textsuperscript{\(\dagger\)} & 90.6\textsuperscript{\(\ddagger\)} & 91.1\textsuperscript{\(\ddagger\)} & 85.7\textsuperscript{\(\ddagger\)} & 88.4\textsuperscript{\(\ddagger\)} & --- \\
    \rowcolor{gray!12}
    Kairos 3.2 + agent & Agent & --- & \textbf{96.5} & \textbf{92.3} & \textbf{88.9} & \textbf{90.6} & \textbf{84.2} \\
    \bottomrule
  \end{tabularx}
  \par\smallskip
  \begin{tabularx}{\linewidth}{@{}l@{\hspace{0.5em}}>{\raggedright\arraybackslash}X@{}}
    \textsuperscript{\(*\)} & GPT-GEAR reports 334 successes in 400 trials on LIBERO-Plus (10,030 instances in the full benchmark). \\
    \textsuperscript{\(\dagger\)} & Without a harness (Tang et al.~\cite{tang2026robotuse}, maximum reasoning effort). \\
    \textsuperscript{\(\ddagger\)} & With a harness (Li et al.~\cite{li2026jil}, GPT-6 Astra baseline in the JiL study). \\
  \end{tabularx}

\end{table}

\subsubsection{Results and Analysis}

\paragraph{Cross-embodiment generalist execution in model mode.}
Table~\ref{tab:k32-benchmark-main} demonstrates the broad cross-embodiment generalization of Kairos~3.2 in standalone model mode.
Among published methods, nearly every strong score relies on a benchmark-specific specialist checkpoint trained for a single robot and domain, whereas prior generalist models drop sharply on harder benchmarks---Being-H0.5 reaches only 53.3\% on RoboCasa50 and StarVLA-$\alpha$ reaches 79.7\% on LIBERO-Plus.
By contrast, a \emph{single} Kairos~3.2 generalist checkpoint acts across single-arm, bimanual, and mobile manipulation through OmniUAS and Latent2Real with strong out-of-distribution retention:
it sets a new model-mode state of the art on \textbf{RoboCasa50 at 83.1\%}---surpassing the strongest specialist (X-WAM + GeoBoN, 82.5\%) by 0.6 points, RL-trained Z-1 (80.6\%) by 2.5 points, and generalist Being-H0.5 (53.3\%) by 29.8 points;
it leads all generalist models on \textbf{LIBERO at 98.3\%} (ahead of Qwen-VLA-Instruct at 97.9\%, StarVLA-$\alpha$ at 97.8\%, and Being-H0.5 at 97.6\%) and reaches \textbf{92.9\% on LIBERO-Plus}---exceeding generalist StarVLA-$\alpha$ (79.7\%) by 13.2 points, outperforming Kairos~3.1 (90.8\%) and nearly all specialists, and matching the top specialist (PICA-WAM, 93.3\%) within 0.4 points under severe camera, lighting, and layout perturbations;
and it averages \textbf{82.8\% on RoboTwin~2.0} (86.1\% clean / 79.5\% randomized), matching top bimanual specialists such as PICA-WAM (82.7\%) while retaining strong accuracy under full scene randomization.

Because Kairos~3.2 is trained across embodiments with multi-granularity instruction trees spanning atomic motions, subtasks, and long-horizon goals, standalone model-mode evaluation---which provides only a single static task instruction per episode---exercises only part of its capability.
Its instruction-tree supervision is built directly for online steerability, enabling a high-level agent to guide and correct the underlying policy step by step.

\paragraph{Agent-native synergy and state-of-the-art agent performance.}
When deployed inside an embodied agent system, the steerability cultivated by instruction-tree supervision and cross-embodiment Latent2Real execution turns directly into state-of-the-art task completion.
In a planner--executor loop, a frontier reasoning model takes over high-level decision-making, monitoring progress, diagnosing failures, and issuing targeted online interventions, while relying on the underlying world-action model for fast, contact-rich physical control.
We pair the exact same Kairos~3.2 generalist checkpoint with our Judgment-in-the-Loop (JiL) agent system~\cite{li2026jil}, which adaptively invokes a GPT-6 Astra planner only at critical execution moments.

As shown in Table~\ref{tab:k32-benchmark-main}, Kairos~3.2 + agent improves substantially on every evaluated benchmark and establishes new overall state-of-the-art results across all three, outperforming every listed specialist model, generalist model, and external agent system:
\begin{itemize}
  \item \textbf{LIBERO-Plus:} rises from 92.9\% to \textbf{96.5\%} (+3.6 points), surpassing the strongest specialist (PICA-WAM, 93.3\%) by 3.2 points, the full-episode GPT-6 Astra agent baseline (90.6\%) by 5.9 points, and prior agent baselines (GPT-GEAR 83.5\%, AgenticRoboRL 72.2\%, PEAR 62.2\%) by 13.0--34.3 points.
  \item \textbf{RoboTwin~2.0:} jumps from 82.8\% to \textbf{90.6\% average} (+7.8 points)---rising from 86.1\% to \textbf{92.3\%} in clean scenes (+6.2) and from 79.5\% to \textbf{88.9\%} in randomized scenes (+9.4)---exceeding the strongest specialist overall (HumanWAM-Goal, 89.6\% average / 86.5\% randomized; CloudRobo-WM1.2, 89.0\% average / 82.7\% randomized) as well as full-episode GPT-6 Astra control (88.4\% average / 85.7\% randomized).
  \item \textbf{RoboCasa50:} improves further from 83.1\% to \textbf{84.2\%} (+1.1 points), extending its lead to 1.7 points above the best specialist (X-WAM + GeoBoN, 82.5\%).
\end{itemize}

Two core capabilities of Kairos~3.2 drive this synergy.
First, because Kairos~3.2 is already a strong cross-embodiment generalist on its own, JiL invokes the high-level agent only sparsely---in just \textbf{23.6\% of episodes} (\textbf{1.09 calls per episode} on average)---leaving Kairos~3.2 to complete the remaining 76.4\% autonomously. This makes the hybrid system far faster and cheaper than pure agent baselines that keep the reasoning model in control throughout, while delivering strictly higher accuracy than full-episode GPT-6 Astra control (96.5\% vs.\ 90.6\% on LIBERO-Plus; 90.6\% vs.\ 88.4\% on RoboTwin~2.0).
Second, at the critical moments when JiL intervenes---especially under strong perturbations in LIBERO-Plus and randomized RoboTwin~2.0 scenes---instruction-tree supervision ensures that the underlying executor responds faithfully to online corrective commands instead of reverting to habitual scene priors.
Section~\ref{sec:k32-abl-instruction} isolates this instruction-tree contribution in a controlled agent-mode ablation on RoboCasa50, and Section~\ref{sec:k32-exp-id} confirms the corresponding planner--executor scaling trend on real Unitree~G1 robots (Figure~\ref{fig:k32-steer-scaling}).

\begin{figure}[!t]
  \centering
  \includegraphics[width=\linewidth]{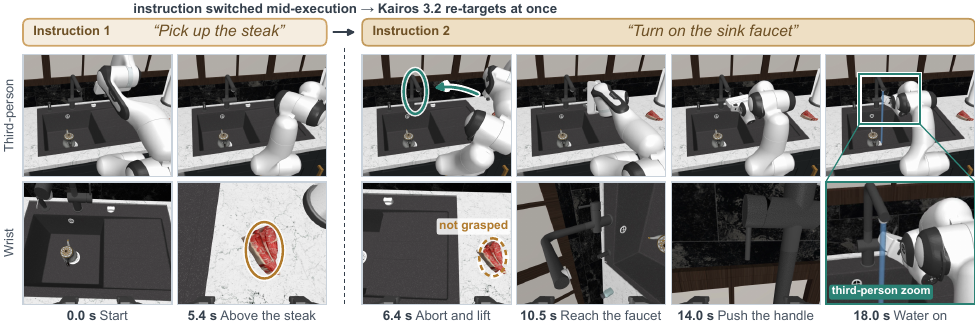}
  \caption{\textbf{Dynamic steerability under instruction switching on RoboCasa.} One continuous rollout of the frozen Kairos~3.2 policy is shown from the third-person view (top) and the wrist camera (bottom). The policy follows the initial steak-picking instruction, then redirects to the faucet after the instruction is updated to turn on the water.}
  \label{fig:k32-steerability-robocasa}
\end{figure}

\paragraph{Dynamic steerability under instruction switching.}
Steerability extends beyond following an instruction specified at the start of an episode: an agent-native executor must remain responsive to online changes in the planner's intent throughout execution.
As illustrated in Figure~\ref{fig:k32-steerability-robocasa}, under the initial instruction ``Pick up the steak,'' Kairos~3.2 approaches the steak and prepares to grasp it.
When the instruction is updated mid-rollout to ``Turn on the sink faucet,'' the policy immediately abandons the ongoing grasp---leaving the steak untouched---redirects across the sink toward the faucet, and turns on the water without resetting the episode.
This qualitative rollout directly visualizes the online responsiveness that allows high-level agents to steer and recover Kairos~3.2 smoothly in closed loop.

\subsection{Evaluating World-Model-Guided Self-Evolution}
\label{sec:k32-exp-self-evolving}

Beyond following instructions issued by a high-level agent,
a general-purpose embodied executor should be able to anticipate
the consequences of its own actions and refine its execution
accordingly. We evaluate this self-evolving capability of
Kairos~3.2 from two complementary perspectives:
(i) \emph{prediction fidelity}, which examines whether the
action-conditioned world model faithfully captures execution
failures and their boundaries, and
(ii) \emph{execution utility}, which examines whether predictive
feedback improves agent-level task completion through
closed-loop action refinement.

\subsubsection{Prediction Fidelity of the Action-Conditioned World Model}
\label{sec:k32-exp-ac-prediction-fidelity}

Reliable prediction of action consequences is fundamental
to self-evolving execution. Beyond generating visually
plausible futures, an action-conditioned world model must
faithfully capture how different actions lead to different
execution outcomes, particularly in failure-prone situations.

We evaluate the action-conditioned world model of Kairos~3.2
on the RoboTwin tasks in
WorldFailBench~\cite{zhang2026worldfailbench}, which
characterizes execution failures along three complementary
dimensions: \emph{failure stage}, \emph{failure type},
and \emph{failure boundary}. Specifically, we report
failure-stage frequency error (SFE) and policy correlation
(SPC), failure-type frequency error (TFE) and policy
correlation (TPC), and failure-boundary accuracy (OA) and
boundary error (GE). All results are equally weighted
across tasks and obtained using a single Kairos~3.2
world model.

\begin{table}[htbp]
    \centering
    \caption{\textbf{Prediction fidelity of action-conditioned
    world models on WorldFailBench.}
    Evaluation is conducted on the RoboTwin tasks in
    WorldFailBench~\cite{zhang2026worldfailbench},
    with equal weighting across tasks.
    Arrows indicate the preferred direction.
    Bold denotes the best result in each column.}
    \label{tab:k32-self-evolving-failure-understanding}
    \small
    \setlength{\tabcolsep}{4pt}
    \renewcommand{\arraystretch}{1.15}
    \begin{tabularx}{\linewidth}
        {l *{6}{>{\centering\arraybackslash}X}}
        \toprule
        \multirow{2}{*}{\textbf{World Model}}
        & \multicolumn{2}{c}{\textbf{Failure Stage}}
        & \multicolumn{2}{c}{\textbf{Failure Type}}
        & \multicolumn{2}{c}{\textbf{Failure Boundary}} \\
        \cmidrule(lr){2-3}
        \cmidrule(lr){4-5}
        \cmidrule(lr){6-7}
        & SFE $\downarrow$
        & SPC $\uparrow$
        & TFE $\downarrow$
        & TPC $\uparrow$
        & OA $\uparrow$
        & GE $\downarrow$ \\
        \midrule
        A2World~\cite{huang2026learningtransferabledynamicspriors}
        & 0.783 & $-0.061$ & 0.211 & 0.134
        & 0.500 & 0.585 \\
        BWM~\cite{bwm2026}
        & 0.751 & 0.045 & 0.236 & 0.011
        & 0.433 & 0.590 \\
        Cosmos-Predict-2.5~\cite{nvidia2025worldsimulationvideofoundation}
        & 0.817 & $-0.046$ & 0.335 & 0.023
        & 0.450 & 0.695 \\
        Ctrl-World~\cite{guo2026ctrlworldcontrollablegenerativeworld}
        & 0.633 & 0.095 & 0.171 & 0.191
        & 0.617 & 0.550 \\
        DW05~\cite{dexmal2026dw05}
        & 0.655 & 0.052 & 0.159 & 0.402
        & 0.383 & 0.617 \\
        DreamDojo~\cite{gao2026dreamdojo}
        & 0.667 & $-0.123$ & 0.224 & $-0.102$
        & 0.450 & 0.620 \\
        GE-Sim 2.0~\cite{qiu2026gesim20roadmapcomprehensive}
        & 0.721 & $-0.005$ & 0.239 & 0.239
        & 0.500 & 0.568 \\
        \midrule
        \rowcolor{gray!12}
        Kairos~3.2
        & \textbf{0.586}
        & \textbf{0.138}
        & \textbf{0.144}
        & \textbf{0.444}
        & \textbf{0.683}
        & \textbf{0.380} \\
        \bottomrule
    \end{tabularx}
\end{table}

As shown in
Table~\ref{tab:k32-self-evolving-failure-understanding},
Kairos~3.2 achieves the best results across all six metrics
among the evaluated world models, exhibiting lower
failure-frequency errors, stronger policy-level correlations,
and more accurate failure-boundary predictions.
In particular, it achieves a failure-boundary accuracy
of 0.683 and reduces the boundary error to 0.380,
compared with 0.617 and 0.550, respectively, for the
strongest competing model on these metrics.

These results demonstrate improved fidelity in capturing
execution failures and changes in execution outcomes under
action deviations, although accurately preserving policy-level
failure correlations remains challenging. Such predictive
capability provides a foundation for anticipating undesirable
action outcomes. We next investigate whether it can be
translated into improved physical execution through
world-model-guided action refinement.

\FloatBarrier

\subsubsection{Agent Task Completion with Self-Evolving Execution}
\label{sec:k32-exp-agent-world-model-feedback}

Having evaluated the prediction fidelity of the
action-conditioned world model, we further investigate
whether its predictive capability can be translated into
improved agent-level task completion.
While a high-level agent adapts its instructions in response
to environmental feedback, Kairos~3.2 can further refine
its physical execution by anticipating the consequences
of candidate actions.

The evaluation is conducted within a closed-loop
agent--executor system. At the agent level, the high-level
agent decomposes the task, interprets environmental feedback,
and dynamically updates the instructions issued to Kairos.
At the execution level, given the current instruction,
observation, and robot state, the Kairos policy generates
$K=8$ candidate action chunks, including its default
candidate $A_0$.
Following Section~\ref{sec:k32-policy-self-evolution},
the action-conditioned world model predicts the outcomes
of these candidates, and a frozen Robometer evaluator
assesses their predicted execution quality to guide action
selection. The selected action prefix is executed in the
environment, and the resulting observations inform
subsequent decisions at both levels.

Through these complementary feedback loops, the agent
adapts \emph{what} should be accomplished, while Kairos
refines \emph{how} the instruction is physically executed.
This self-evolving process takes place during inference
without requiring any updates to model parameters.

To evaluate the contribution of world-model-guided
self-evolution beyond agent-level adaptation, we compare
two agent--executor configurations:
\begin{itemize}
  \item \textbf{Kairos~3.2 + Agent.} The executor follows the default action candidate $A_0$, while the agent dynamically updates instructions based on real environmental feedback.
  \item \textbf{Kairos~3.2 + Agent + World-model feedback.} The executor additionally leverages predicted action outcomes to refine its execution. It selects the highest-scoring candidate whose predicted advantage over $A_0$ remains stable under small image perturbations, and retains $A_0$ when no alternative candidate qualifies.
\end{itemize}

Both configurations share the same agent configuration
and harness, Kairos~3.2 checkpoint, candidate-generation
settings, selection schedule, action-prefix length,
and execution budget. The task subset, initial conditions,
perturbation type, trigger, and magnitude are held fixed
across the controlled comparison.
Both configurations receive real environmental feedback,
while predicted futures are used exclusively for action
selection. Full-task completion is determined by RoboTwin's
native success predicates within the execution budget.

\begin{table}[htbp]
    \centering
    \caption{\textbf{Agent task completion with
    world-model-guided self-evolving execution on
    RoboTwin~2.0.}
    C2C and C2R denote clean-to-clean and
    clean-to-randomized evaluation, respectively.
    Avg. denotes their mean success rate.
    Each rate is reported to one decimal place.
    Gains are percentage-point differences from the
    reported standalone Kairos~3.2 average.
    The no-agent and agent baselines follow
    Table~\ref{tab:k32-benchmark-main}.}
    \label{tab:k32-self-evolving-selection}
    \small
    \begin{tabularx}{\linewidth}{@{}X rrr r@{}}
        \toprule
        Method & C2C & C2R & Avg. & Gain (pp) \\
        \midrule
        Kairos~3.2 (no agent)
        & 86.1 & 79.5 & 82.8 & --- \\
        Kairos~3.2 + Agent
        & 92.3 & 88.9 & 90.6 & +7.8 \\
        \rowcolor{gray!12}
        Kairos~3.2 + Agent + World-model feedback
        & \textbf{92.8}
        & \textbf{89.9}
        & \textbf{91.3}
        & \textbf{+8.5} \\
        \bottomrule
    \end{tabularx}
\end{table}

As shown in Table~\ref{tab:k32-self-evolving-selection},
introducing a high-level agent improves the average task
success rate from 82.8\% to 90.6\%.
World-model-guided self-evolving execution further
increases the success rate to 91.3\%, yielding an
additional improvement of 0.7 percentage points over
the agent--executor baseline and a total improvement
of 8.5 percentage points over standalone Kairos~3.2.
Notably, world-model feedback yields a larger improvement
under randomized environments (+1.0 percentage points)
than under clean environments (+0.5 percentage points),
suggesting its potential utility under greater environmental
variability.

Together with the prediction fidelity results, these
findings provide evidence that world-model predictions
can be translated into practical execution improvements.
Rather than relying solely on feedback from actions
already executed, Kairos~3.2 anticipates potential
action consequences and refines its behavior before
execution. This complements high-level agent adaptation
with executor-level predictive refinement, enabling
self-evolving physical execution without additional
model training.

\FloatBarrier

\subsection{Ablation Studies}
\label{sec:k32-ablation}

We analyze the two capabilities underlying the agent performance in Section~\ref{sec:k32-exp-benchmark} across six controlled pretraining runs that share the full Kairos~3.2 configuration as a common reference and vary one factor at a time. Section~\ref{sec:k32-abl-instruction} isolates \textbf{behavior invocation}: whether hierarchical instruction-tree supervision (Section~\ref{sec:k32-instruction-tree}) enables a frozen executor to accurately understand and follow online commands issued by a high-level planner in \emph{agent} mode. Section~\ref{sec:k32-abl-latent2real} isolates \textbf{physical execution}: whether the core architectural and inference mechanisms of Latent2Real (Section~\ref{sec:k32-latent2real})---single-pass future video prediction, foresight-causal co-denoising, and Dual-FFN parameter sharing---convert learned representations into accurate, low-latency robot actions on the standalone world-action model. Every variant is pretrained under its target configuration, post-trained on RoboCasa50, and evaluated in closed loop.

\paragraph{Pretraining.}
All six runs train on the same fixed 5K-hour subset randomly sampled from the pretraining corpus, combining 3,750 hours of egocentric human video with 1,250 hours of robot trajectories ($3{:}1$). Following the real-only baseline in Section~\ref{sec:k32-exp-scaling}, every run warm-starts from the same latent-pretrained checkpoint---initializing Dual-FFN variants via isomorphic FFN cloning (Section~\ref{sec:k32-stagewise-training}) and cloning the full Action DiT into both branches for the fully separate variant---and trains for 20,000 steps on 64 GPUs at a global batch size of 256. Data mixtures, paired latent--real targets, and batch ordering are held identical across runs so that each comparison isolates a single factor.

\paragraph{Post-training and evaluation.}
Each pretrained checkpoint is post-trained for 20,000 steps under an identical recipe on RoboCasa50---the 24 atomic kitchen tasks of RoboCasa~\cite{nasiriany2024robocasa} with 50 human demonstrations per task---while preserving its pretraining architecture, denoising objective, and instruction-supervision regime (using instruction-tree supervision by default, and task-level instructions only for the w/o-tree variant; co-denoising variants extract paired 32D latent targets on the demonstrations with the same frozen CD-LAM encoder). We evaluate EMA checkpoints under the standard RoboCasa protocol with matched seeds and initial states over 50 trials per task (1,200 rollouts per checkpoint), reporting the unweighted mean success rate across all 24 tasks. The instruction-tree ablation (Table~\ref{tab:k32-abl-instruction}) is evaluated directly in \emph{agent} mode under an identical high-level planner (Section~\ref{sec:k32-exp-benchmark}), whereas the Latent2Real architectural ablations (Tables~\ref{tab:k32-abl-components} and~\ref{tab:k32-abl-structure}) are evaluated in \emph{model} mode on native task instructions to isolate physical execution quality without confounding planner variance. For the Latent2Real architectural ablations (Tables~\ref{tab:k32-abl-components} and~\ref{tab:k32-abl-structure}), we also report single-call inference latency as the mean wall-clock time over warm runs excluding VLM encoding, measured at batch size one on an NVIDIA Jetson AGX Thor with five action denoising steps and a 36-step action chunk. Across all three tables, the shaded row denotes the same shared default Kairos~3.2 checkpoint, and $\Delta$ reports percentage-point differences from that reference.

\subsubsection{Instruction Trees and Behavior Invocation}
\label{sec:k32-abl-instruction}

In a planner--executor loop, high-level reasoning translates into task completion only if the frozen executor can accurately invoke the behavior requested by each online command---even when instructions arrive at atomic granularity or use varied phrasings. Hierarchical instruction trees target this capability by supervising nested behavioral intervals across temporal scales and phrasing variants (Section~\ref{sec:k32-instruction-tree}). Holding the full Latent2Real architecture fixed, Table~\ref{tab:k32-abl-instruction} compares two instruction-supervision regimes:
\begin{itemize}
  \item \textbf{Task-level only (w/o tree).} Trained solely with a single task-level instruction per episode, without sub-episode instruction-tree nodes or phrasing mutations.
  \item \textbf{Instruction tree (default).} Trained with hierarchical instruction-tree supervision across retained nodes and phrasing variants (the shared default Kairos~3.2 checkpoint).
\end{itemize}

Both checkpoints are evaluated in \emph{agent} mode under the same frozen high-level planner and call budget (Section~\ref{sec:k32-exp-benchmark}), where the planner decomposes each task online into atomic commands while the native benchmark evaluator scores full-task completion. This controlled comparison directly tests whether instruction-tree supervision equips the executor to reliably invoke and follow online planner commands.

\begin{table}[htbp]
  \centering
  \caption{\textbf{Ablation of instruction-tree supervision in agent mode.} Closed-loop full-task success rates (\%) on RoboCasa50 after 20,000 post-training steps, averaged over its 24 tasks: an identical high-level planner issues online atomic instructions to each frozen policy. $\Delta$ denotes the percentage-point difference from the shared default Kairos~3.2 checkpoint (shaded).}
  \label{tab:k32-abl-instruction}
  \small
  \begin{tabular}{l c c}
    \toprule
    Instruction supervision & Agent success rate (\%) & $\Delta$ \\
    \midrule
    Task-level only (w/o tree) & 81.1 & $-1.3$ \\
    \rowcolor{gray!12}
    Instruction tree & 82.4 & 0.0 \\
    \bottomrule
  \end{tabular}
\end{table}

Removing instruction-tree supervision lowers agent-mode full-task success from 82.4\% to 81.1\% ($-1.3$ points). Under the same frozen planner and call budget, this drop reflects weaker behavior invocation: a policy trained only on episode-level task instructions struggles to follow online atomic commands and varied phrasings issued mid-episode, causing the agent's plans to stall even when the required physical motions are within reach. Instruction-tree supervision closes this gap without modifying the executor architecture, translating high-level planning into higher end-to-end agent completion.

\subsubsection{Latent2Real and Physical Execution}
\label{sec:k32-abl-latent2real}

Accurate instruction invocation alone is insufficient if the executor cannot reliably execute the requested physical motion. Holding instruction-tree supervision fixed, we next ablate the three core mechanisms of Latent2Real---single-pass future video prediction, foresight-causal co-denoising, and Dual-FFN parameter sharing. Because these choices govern how visual and motion priors are transformed into physical controls rather than planner--executor language alignment, we evaluate all architectural variants directly on the standalone world-action model in \emph{model} mode on RoboCasa50, isolating execution fidelity and runtime overhead without requiring agent-harness re-evaluation across every variant.

\paragraph{Single-pass future video prediction.}
\label{sec:k32-abl-video}
To isolate the effect of single-pass future video prediction (Section~\ref{sec:k32-attention-routing}), rows~(a) and~(c) of Table~\ref{tab:k32-abl-components} compare the default Kairos~3.2 configuration against a variant that removes future-video conditioning while keeping latent--real co-denoising intact (the \emph{co-denoising} and Kairos~3.2 paths in Figure~\ref{fig:k32-pipeline-attention}).

Removing single-pass future video prediction reduces closed-loop success from 80.92\% to 73.67\% ($-7.25$ points), at a cost of 24.50\,ms per policy call (161.97 vs.\ 137.47\,ms, $+17.8\%$). Conditioning action denoising on cached future-video features therefore delivers a substantial physical-execution gain at modest runtime overhead.

\paragraph{Co-denoising of latent and real actions.}
\label{sec:k32-abl-codenoise}
To isolate paired latent--real co-denoising (Section~\ref{sec:k32-attention-routing}), rows~(b) and~(c) of Table~\ref{tab:k32-abl-components} compare the full Kairos~3.2 pipeline against a real-action-only variant that removes joint latent--real co-denoising while retaining single-pass future video prediction (the \emph{one-video} and Kairos~3.2 paths in Figure~\ref{fig:k32-pipeline-attention}).

Removing co-denoising lowers task success from 80.92\% to 76.92\% ($-4.00$ points), while co-denoising adds only 7.32\,ms per policy call (161.97 vs.\ 154.65\,ms, $+4.7\%$). Taken together, rows~(a)--(c) of Table~\ref{tab:k32-abl-components} confirm that spatial visual foresight from the Video DiT and high-frequency motion guidance from latent co-denoising are complementary, contributing 7.25 and 4.00 percentage points of closed-loop accuracy at modest per-call cost---strengthening the execution backbone without inflating closed-loop agent latency.

\begin{table}[htbp]
  \centering
  \caption{\textbf{Ablation of single-pass future video prediction and co-denoising.} Closed-loop success rates (\%) on RoboCasa50 in model mode after 20,000 post-training steps, averaged over its 24 tasks, and inference latency per policy call excluding VLM encoding. Each non-default row removes one mechanism from the shared default Kairos~3.2 configuration (shaded; the same checkpoint as Table~\ref{tab:k32-abl-instruction}, evaluated here in model mode); $\Delta$ denotes the difference in percentage points.}
  \label{tab:k32-abl-components}
  \small
  \begin{tabular}{l c c c c c}
    \toprule
      & Single-pass future video & Co-denoising & Model success rate (\%) & $\Delta$ & Latency (ms) \\
    \midrule
    (a) & $\times$ & $\checkmark$ & 73.67 & $-7.25$ & 137.47 \\
    (b) & $\checkmark$ & $\times$ & 76.92 & $-4.00$ & 154.65 \\
    \rowcolor{gray!12}
    (c) & $\checkmark$ & $\checkmark$ & 80.92 & 0.00 & 161.97 \\
    \bottomrule
  \end{tabular}
\end{table}

\paragraph{Action DiT structure.}
\label{sec:k32-abl-structure}
To validate the Dual-FFN design of the Latent2Real Action DiT (Section~\ref{sec:k32-dual-action}), Table~\ref{tab:k32-abl-structure} compares three parameter-sharing topologies between the latent and real action streams while holding single-pass future video prediction and co-denoising fixed (all variants retain domain-specific input projections and velocity heads):
\begin{itemize}
  \item \textbf{Fully shared.} A single Action DiT shares all attention, conditioning modulation, and per-block FFN parameters across both action streams.
  \item \textbf{Fully separate.} Two unshared Action DiTs parameterize the latent and real streams with independent attention, conditioning modulation, and FFN weights, forming a three-stream MoT with the Video DiT under the same foresight-causal mask.
  \item \textbf{Dual-FFN (default).} Both action streams share all 32 attention and conditioning modulation layers to transfer cross-modal temporal alignment while maintaining dedicated width-4,096 per-block FFNs to isolate domain-specific transformations (identical to row~(c) of Table~\ref{tab:k32-abl-components}).
\end{itemize}

\begin{table}[htbp]
  \centering
  \caption{\textbf{Ablation of the Action DiT structure.} Closed-loop success rates (\%) on RoboCasa50 in model mode after 20,000 post-training steps, averaged over its 24 tasks, and inference latency per policy call excluding VLM encoding. All variants use domain-specific input projections and output heads and enable both single-pass future video prediction and one-way co-denoising. $\Delta$ denotes the percentage-point difference from the default Dual-FFN structure (shaded; identical to row~(c) of Table~\ref{tab:k32-abl-components}).}
  \label{tab:k32-abl-structure}
  \small
  \begin{tabular}{l c c c c c}
    \toprule
    Structure & Attention \& conditioning & FFN & Model success rate (\%) & $\Delta$ & Latency (ms) \\
    \midrule
    Fully shared & Shared & Shared & 77.75 & $-3.17$ & 154.75 \\
    Fully separate & Separate & Separate & 78.33 & $-2.59$ & 154.45 \\
    \rowcolor{gray!12}
    Dual-FFN & Shared & Separate & 80.92 & 0.00 & 161.97 \\
    \bottomrule
  \end{tabular}
\end{table}

Dual-FFN outperforms both alternatives, surpassing the fully shared topology by 3.17 points (80.92\% vs.\ 77.75\%) and the fully separate topology by 2.59 points (80.92\% vs.\ 78.33\%). Sharing every parameter forces a single FFN stack to transform compact visual-transition codes and sparse physical coordinates simultaneously, inducing cross-domain interference that largely erodes the benefit of co-denoising. Conversely, isolating the two Action DiTs prevents video--latent batches from shaping the attention and conditioning modulation layers used by the real-action stream, severing the transfer of cross-modal temporal alignment during pretraining. Dual-FFN resolves this tension by pairing shared cross-modal routing with domain-specific channel transformations, adding under 8\,ms per call relative to either alternative (161.97 vs.\ 154.45--154.75\,ms). Although these Latent2Real ablations are evaluated on the standalone model, each design choice improves single-step physical execution accuracy at low per-call latency---directly reducing execution failures per subgoal and providing a stronger physical foundation for the closed-loop agent system in Section~\ref{sec:k32-exp-benchmark}.

\addtocontents{toc}{\protect\setcounter{tocdepth}{1}}
\section{Related Work}
\label{sec:k32-related-work}

\subsection{World-Action Models and VLA Foundation Models}
\label{sec:k32-rw-wam}
\label{sec:k32-rw-vla}

Vision-language-action (VLA) models build control on pretrained VLMs~\cite{black2026pi0visionlanguageactionflowmodel,intelligence2025pi05visionlanguageactionmodelopenworld,zheng2025xvlasoftpromptedtransformerscalable}. Recent foundation VLAs scale robot data and broaden coverage: LingBot-VLA~2.0~\cite{wu2026lingbotvla2} and Xiaomi-Robotics-1~\cite{xiaomi2026robotics1} pretrain on tens of thousands to over one hundred thousand hours of robot trajectories, Qwen-VLA~\cite{wang2026qwenvla} unifies manipulation, navigation and trajectory prediction, Qwen-RobotManip~\cite{qwen2026robotmanip} aligns heterogeneous manipulation data under a single formulation, and Hy-Embodied-0.5-VLA~\cite{zhang2026hyvla05} covers the full stack from data collection to RL post-training and deployment. Many of these models increasingly absorb world modeling as an auxiliary objective: InternVLA-A1.5~\cite{internvla2026a15} recasts future prediction as latent querying on a VLM backbone, JoyAI-RA~0.5~\cite{joyai2026joyaira05} couples world-dynamics priors with dual action alignment, PhysBrain~1.5~\cite{deepcybo2026physbrain15} jointly predicts language, end-effector motion and dense visual targets, and GigaBrain-0.7~\cite{gigabrain2026gigabrain07} and ACE-Brain-0.5~\cite{acebrain2026acebrain05} integrate planning, execution and assessment in a single embodied foundation model. In these designs, world modeling mostly serves as a training signal and is reduced or removed at inference.

World-action models (WAMs) instead place world modeling at the center, coupling a learned video-dynamics prior with action generation and using the evolution of future scenes as dense supervision for physically grounded control. A first group of WAMs inherits a pretrained video generator and adapts it to control: Cosmos Policy~\cite{kim2026cosmospolicyfinetuningvideo} injects actions, future states and values as latent frames of a video diffusion model; Motus~\cite{bi2025motusunifiedlatentaction} combines a video generator, a VLM and an action expert in a mixture-of-transformers; OpenWAM~\cite{wang2026openwam} turns world-action pretraining into a controlled study over backbones, representations and information flow; and ZimaBlue~\cite{wu2026zimablue} and VPP2~\cite{guo2026vpp2} further pretrain the video model on manipulation-relevant data before attaching actions. A second group argues that generators designed for content creation are ill-suited to embodiment and trains the generative components for control: Kairos~3.1~\cite{kairos2026kairos31} builds a native linear-attention video backbone around control-sufficient states, LingBot-VA~2.0~\cite{zhang2026lingbotva2} replaces reconstruction-oriented tokenization, GE-Act~2.0~\cite{liu2026geact2} trains a control-oriented autoencoder and a single-step visual planner from scratch, and Cosmos~3~\cite{nvidia2026cosmos3} unifies understanding, generation and action in one omnimodal model. Long-WAM~\cite{huang2026longwam} shows that longer visual histories pay off mainly when the video foundation is pretrained autoregressively. Other lines learn world models in compact latent spaces~\cite{maes2026leworldmodel} or reason over causal variables before predicting the future~\cite{xu2026causalwm}.

A central open question for WAMs is whether the future must be generated at inference time. Explicit WAMs denoise future frames together with every action chunk, which is costly; action-centered designs such as GigaWorld-Policy-0.5~\cite{gigaworld2026policy05} and Fast-WAM~\cite{yuan2026fastwam} use future prediction only as a training signal. A controlled study~\cite{zhou2026simplewam} finds that latent WAMs which discard the future at inference match explicit ones in distribution but lose much of their out-of-distribution benefit, and that a single predictive pass recovers most of it; ForeWAM~\cite{forewam2026} exposes such latent predictive context through a single video prefill, Faster-WAM~\cite{zhao2026fasterwam} reuses a single-pass future context through sparse video--action interaction, LAWA~\cite{li2026lawa} replaces future video with latent actions denoised jointly with actions, MotionWAM~\cite{zheng2026motionwam} reduces inference to a single forward pass for real-time humanoid control, and Streaming-WAM~\cite{huang2026streamingwam} conditions visual prediction on already committed actions for asynchronous execution. WAMs are also being extended beyond imitation: Motus2~\cite{bi2026motus2} and Cosmos Policy read out policy, simulator and value from shared weights, World Value Models~\cite{wang2026worldvalue} and WAV~\cite{li2026wav} use temporal world modeling for value estimation and implicit planning, and FACT~\cite{peng2026fact} trains the world model to predict the consequences of failed actions. Kairos~3.1 conditions action generation on cached features of the observed frame. Kairos~3.2 includes noisy future slots in the same video pass, giving the action model a coarse visual prediction. At each denoising step, real-action queries also read latent-action features that encode motion between frames (Section~\ref{sec:k32-attention-routing}).

\subsection{Scaling with Egocentric Human Experience}
\label{sec:k32-rw-ego}

Because robot data is costly to collect, egocentric human video has become the main lever for scaling physical-interaction experience. EgoScale~\cite{zheng2026egoscale} shows that large-scale egocentric data transfers to high-DoF dexterous manipulation, with validation loss decreasing log-linearly in data scale; HumanScale~\cite{ma2026humanscale} reports that egocentric human video can outperform real-robot data for embodied pretraining; Being-H0.5~\cite{beingbeyond2026beingh05} treats human interaction traces as a shared ``mother tongue'' across embodiments; and ACE-Ego-0~\cite{li2026aceego0}, EgoForesight~\cite{zhang2026egoforesight} and Zeva-Ego~\cite{huang2026zevaego} address the action-space gap and noisy action labels when co-training on human and robot data. On the WAM side, Cosmos~3~\cite{nvidia2026cosmos3}, Motus2~\cite{bi2026motus2} and ZimaBlue~\cite{wu2026zimablue} pretrain predominantly on egocentric video, and industrial efforts such as Dyna-2~\cite{dyna2026dyna2} and Natura-1~\cite{naturewill2026natura1} report that joint video--action models continue to improve with egocentric scale, whereas action-only training scales poorly~\cite{dyna2026dyna2}. Liber-0~\cite{liberai2026liber0} grounds large-scale human video with glove-measured hand motions and conditions action prediction on a unified embodiment representation, reporting task-level zero-shot manipulation, including multi-step tasks. At the same time, $\Psi_0$~\cite{wei2026psi0} cautions that naive co-training on human and humanoid data is limited by kinematic disparities. These studies characterize scaling mainly through validation loss, open-loop error, or success on standard tasks. The granularity of the instructions seen during pretraining is rarely treated as a scaling axis, and whether a model can be steered by instructions of different granularity is seldom measured as data grows. Kairos~3.2 makes both explicit: it scales egocentric pretraining with instruction trees that supervise the same behavior across the full instruction spectrum, and characterizes scaling both on standard tasks and under instruction changes.

\subsection{Latent Actions and Unified Action Spaces}
\label{sec:k32-rw-action}

Two complementary routes let action-free or heterogeneous data supervise control. Latent action models infer actions from visual dynamics: Motus~\cite{bi2025motusunifiedlatentaction} derives latent actions from optical flow, LARA~\cite{liu2026lara} aligns latent action learning with VLA training rather than training the two separately, CD-LAM~\cite{wei2026cdlam} removes action-irrelevant visual confounders, and Being-H0.7~\cite{beingbeyond2026beingh07}, Being-M0.7~\cite{beingbeyond2026beingm07} and WholeBodyVLA~\cite{jiang2025wholebodyvla} build latent world-action or VLA models for tabletop and humanoid control. Unified action spaces instead map physical actions of different embodiments to shared coordinates: Being-H0.5 uses a human-centric unified action space, Cosmos~3 adopts ego and effector poses shared across robots and human hands, UCAG-P~\cite{xiaomi2026ucagp} formulates actions in a camera-centric geometry, and JoyAI-RA~0.5 aligns human and robot actions through dual action alignment. For whole-body humanoids, WholeBodyWAM~\cite{zhang2026wholebodywam} uses human and humanoid motion as a predictive prior, MotionWAM~\cite{zheng2026motionwam} and OpenHLM~\cite{hu2026openhlm} map pixels directly to all degrees of freedom, and $\Psi_0$ separates human pretraining from humanoid post-training. Kairos~3.2 combines both routes. Its 32-dimensional latent actions let unlabeled video contribute execution supervision, and its 256-dimensional OmniUAS aligns hand geometry, dexterous-hand joints and whole-body motion to shared physical slots under a unified physical clock (Sections~\ref{sec:k32-wholebody} and~\ref{sec:k32-native-world-action}). Latent2Real couples the two in an MoT-in-MoT architecture through shared attention and modulation layers with dedicated FFNs, so that latent priors transfer to physical control without forcing both into a single weight space.

\subsection{Steerability and Instruction Following}
\label{sec:k32-rw-steer}

$\pi_{0.7}$~\cite{pi2026pi07} explicitly targets steerability, conditioning a generalist policy on episode metadata, subtask language and subgoal images. Dyna-2~\cite{dyna2026dyna2} reports that language following improves with scale under joint video--action training, and Natura-1~\cite{naturewill2026natura1} uses fine-grained captions so that language becomes necessary to predict different futures. Steerability also matters for physical-agent systems, in which a high-level reasoner issues commands to a low-level executor. Examples include the GPT-6-Astra study~\cite{gpt6astra2026embodied}, Harness VLA~\cite{zhang2026harnessvla}, Show-Harness~\cite{chen2026showharness}, MotorMind~\cite{li2026motormind} and Recova~\cite{liu2026recova}. In such systems, the executor must follow commands at whatever granularity the planner chooses. Most of these works obtain steerability through prompt design, agent scaffolding, or post-training. Kairos~3.2 instead treats steerability as an objective of pretraining itself: instruction trees supply supervision from atomic actions to long-horizon goals.

\subsection{In-Context Learning from Demonstrations}
\label{sec:k32-rw-icl}

Demonstrations offer another way to specify a task. Skild S1~\cite{skild2026s1} pretrains for in-context imitation from video demonstrations, Zero-WAM~\cite{zhou2026zerowam} specifies new tasks with human videos in context, RoboTTT~\cite{jiang2026robottt} scales visuomotor context to enable one-shot imitation from human video, and HOST~\cite{chen2026host} acquires skills from a single human video. Other approaches use context without parameter updates: Zeva~\cite{chen2026zeva}, In-Context VLA~\cite{yang2026incontextvla} and VLM-agent-based in-context learning~\cite{cheng2026icrlvlmagents}. Entangle~\cite{xiang2026entangle} trains on temporally aligned human videos and robot trajectories, using action trajectories from other executions of the same task as contrastive negatives.
Kairos~3.2 uses a single human demonstration video as visual context alongside task language (Sections~\ref{sec:k32-in-context} and~\ref{sec:k32-icl-real-robot}). During training, trajectories with compatible objects, target relations, and event order can share a demonstration.

\addtocontents{toc}{\protect\setcounter{tocdepth}{3}}

\section{Conclusion and Future Works}
\label{sec:k32-conclusion}

We presented Kairos~3.2, which makes steerability a core objective of scaling foundation world-action models. Starting from the control-sufficient state of Kairos~3.1, we argued that control in a physical-agent framework cannot remain episode-level: the executor must follow instructions issued at any granularity and replaced at any moment, and this gap is best closed during pretraining rather than left to post-training. We therefore organized egocentric pretraining around the two requirements of steerability. For understanding, instruction trees supervise the same behavior across the full instruction spectrum, from atomic actions to long-horizon goals. For execution, 32-dimensional latent actions let unlabeled video supervise action prediction, and the 256-dimensional OmniUAS aligns human-hand, dexterous-hand, and whole-body motion across embodiments. Latent2Real absorbs both kinds of supervision through a Latent2Real Action DiT that forms an MoT-in-MoT architecture with the Video DiT, and combines single-pass future video prediction with joint co-denoising of latent and physical actions at inference.

Scaling egocentric pretraining from 50K to 200K hours shows that Latent2Real keeps improving with scale. Open-loop action error on task instructions falls from 0.1457 to 0.1194, G1 few-shot success rises from 46.4\% to 75.0\%, and the milestone progress score in agent deployment rises from 51.7\% to 71.1\%; success under unseen objects rises from 32.0\% to 62.0\%. The 200K-hour model also transfers zero-shot to tasks absent from robot post-training, reaching 62\% on open-vocabulary pick-and-place of long-tail objects, and a single human demonstration raises success on an unseen task from 0\% to 70\%. Beyond the scaling study, Kairos~3.2 sets new state-of-the-art results for embodied video generation on the PAI-Bench-G robot subset (Domain/VQA 94.07, Overall 85.54), and as a shared-checkpoint generalist across four manipulation benchmarks outperforms all prior generalists while rivaling or surpassing benchmark-specific specialists. Highlighting its steerability and predictive refinement, pairing the Kairos~3.2 generalist with our sparse-intervention JiL agent establishes new overall state-of-the-art results on LIBERO-Plus (96.5\%), RoboTwin~2.0 (90.6\%, further lifted to 91.3\% with world-model action selection), and RoboCasa50 (84.2\%).

Looking ahead, this study points to two directions for future work.

\paragraph{Scaling egocentric data further.}
Continued scaling of egocentric data remains the most direct path to improving the model as a whole. Our study covers up to 200K hours; extending beyond this range, and testing whether the scaling trends in Section~\ref{sec:k32-exp-scaling} persist, is a natural next step.

\paragraph{Richer forms of steering.}
Beyond language and human demonstrations, the System~2 planner could steer the executor through richer signals, such as 3D information about targets and spatial layouts, or grounding signals that localize the objects to act on. Extending the instruction spectrum to such signals would widen the interface between planner and executor, which steerability is meant to uphold. In the words of Kairos~3.1, a world-action model that cannot be steered remains a spectator of the world rather than an agent in it; we hope steerability-centric scaling moves foundation world-action models further toward the latter.

\newpage
\bibliographystyle{unsrt}
\bibliography{main}

\newpage
\beginappendix
\setcounter{section}{0}

\section{Real-Robot Evaluation Tasks}
\label{sec:k32-appendix-real-tasks}

Tables~\ref{tab:k32-real-task-list} and~\ref{tab:k32-zero-shot-task-list} summarize the task goals and capability focus of the seen and zero-shot real-robot evaluation suites, respectively.
T1--T10 correspond to panels (a)--(j) in Figure~\ref{fig:k32-real-task-suite}; Z1--Z8 correspond to panels (a)--(h) in Figure~\ref{fig:k32-zero-shot-tasks}.
The seen suite includes eight manipulation tasks and two loco-manipulation tasks.
The zero-shot suite comprises four new compositions and four new skills, with task novelty defined relative to G1 post-training as in Section~\ref{sec:k32-exp-zeroshot}.

\begingroup
\newcommand{\tasktags}[2]{\textbf{#1}\newline #2}
\begin{table}[!htbp]
  \centering
  \caption{\textbf{Seen real-robot task goals and capability keywords.} Seen tasks (T1--T10), grouped into manipulation and loco-manipulation. Keywords identify the principal demands of each task.}
  \label{tab:k32-real-task-list}
  \small
  \setlength{\tabcolsep}{4pt}
  \renewcommand{\arraystretch}{1.16}
  \begin{tabularx}{\linewidth}{@{}>{\raggedright\arraybackslash}p{0.04\linewidth} >{\raggedright\arraybackslash}p{0.24\linewidth} >{\raggedright\arraybackslash}p{0.43\linewidth} >{\raggedright\arraybackslash}X@{}}
    \toprule
    \textbf{ID} & \textbf{Task} & \textbf{Task goal} & \textbf{Capability keywords} \\
    \midrule
    \rowcolor{gray!8}
    \multicolumn{4}{@{}l}{\textbf{Seen tasks: manipulation}} \\
    \addlinespace[3pt]
    T1 & Bottle uprighting & Reorient a lying bottle and leave it standing upright. & \tasktags{Spatial orientation}{Static stability} \\
    \addlinespace[3pt]
    T2 & Trash sweeping & Use a brush and dustpan to collect scattered debris. & \tasktags{Bimanual coordination}{Tool use} \\
    \addlinespace[3pt]
    T3 & Sofa tidying & Transfer garments from the sofa into a basket. & \tasktags{Deformable objects}{Cloth transport} \\
    \addlinespace[3pt]
    T4 & Waste sorting & Place each item in its designated waste container. & \tasktags{Semantic categorization}{Object sorting} \\
    \addlinespace[3pt]
    T5 & Table organization & Return multiple tabletop objects to their designated storage locations. & \tasktags{Long-horizon execution}{Scene organization} \\
    \addlinespace[3pt]
    T6 & Tableware stacking & Align bowls, plates, and cups to form a stable, ordered stack. & \tasktags{Spatial alignment}{Ordered nesting} \\
    \addlinespace[3pt]
    T7 & Refrigerator item retrieval & Open the refrigerator, retrieve an item, and close the door. & \tasktags{Articulated objects}{Sequential execution} \\
    \addlinespace[3pt]
    T8 & Language-guided pick-and-place & Select a named object among distractors and place it on a plate; targets include unseen instances of seen categories. & \tasktags{Language grounding}{Instance generalization} \\
    \addlinespace[5pt]
    \rowcolor{gray!8}
    \multicolumn{4}{@{}l}{\textbf{Seen tasks: loco-manipulation}} \\
    \addlinespace[3pt]
    T9 & Garment transfer & Bend to grasp a garment from the sofa; rise and turn to place it in a basket. & \tasktags{Whole-body coordination}{Posture transitions} \\
    \addlinespace[3pt]
    T10 & Refrigerator loading & Approach the table and bend to grasp a bottle; use both arms to open the refrigerator, place the bottle inside, and close the door. & \tasktags{Mobile manipulation}{Bimanual sequencing} \\
    \bottomrule
  \end{tabularx}
\end{table}

\begin{table}[!htbp]
  \centering
  \caption{\textbf{Zero-shot real-robot task goals and capability keywords.} Zero-shot tasks (Z1--Z8), grouped into new compositions and new skills. Keywords identify the principal demands of each task.}
  \label{tab:k32-zero-shot-task-list}
  \small
  \setlength{\tabcolsep}{4pt}
  \renewcommand{\arraystretch}{1.16}
  \begin{tabularx}{\linewidth}{@{}>{\raggedright\arraybackslash}p{0.04\linewidth} >{\raggedright\arraybackslash}p{0.24\linewidth} >{\raggedright\arraybackslash}p{0.43\linewidth} >{\raggedright\arraybackslash}X@{}}
    \toprule
    \textbf{ID} & \textbf{Task} & \textbf{Task goal} & \textbf{Capability keywords} \\
    \midrule
    \rowcolor{gray!8}
    \multicolumn{4}{@{}l}{\textbf{Zero-shot: new compositions}} \\
    \addlinespace[3pt]
    Z1 & Open-vocabulary pick-and-place & Select a named object from a long-tail category among distractors and place it on a plate. & \tasktags{Long-tail generalization}{Unfamiliar geometry} \\
    \addlinespace[3pt]
    Z2 & Nested bowl and tissue placement & Place a bowl in a basket, then place a tissue pack inside the bowl. & \tasktags{Compositional generalization}{Nested containment} \\
    \addlinespace[3pt]
    Z3 & Apple sweeping with a banana & Use a banana as a tool to sweep an apple into a dustpan. & \tasktags{Novel tool use}{Functional transfer} \\
    \addlinespace[3pt]
    Z4 & Apple retrieval from a lidded box & Open the box lid, retrieve the apple from inside, and place it on a plate. & \tasktags{Action sequencing}{Access constraints} \\
    \addlinespace[5pt]
    \rowcolor{gray!8}
    \multicolumn{4}{@{}l}{\textbf{Zero-shot: new skills}} \\
    \addlinespace[3pt]
    Z5 & Keyboard spacebar pressing & Press the keyboard spacebar to activate the key. & \tasktags{Fine manipulation}{Localized contact} \\
    \addlinespace[3pt]
    Z6 & Charger unplugging and placement & Extract the charger plug from the power strip and place it in a tray. & \tasktags{Novel physical interactions}{Constrained extraction} \\
    \addlinespace[3pt]
    Z7 & Ring placement around a target & Align a ring with a vertical target and lower it around the target to its base. & \tasktags{Geometric precision}{Ring alignment} \\
    \addlinespace[3pt]
    Z8 & Wiping up spilled water & Wipe up the spilled water on the tabletop with a cloth. & \tasktags{Surface contact}{Area coverage} \\
    \bottomrule
  \end{tabularx}
\end{table}
\endgroup

\clearpage

\section{Contributors}

Kairos is contributed to by the following people.

\textbf{Project Lead}: \\
Shan You, Fei Wang

\textbf{Core Contributor}: \\
Wenhao Li, Ruixuan Zhang, Feng Lv, Qiming Zhang

\textbf{Contributor}: \\
Pu Li, Zheng Zhang, Zeyu Liu, Yuwei Zhang, Kangkang Zhu, Zhi Tao, Cong Wan, Zhisheng Zheng, Qiao Tang, Ziyi Zhang, Qiang Wu, Xiaoming Wu, Xuzeng Fan, Shaopeng Yin, Bixuan Jin, Xiu Su, Tao Huang

\textbf{Advisor}: \\
Chen Change Loy, Dacheng Tao, Xiaogang Wang

\textbf{Acknowledgement}: \\
We would like to thank Chuze Wu, Jiakai Huang, Peixuan Lan, Qiang Xu, Shuqiang Jiang, Xiaoqiang Kong, Ye Tao, Yixuan Qiao, Yu Han, Yuan Si, Zhongbo Wu, and Ziqiang Wang for their valuable support and contributions to this project, including data preparation, model evaluation, infrastructure support, architecture analysis, and helpful discussions.

\end{document}